%% file: arxiv_v14_loopsync.tex
\pdfoutput=1
\documentclass{article}
\PassOptionsToPackage{table}{xcolor}

\usepackage[T1]{fontenc}
\usepackage{microtype}
\usepackage{graphicx}
\usepackage{subcaption}
\usepackage{booktabs}
\usepackage{hyperref}

\usepackage[preprint]{icml2026}
\usepackage{amsmath,amssymb,mathtools,amsthm}
\usepackage{xcolor}
\usepackage{colortbl}
\usepackage{tikz}
\usetikzlibrary{arrows.meta,positioning,calc,patterns}
\definecolor{lsnavy}{HTML}{1B365D}
\definecolor{lsnavymid}{HTML}{4A6FA5}
\definecolor{lsnavytint}{HTML}{EEF2F7}
\definecolor{lsink}{HTML}{111827}
\definecolor{lsdark}{HTML}{374151}
\definecolor{lsmid}{HTML}{6B7280}
\definecolor{lspale}{HTML}{D1D5DB}
\definecolor{lsshade}{HTML}{F4F5F7}
\definecolor{oursbg}{RGB}{238,242,247}
\definecolor{panelbg}{RGB}{244,245,247}
\hypersetup{
  colorlinks=true,
  linkcolor=lsnavy,
  citecolor=lsnavy,
  urlcolor=lsnavy,
  pdftitle={LoopSync: Kinematics-Aligned Retrieval and Zero-Leakage KV Attention for Persistent Video World Models},
  pdfauthor={Shengxi Zhang, Yanpeng Hu},
  pdfsubject={Preprint}
}
\usepackage{multirow}
\usepackage{makecell}
\usepackage{enumitem}
\usepackage{array}
\usepackage{placeins}

\newcommand{\loopsync}{\textup{\textsc{LoopSync}}}
\newcommand{\omt}{\ensuremath{O_{\mathrm{MT}}}}
\newtheorem{proposition}{Proposition}
\AtBeginDocument{\setlength{\abovedisplayskip}{3.8pt plus 1.0pt minus 1.0pt}\setlength{\belowdisplayskip}{3.8pt plus 1.0pt minus 1.0pt}\tolerance=1400\emergencystretch=2.5em}
\input{v24_icml_sections/v24_pending_macros}

\icmltitlerunning{LoopSync: Kinematics-Aligned Retrieval and Zero-Leakage KV Attention for Persistent Video World Models}

\begin{document}

\twocolumn[
\icmltitle{\loopsync{}: Kinematics-Aligned Retrieval and Zero-Leakage\texorpdfstring{\\}{ }KV Attention for Persistent Video World Models}

\icmlsetsymbol{equal}{*}

\begin{icmlauthorlist}
\icmlauthor{Shengxi Zhang}{equal,shtech}
\icmlauthor{Yanpeng Hu}{equal,shtech}
\end{icmlauthorlist}

\icmlaffiliation{shtech}{School of Information Science and Technology, ShanghaiTech University, Shanghai, China}
\icmlcorrespondingauthor{Shengxi Zhang}{zhangshx2026@shanghaitech.edu.cn}
\icmlcorrespondingauthor{Yanpeng Hu}{huyp@shanghaitech.edu.cn}
\icmlkeywords{World Models, Video Diffusion, Visual Odometry, KV Cache, RoPE, Attention Mechanism, FlashAttention, Training-Free Memory}

\begin{center}
\vspace{-2pt}
{\footnotesize\textbf{Code \& Evaluation Logs:}\;\url{https://github.com/scmmm/Looooooopsync}}
\end{center}
\vspace{2pt}
\begin{center}
{\includegraphics[width=0.96\textwidth]{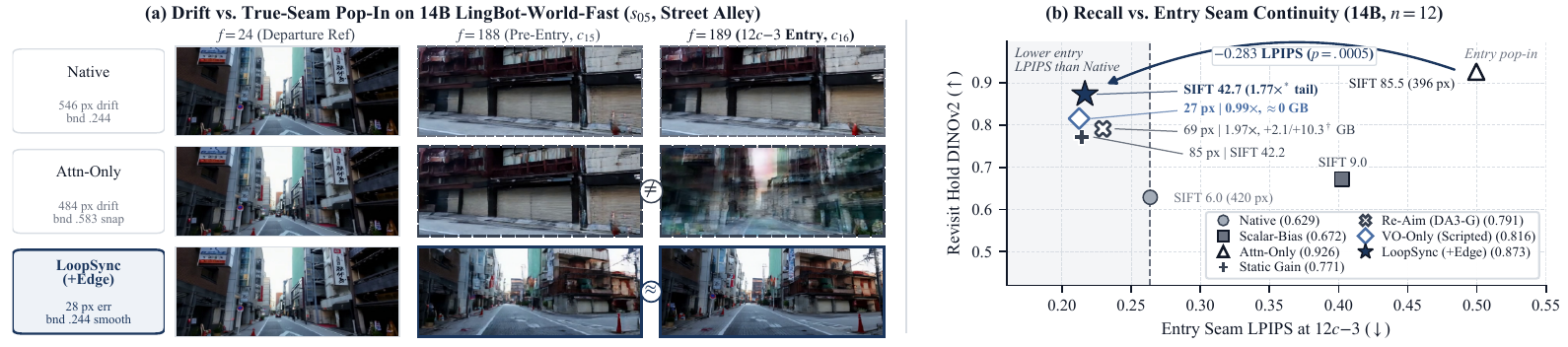}}
\vspace{-4pt}
\captionof{figure}{\textbf{Qualitative true-seam diagnosis and 14B recall--continuity trade-off.}
\textit{(a) 14B \texttt{LingBot-World-Fast} ($s_{05}$):} Uncalibrated returns overshoot ($546\,$px \texttt{Native}, $484\,$px \texttt{Attn-Only}), forcing \texttt{Attn-Only} to snap across one frame at true entry $f_{189}$ ($12c{-}3$, LPIPS $.583$); \loopsync{} (\texttt{+Edge}) aligns return kinematics and closes smoothly ($28\,$px, LPIPS $.244$).
\textit{(b) 14B Pareto ($n{=}12$):} Both scripted ($26.9\,$px, $0.99\times$) and zero-lookahead causal ($29.4\,$px, $p{=}.0024$, $C4$) Stage~I visual odometry (VO, $\approx\!0\,$GB) cut drift $93.0$--$93.6\%$, beating causal \texttt{DA3-Giant} \texttt{Re-Aim} ($68.7\,$px, $1.97\times$; $^\dagger$est.\ $+10.3\,$GB co-resident / $+2.1\,$GB offloaded; \texttt{Re-Aim} wins revisit LPIPS, $p{\le}.0425$). Optional \texttt{+Edge} lowers entry LPIPS below \texttt{Attn-Only} ($p{=}.0005$); full $C4$ controls appear in Table~\ref{tab:wave1}.}
\label{fig:teaser}
\end{center}
\vskip 0.03in
]

\printAffiliationsAndNotice{\icmlEqualContribution}

\input{v24_icml_sections/sec0_abstract}
\input{v24_icml_sections/sec1_intro}
\input{v24_icml_sections/sec2_diagnosis}
\input{v24_icml_sections/sec3_method}
\input{v24_icml_sections/sec4_experiments}
\input{v24_icml_sections/sec5_related}
\input{v24_icml_sections/sec6_conclusion}

\section*{Impact Statement}
This work diagnoses why frozen streaming video world models lose spatial consistency across closed camera loops and introduces a training-free inference framework (\loopsync{}) requiring no external vision models.
Improving long-horizon visual consistency without retraining lowers compute barriers for embodied simulation, robotics, and interactive graphics.
More coherent video synthesis carries standard synthetic-media misuse risks; all experiments use public benchmarks and standard captures while reporting runtime costs, perceptual/seam trade-offs, and unresolved architectural boundaries alongside recall gains.

\bibliography{references_v10}
\bibliographystyle{icml2026}

\newpage
\appendix
\onecolumn
\input{v24_icml_sections/appendix_v24_part1}

\input{v24_icml_sections/appendix_v24_part2}

\input{v24_icml_sections/appendix_v24_supplement}

\end{document}

%% file: v24_icml_sections/v24_pending_macros.tex
\newcommand{\kSixStaticExcess}{$+36.45$}
\newcommand{\kSixStaticClosed}{$21.08\%$ ($77/279$)}
\newcommand{\kSixStaticDS}{.1460}
\newcommand{\kSixStaticRRE}{6.72 / 13.25}
\newcommand{\kSixStaticIdle}{0.139}
\newcommand{\kSixStaticVRAM}{17.07 GB}
\newcommand{\kSixEqExcess}{$+40.09$}
\newcommand{\kSixEqClosed}{$25.14\%$ ($81/279$)}
\newcommand{\kSixEqDS}{.1453}
\newcommand{\kSixEqRRE}{7.13 / 14.56}
\newcommand{\kSixEqIdle}{0.141}
\newcommand{\kSixEqVRAM}{17.07 GB}
\newcommand{\kSixEqDiagNote}{On full-120 ungated $K6a$, online VO beats Static Gain on Excess ($+14.40, p{=}.016$; Closed $+10.05\,$pp n.s.\ $p{=}.077$) and bilateral \omt{} beats equal-dose boosting on Excess ($+10.76, p{=}.019$; Closed $+5.99\,$pp n.s.\ $p{=}.191$; equal-dose drains $-4.85\,$pp from $p_R$ across $120/120$).}
\newcommand{\kSixbTimingNote}{matched Ada timing ($K6b$, $n{=}24$) for un-damped default is $363.2\,$s gen ($0.91\times$) / $396.9\,$s E2E ($0.93\times, p{=}1.2{\times}10^{-7}, +0.52\,$GB) vs.\ \texttt{official\_fa2\_padfix} ($397.7 / 428.9\,$s)}
\newcommand{\cFourCausalErr}{29.4}
\newcommand{\cFourCausalBnd}{0.2198}
\newcommand{\cFourCausalFlow}{19.74}
\newcommand{\cFourCausalDINO}{.7853}
\newcommand{\cFourCausalSIFT}{36.9}
\newcommand{\cFourCausalWall}{$1.23\times^\dagger$ / $-0.03\,$GB}
\newcommand{\cFourSingleErr}{59.9}
\newcommand{\cFourSingleBnd}{0.2161}
\newcommand{\cFourSingleFlow}{18.86}
\newcommand{\cFourSingleDINO}{.7204}
\newcommand{\cFourSingleSIFT}{12.4}
\newcommand{\cFourSingleWall}{$1.26\times^\dagger$ / $+1.34\,$GB}
\newcommand{\cFourSummaryNote}{Zero-lookahead causal Stage~I VO ($C4$) achieves $29.4\,$px error ($p{=}.0024$ vs.\ \texttt{Re-Aim}; $p{=}.62$ n.s.\ vs.\ scripted VO) and $19.74$ peak flow ($p{=}.0068$; med.\ $1.15\times$, $3.1\,$s VO; \texttt{Re-Aim} wins LPIPS $p{=}.034$); single-branch Stage~I$+$II reaches $59.9\,$px ($32.8\,$px on $11/12$), $.2161$ Entry LP, and $18.86$ Flow, trading DINOv2/SIFT ($.7204/12.4, p{\le}.016$).}

%% file: v24_icml_sections/sec0_abstract.tex
\begin{abstract}
When a streaming video world model turns away and looks back, the camera often returns to its commanded pose while missing its rendered view, hallucinating a new scene or snapping across one frame at the true $4\times$-causal-VAE entry seam ($12c{-}3$).
Persistent frozen-weight recall requires aligning two coordinates at once: calibrating where the camera returned in latent space, then transferring stale key--value (KV) mass onto the retrieved anchor without perturbing residual self-attention $\mathcal{R}$.
We diagnose both coupled bottlenecks---directional \textbf{return motion-gain skew} before attention and \textbf{Softmax recency crowding} inside it ($56.5\%$ of three-way Kullback--Leibler divergence on a four-scene \texttt{Matrix-Game-2.0} reference), where unilateral negative biases leak $+6.7\,$pp into $\mathcal{R}$ while positive boosts drain $-26.0\,$pp at $b_A{=}{+}3$ ($-4.5\,$pp at matched dose).
We introduce \loopsync{}, a training-free, zero-extra-model framework pairing \textbf{Stage~I} clean-latent zero-mean normalized cross-correlation (ZNCC) visual odometry (VO) with \textbf{Stage~II} cache-matched Rotary Positional Embeddings (RoPE), closed-form common-cap mass transfer (\omt{}, $Z'/Z{=}1$ on single-stream Softmax), and zero-materialization \texttt{Turbo-LSE} execution ($-9.42\,$GiB pre-split / $-8.89\,$GiB sliced, $2.37$--$2.75\times$ faster than dense masks for $N_k{\ge}14{,}040$).
On 120-session 5B \texttt{Matrix-Game-3.0} \texttt{WBench-Long} splits, unified un-damped \loopsync{} lifts 1-min macro closure $13.65\%{\to}31.13\%$ ($53$ revisits; $46{\to}95/279$ pairs, $+.0097$ seam LPIPS; beating full-120 static-gain and equal-dose controls on Excess, $p{\le}.019$, at $0.925\times$ matched 24-session Ada latency) and 3-min closure $2.59\%{\to}12.58\%$ ($15.79\%$ opt.\ step-0) with no statistically significant motion regression detected, while step-0-damped \loopsync{} lifts \texttt{WorldMemBench} DINOv2 $.475{\to}.762$ ($49/51$).
On 14B \texttt{LingBot-World-Fast} ($n{=}12$), scripted ($26.9\,$px) and zero-lookahead causal ($29.4\,$px, $p{=}.0024$) Stage~I VO beat causal \texttt{DA3-Giant} \texttt{Re-Aim} ($68.7\,$px) on error, flow, and runtime (\texttt{Re-Aim} wins revisit LPIPS, $p{\le}.0425$).
Blind 5-min \texttt{WorldCrafter-Fast} ablation isolates \omt{}'s $+13.38\,$pp closure gain ($43.03\%{\to}56.41\%, p{=}.0038$) alongside six further backbone audits.
\end{abstract}

%% file: v24_icml_sections/sec1_intro.tex
\section{Introduction}
\label{sec:intro}

Interactive video world models stream minute-scale rollouts on a single GPU, yet persistent 3D spatial memory across closed camera loops remains unsolved \citep{he2025matrixgame2,wang2026matrixgame3,loci2026,lingbot2026}.
Because full attention history exceeds $200\,$GB within a minute at 14B scale, streaming generators pair bounded key--value (KV) caches with historical retrieval \citep{worldkv,wu2026worldtrace,worldpager,draftkv2026}.
This design assumes placing an earlier view in the cache suffices to recover it on revisit.
In practice, frozen generators still hallucinate a new room or snap across one frame at a chunk boundary \citep{ye2026mind,worldmembench2026}.

Such snap-backs evade standard checks.
In $4\times$-temporal causal video variational autoencoders (VAEs) such as Wan2.1, the initial latent decodes to one RGB frame and each later latent decodes to four; chunk $c{\ge}1$ (three latents) enters at $12c{-}3$ rather than $12c$, so sampling $12c$ inspects three frames past the seam.
Auditing 464p 14B rollouts at true entry exposes two coupled failure coordinates (Figure~\ref{fig:teaser}a):

\paragraph{1.~Where the camera returned (kinematic skew).}
Under symmetric turn-out and turn-back commands, frozen backbones render asymmetric visual velocities: large models overshoot returns while small models undershoot (\S\ref{sec:diag_kinematics}).
Nominal pose lookup then fetches an anchor displaced by hundreds of pixels, forcing attention-only steering to snap across $12c{-}3$.

\paragraph{2.~How attention reads the anchor (crowding and RoPE).}
Even at exact poses with zero drift, stale recent keys crowd out earlier anchors ($56.5\%$ of three-way Softmax Kullback--Leibler (KL) divergence on a four-scene \texttt{Matrix-Game-2.0} reference).
Unilateral logit biases perturb residual self-attention $\mathcal{R}$ in opposite directions: negative stale biases leak weight into $\mathcal{R}$, whereas positive anchor boosts drain $\mathcal{R}$ and cause \textbf{visual anchor drag} at high dose (\S\ref{sec:diag_kl}).
Moreover, temporal Rotary Positional Embedding (RoPE) alignment depends on cache layout: local-window caches need high-frequency band alignment, whereas memory-trained caches and opening sinks degrade under rotation.

We introduce \loopsync{}, a training-free, zero-extra-model framework operating strictly on clean VAE latents and KV caches (Figure~\ref{fig:method_arch}), without external pose networks \citep{karaomer2026reaim,ma2026closingloop} or dense bias masks:
\begin{enumerate}[leftmargin=*,itemsep=0.5pt,topsep=1.0pt,parsep=0pt]
  \item \textbf{True-seam diagnosis and latent calibration (\S\ref{sec:diag_kinematics}, \S\ref{sec:method_vo}).}
  We characterize the $12c{-}3$ seam blind spot and directional return skew, introducing Stage~I clean-latent ZNCC visual odometry at zero external VRAM (nominal lookup on 5B; visual indexing on 14B).
  \item \textbf{Partition-invariant transfer and LSE-oracle execution (\S\ref{sec:diag_kl}--\S\ref{sec:method_sys}).}
  Stage~II solves closed-form common-cap biases $(b_A, b_T)$ (\omt{}) shifting stale mass onto anchors at $Z'/Z{=}1$ with cache-matched RoPE, executed via log-sum-exp (LSE) \texttt{Turbo-LSE} \citep{ye2025flashinfer,draftkv2026} without dense masks ($-9.42\,$GiB pre-split / $-8.89\,$GiB sliced, $2.37$--$2.75\times$ faster for $N_k{\ge}14\text{k}$).
  \item \textbf{Full-scale evaluation and failure map (\S\ref{sec:exp}).}
  On 120-session 5B \texttt{Matrix-Game-3.0}, unified un-damped \loopsync{} lifts 1-min closure $2.28\times$ ($13.65\%{\to}31.13\%$, beating $K6a$ controls on Excess, $p{\le}.019$) and 3-min closure $4.85\times$ ($6.09\times$ step-0), zero-lookahead 14B VO cuts drift $93.0\%$ vs.\ \texttt{Re-Aim} ($p{=}.0024$), and blind 5-min \texttt{WorldCrafter-Fast} isolates \omt{}'s $+13.38\,$pp gain alongside six further backbones.
\end{enumerate}

%% file: v24_icml_sections/sec2_diagnosis.tex
\section{Preliminaries and Failure Diagnosis}
\label{sec:diagnosis}

\begin{figure*}[t]
  \centering
  \includegraphics[width=0.52\textwidth]{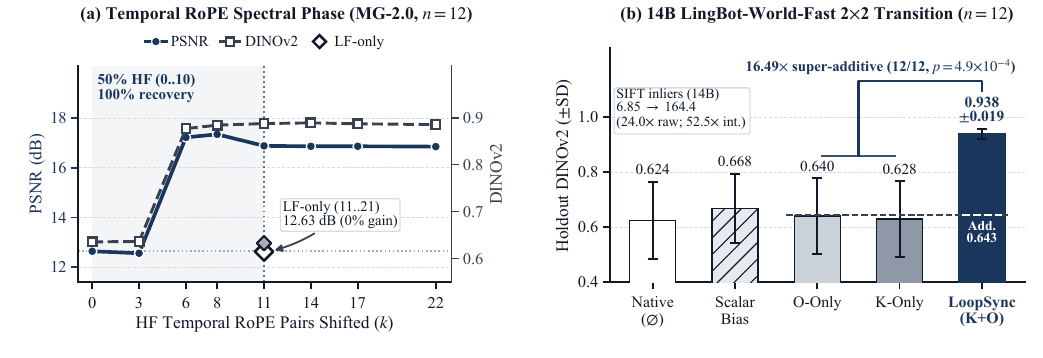}
  \caption{\textbf{High-frequency temporal RoPE localization and 14B exact-pose factorial interaction.}
  \textit{Left:} On \texttt{Matrix-Game-2.0} ($n{=}12$), rotating only the high-frequency temporal half ($0..10/22$) recovers full-rotation PSNR ($16.89$ vs.\ $16.86\,$dB), whereas low-frequency rotation ($11..21$) shifts PSNR by $-0.013\,$dB.
  \textit{Right:} On exact-pose 14B \texttt{LingBot-World-Fast} ($n{=}12$), single levers yield modest DINOv2 shifts ($+.004$ for $K$, $p{=}.62$; $+.015$ for $O$, $10/12$, $p{=}.0425$), while combining both lifts DINOv2 to $.937$ (paired difference-of-differences interaction $+.294$, $12/12$ positive, $p{=}4.9{\times}10^{-4}$).}
  \label{fig:spectral_2x2}
\end{figure*}

At each revisit layer and head of a chunk-based streaming video generator ($3$--$14$ latent frames per chunk, causal 3D VAE), visual keys partition into three disjoint blocks: retrieved historical \textbf{anchors} $\mathcal{A}$, \textbf{stale recent} corridor keys $\mathcal{T}$, and the \textbf{residual block} $\mathcal{R}$ (active chunk $c$ plus any opening frame sinks).

\subsection{True Causal-VAE Seams and Return Motion-Gain Skew}
\label{sec:diag_kinematics}

In $4\times$-temporal causal VAEs (e.g., Wan2.1), the first latent decodes to one RGB frame and each subsequent latent to four.
Chunk $c{\ge}1$ (three latents) therefore enters at $f_{\mathrm{entry}}(c){-}1 \to f_{\mathrm{entry}}(c)$ with
\begin{equation}
  f_{\mathrm{entry}}(c) = 1 + 4(3c - 1) = 12c - 3
  \label{eq:vae_entry}
\end{equation}
(other chunk strides follow the same rule; Appendix Table~\ref{tab:app_exec}).
Sampling at $12c$ hides pop-ins.
On a 2D \texttt{ORBIA} oval, unilateral negative bias looks smooth at $275{\to}276$ (luminance jump $16.10$) yet spikes nearly threefold ($45.50$) at true entry $272{\to}273$.
All new 14B 464p runs (\S\ref{sec:exp_local}) and 5B \texttt{Matrix-Game-3.0} seam audits (\S\ref{sec:exp_mg3}) inspect true entry frames; legacy $12c$ real 6-DoF and offset \texttt{WorldCrafter} scripts are marked explicitly (Table~\ref{tab:wave1}, Appendix~\ref{app:v17_supp}).

Tracking rendered displacement via scale-invariant feature transform (SIFT) keypoints across symmetric turn-out and turn-back loops explains why uncalibrated attention snaps across $12c{-}3$: frozen backbones render asymmetric velocities, defining directional \textbf{return motion-gain skew}
\begin{equation}
  \rho = \alpha_{\mathrm{ret}} / \alpha_{\mathrm{out}} \neq 1, \qquad
  E_{\mathrm{close}} = (1 - \rho)\,X_{\mathrm{turn}},
  \label{eq:rho_def}
\end{equation}
where $\alpha$ is rendered shift per commanded degree, $X_{\mathrm{turn}}$ is signed outbound shift, and absolute pixel drift obeys $|E_{\mathrm{close}}| = |\rho{-}1|\,|X_{\mathrm{turn}}|$.
Large frozen models overshoot return turns ($1.39\times$ mean, range $1.18$--$1.60\times$ across $n{=}12$ on 14B \texttt{LingBot-World-Fast}; ratio-of-means $4.9\times$ on 5B \texttt{Matrix-Game-3.0} 497f loops), whereas 1.3B \texttt{Matrix-Game-2.0} undershoots ($0.88\times$, $n{=}24$).

\noindent\textbf{Finding~1.} \emph{Return skew matches population drift on 14B \texttt{LingBot-World-Fast} ($|\bar{\rho}{-}1|\,|\bar{X}_{\mathrm{turn}}|{=}415.6$ vs.\ $419.8\,$px), while per-scene $\rho$ spread ($1.18$--$1.60\times$) leaves ${>}118\,$px error on $4/12$ scenes after static $1/\hat{\rho}$ scaling, motivating online calibration.}

\subsection{Softmax Crowding and Bidirectional Residual Perturbation}
\label{sec:diag_kl}

Even under exact 6-DoF poses with zero drift, placing an anchor inside the KV cache does not guarantee recall.
For a fixed query and head over $\mathcal{A}\sqcup\mathcal{T}\sqcup\mathcal{R}$, let $(p_A, p_T, p_R)$ denote unsteered block masses, $h{=}p_A{+}p_T$ history share, $r{=}p_A/h$ anchor share within history, and $P^*$ the counterfactual reference distribution when $\mathcal{A}$ sits at active recency.

\begin{proposition}[Exact 3-Way KL Decomposition]
\label{prop:kl3}
For positive distributions $P^*, P$ sharing support $\mathcal{A}\sqcup\mathcal{T}\sqcup\mathcal{R}$,
{\small
\begin{align}
  D_{\mathrm{KL}}(P^* \| P)
  &= D_{\mathrm{KL}}(h^* \| h) + h^*\, D_{\mathrm{KL}}(r^* \| r) \nonumber\\
  &\quad + \sum_{G \in \{\mathcal{A}, \mathcal{T}, \mathcal{R}\}} p_G^*\, D_{\mathrm{KL}}\!\big(P^*(\cdot \mid G) \,\|\, P(\cdot \mid G)\big).
  \label{eq:kl3}
\end{align}}
\end{proposition}
\noindent\textit{Proof.} Expanding $P(k){=}P(G(k))P(k\mid G(k))$ with $(p_A,p_T,p_R){=}(hr, h(1{-}r), 1{-}h)$ via the chain rule gives Eq.~\eqref{eq:kl3} identically (Appendix~\ref{app:theory}). \hfill$\square$

Across all $30$ layers of \texttt{Matrix-Game-2.0} ($n{=}4$ scenes, $128$ uniformly sampled queries/frame, max residual $2.1{\times}10^{-12}$), Eq.~\eqref{eq:kl3} assigns $56.5\%$ of divergence against this recency counterfactual to within-history crowding ($h^* D_{\mathrm{KL}}(r^*\|r)$) vs.\ $9.1\%$ to history-versus-self share ($D_{\mathrm{KL}}(h^*\|h)$) and $34.4\%$ to within-block mismatch.
Total history weight $h$ is nearly right.
Stale recent keys simply crowd out anchors.

\paragraph{Bidirectional Residual Perturbation Under Unilateral Biases.}
Adding a constant unilateral negative bias to stale keys ($b_T{<}0, b_A{=}0$) shrinks the partition function $Z$ and leaks freed mass into $\mathcal{R}$:
\begin{equation}
  \Delta p_R = p_R \frac{p_T(1{-}e^{b_T})}{1{-}p_T(1{-}e^{b_T})} > 0.
  \label{eq:pr_leak}
\end{equation}
Because $\mathcal{R}$ carries $65$--$77\%$ of attention mass at 5B--14B scale, unilateral negative bias leaks $|\Delta p_R|{=}6.71\,$pp on real 14B 6-DoF captures (hurting Native DINOv2, $p{=}.014$).
Conversely, unilateral positive boosting ($b_A{>}0, b_T{=}0$, analogous to \citealp{venkateswaran2026spotlight}) inflates $Z$ and drains $\mathcal{R}$: across $24/24$ 5B \texttt{Matrix-Game-3.0} dev sessions, $b_A{=}{+}3$ pushes $p_A{:}.081{\to}.425$ while draining $p_R{:}.768{\to}.508$ ($\Delta p_R{=}-26.04{\pm}1.09\,$pp), worsening relative rotation error (RRE) and \emph{Idle} drift ($p{\le}.0059$, \textbf{visual anchor drag}).
An exact per-query \emph{equal-dose} unilateral boost ($b_T{=}0$, $\bar{b}_A{=}{+}0.652$) avoids turn disruption yet still drains $-4.52{\pm}0.53\,$pp from $p_R$ ($.7334{\to}.6882$; $-4.85\,$pp on full-120) and leaves $p_T{=}.1376$ vs.\ $.0923$ under \omt{}.

\noindent\textbf{Finding~2.} \emph{Conserving $\Delta p_R{=}0$ requires $Z'/Z{=}1$; unilateral negative biases leak $+6.7\,$pp and positive boosts drain $-26.0\,$pp at $b_A{=}{+}3$ ($-4.85\,$pp full-120 at matched dose; Table~\ref{tab:mg3_fp8}A).}

\begin{figure*}[t!]
\centering
\resizebox{0.82\textwidth}{!}{%
\begin{tikzpicture}[
  x=1cm, y=1cm,
  >=Stealth,
  card/.style={draw=lspale, fill=white, rounded corners=2pt, line width=0.55pt, align=center, inner xsep=3.5pt, inner ysep=1.8pt, font=\scriptsize, text=lsink},
  navycard/.style={draw=lsnavy, fill=lsnavytint, rounded corners=2pt, line width=0.80pt, align=center, inner xsep=3.5pt, inner ysep=1.8pt, font=\scriptsize, text=lsnavy},
  badge/.style={fill=lsnavy, text=white, rounded corners=1.5pt, inner xsep=4pt, inner ysep=1.2pt, font=\scriptsize\bfseries},
  arr/.style={-{Stealth[length=4pt,width=2.8pt]}, draw=lsdark, line width=0.60pt},
  navyarr/.style={-{Stealth[length=4.2pt,width=2.8pt]}, draw=lsnavy, line width=0.90pt}
]
\draw[lspale, line width=0.55pt] (8.46, 0.04) -- (8.46, 3.74);

\node[badge, anchor=west] (b1) at (0.00, 3.58) {Stage~I};
\node[anchor=west, font=\footnotesize\bfseries, text=lsink] at ([xshift=4pt]b1.east) {Closed-Loop Latent VO (Where to Retrieve)};

\draw[lspale, fill=white, rounded corners=2pt, line width=0.55pt] (0.04, 1.50) rectangle (4.54, 3.32);
\coordinate (O) at (2.28, 1.72);
\draw[lspale, densely dotted, line width=0.65pt] (O) -- (2.28, 3.04);
\node[font=\tiny\bfseries, text=lsink] at (2.28, 3.17) {Start $0^\circ$};
\draw[lsmid, line width=0.80pt, -{Stealth[length=3.5pt,width=2.4pt]}]
  ([shift=(86:0.48)]O) arc (86:16:0.48);
\node[font=\tiny, text=lsmid, align=center] at (3.62, 1.96) {Turn-\\[-1pt]around};
\draw[lsnavy, line width=1.15pt, -{Stealth[length=4pt,width=2.8pt]}]
  ([shift=(18:0.78)]O) arc (18:87:0.78);
\node[font=\tiny\bfseries, text=lsnavy] at (3.65, 2.78) {VO return};
\draw[lsdark, dashed, line width=0.85pt, -{Stealth[length=3.8pt,width=2.6pt]}]
  ([shift=(18:1.06)]O) arc (18:136:1.06);
\node[font=\tiny, text=lsdark, align=center] at (0.98, 2.88) {Uncalibrated\\[-1pt]($\rho{>}1$, drift)};
\fill[lsink] (O) circle (1.8pt);

\node[card, minimum width=3.32cm, minimum height=0.74cm] (cmd) at (6.52, 2.88) {\textbf{Command Calibration}\\[-1pt]{\tiny Eqs.~\ref{eq:causal_vo_law}--\ref{eq:vo_gain_law}; scripted C2 $418{\to}27\,$px}};
\node[card, minimum width=3.32cm, minimum height=0.74cm] (brc) at (6.52, 1.94) {\textbf{Anchor Indexing}\\[-1pt]{\tiny Visual $X_{\mathrm{vis}}$ (14B) / nom.\ frustum (5B)}};
\fill[lsnavy] (4.86, 2.54) rectangle (4.93, 3.22);
\fill[lsnavymid] (4.86, 1.60) rectangle (4.93, 2.28);

\node[card, minimum width=2.36cm, minimum height=0.74cm] (lat) at (1.22, 0.68) {\textbf{Clean Latents}\\$(z_{t-1}, z_t)$ {\tiny\color{lsmid}(0 ext.\ model)}};
\node[navycard, minimum width=2.84cm, minimum height=0.74cm] (vo) at (5.68, 0.68) {\textbf{Online VO \& Gain}\\[-1pt]{\tiny $X_{\mathrm{vis}}[t],\;g(c)$ / $s_c$}};
\draw[arr] (lat.east) -- node[above, font=\tiny\bfseries, text=lsnavy, yshift=0.5pt] {ZNCC $\Delta w$} (vo.west);
\draw[navyarr] (vo.north) -- (brc.south -| vo.north);
\draw[arr] (vo.east) -| ([xshift=0.14cm]cmd.east) -- (cmd.east);
\draw[arr, dashed, draw=lsmid] (vo.south) -- ++(0,-0.20) -| node[pos=0.25, below, font=\tiny\itshape, text=lsmid, yshift=0.5pt] {closed-loop feedback (next chunk)} (lat.south);

\node[badge, anchor=west] (b2) at (8.70, 3.58) {Stage~II};
\node[anchor=west, font=\footnotesize\bfseries, text=lsink] at ([xshift=4pt]b2.east) {Zero-Leakage KV Readout (How to Attend)};

\node[anchor=west, font=\tiny\bfseries, text=lsdark] at (8.70, 3.26) {1.~Cache-Matched Temporal RoPE (Eq.~\ref{eq:hf_rope}):};
\node[anchor=east, font=\tiny\itshape, text=lsmid] at (18.60, 3.26) {native timestamps on memory-trained};
\draw[lsnavy, fill=lsnavytint!45, rounded corners=1.5pt, line width=0.65pt] (8.72, 2.44) rectangle (13.56, 3.10);
\draw[lsmid, dashed, line width=0.55pt, domain=8.90:13.38, samples=80]
  plot (\x, {2.91 + 0.085*sin(360*(\x-8.90)/0.95)});
\draw[lsnavy, line width=0.95pt, domain=8.90:13.38, samples=80]
  plot (\x, {2.91 + 0.085*sin(360*(\x-8.90)/0.95 + 125)});
\node[font=\tiny\bfseries, text=lsnavy] at (11.14, 2.57) {HF $0..c_{\mathrm{HF}}{-}1$: Phase-Aligned (local-window)};
\draw[lspale, fill=lsshade, rounded corners=1.5pt, line width=0.55pt] (13.76, 2.44) rectangle (18.60, 3.10);
\draw[lsdark, line width=0.80pt, domain=13.94:18.42, samples=50]
  plot (\x, {2.91 + 0.080*sin(360*(\x-13.94)/4.48)});
\node[font=\tiny, text=lsdark] at (16.18, 2.57) {LF $c_{\mathrm{HF}}..c_t{-}1$: Frozen (temporal order)};

\node[anchor=west, font=\tiny\bfseries, text=lsdark] at (8.70, 2.22) {2.~Mass Transfer (\omt{}, Eqs.~\ref{eq:omt_cap}--\ref{eq:omt_closed_form}; rounded 14B legacy telemetry):};
\node[anchor=east, font=\tiny, text=lsdark] at (10.02, 1.87) {Pre-\omt{}};
\fill[lsnavymid] (10.12, 1.72) rectangle (12.28, 2.02);
\node[font=\tiny\bfseries, text=white] at (11.20, 1.87) {$\mathcal{A}$ 25.5\%};
\fill[lspale!65] (12.28, 1.72) rectangle (13.12, 2.02);
\draw[lsdark, line width=0.50pt] (12.28, 1.72) rectangle (13.12, 2.02);
\node[font=\tiny\bfseries, text=lsink] at (12.70, 1.87) {$\mathcal{T}$ 10\%};
\fill[lsshade] (13.12, 1.72) rectangle (18.58, 2.02);
\draw[lspale, line width=0.45pt] (13.12, 1.72) rectangle (18.58, 2.02);
\node[font=\tiny, text=lsdark] at (15.85, 1.87) {Self-Attn $\mathcal{R}$ (64.5\%)};

\node[anchor=east, font=\tiny\bfseries, text=lsnavy] at (10.02, 1.34) {$+$\,\omt{}};
\fill[lsnavy] (10.12, 1.19) rectangle (12.66, 1.49);
\node[font=\tiny\bfseries, text=white] at (11.39, 1.34) {$\mathcal{A}$ ($+5.1\,$pp $\to 30.6\%$)};
\fill[lsshade] (12.66, 1.19) rectangle (13.18, 1.49);
\draw[lsdark, line width=0.50pt] (12.66, 1.19) rectangle (13.18, 1.49);
\node[font=\tiny, text=lsdark] at (12.92, 1.34) {4.9\%};
\fill[white] (13.18, 1.19) rectangle (18.58, 1.49);
\draw[lsdark, dashed, line width=0.60pt] (13.18, 1.19) rectangle (18.58, 1.49);
\node[font=\tiny\bfseries, text=lsnavy] at (15.88, 1.34) {$\mathcal{R}$ Preserved ($Z'/Z{=}1$ common-cap; $64.5\%$)};
\draw[lsnavy, densely dotted, line width=0.70pt] (13.15, 1.13) -- (13.15, 2.08);
\draw[navyarr] (12.70, 1.71) -- (12.38, 1.50);

\node[anchor=west, font=\tiny\bfseries, text=lsdark] at (8.70, 0.92) {3.~Zero-Materialization 3-Block \texttt{Turbo-LSE} (long-context $N_k{\ge}14\text{k}$):};
\node[card, minimum width=3.14cm, minimum height=0.52cm] (fa2) at (10.29, 0.42) {\textbf{Unmasked FlashAttn-2}\\[-1pt]{\tiny block LSEs $(\lambda_A,\lambda_T,\lambda_R)$}};
\node[navycard, minimum width=2.70cm, minimum height=0.52cm] (ora) at (13.68, 0.42) {\textbf{LSE Mass Oracle}\\[-1pt]{\tiny solve $(b_A,b_T)$ in $O(HN_q)$}};
\node[card, minimum width=3.10cm, minimum height=0.52cm] (mrg) at (17.05, 0.42) {\textbf{Shifted FP32 Merge}\\[-1pt]{\tiny $-9.42\,$GiB; $2.37$--$2.75\times$ vs.\ dense}};
\draw[arr] (fa2.east) -- (ora.west);
\draw[arr] (ora.east) -- (mrg.west);
\end{tikzpicture}}
\caption{\textbf{The training-free \loopsync{} framework.}
\textit{Stage~I:} Clean-latent ZNCC visual odometry estimates $X_{\mathrm{vis}}[t]$ and calibrates return gain online without external vision networks (visual indexing on 14B; nominal frustum lookup on 5B \texttt{Matrix-Game-3.0}).
\textit{Stage~II:} Cache-matched RoPE aligns HF bands on local-window caches (native timestamps on memory-trained models); common-cap \omt{} shifts stale mass strictly onto anchors at $Z'/Z{=}1, \Delta p_R{=}0$ (bars display rounded 14B legacy telemetry with mean $|\Delta p_R|{=}3.1{\times}10^{-5}$), executed via three unmasked FlashAttention-2 calls (\texttt{Turbo-LSE}).}
\label{fig:method_arch}
\end{figure*}

\subsection{Within-Block Temporal RoPE Split and 14B Synergy}
\label{sec:diag_drag}

Beyond block-level crowding, Proposition~\ref{prop:kl3} assigns $34.4\%$ of divergence to intra-block mismatch, motivating a test of how retrieved keys phase-align inside $\mathcal{A}$.
On local-window \texttt{Matrix-Game-2.0} (Figure~\ref{fig:spectral_2x2} left), rotating only the high-frequency (HF) temporal half ($0..10/22$) recovers full-rotation PSNR ($16.89$ vs.\ $16.86\,$dB), whereas low-frequency (LF) rotation ($11..21$) shifts PSNR by $-0.013\,$dB.
Applying fixed Self-Forcing bands $\{3,4\}/22$ from \texttt{RePhase Forcing} \citep{chen2026rephase} directly to retrieved anchors (without its offline selector $g(j)$, Appendix Table~\ref{tab:app_rephase}) trails HF-half alone ($13.45$ vs.\ $16.89\,$dB, $p{=}4.9{\times}10^{-4}$), while adding \omt{} drives the main leap ($24.25$ vs.\ $24.07\,$dB; $\{3,4\}{+}$\omt{} edges LPIPS $.1018$ vs.\ $.1043, p{=}.027$).
On exact-pose 14B rollouts (Figure~\ref{fig:spectral_2x2} right), individual levers shift DINOv2 modestly ($+.004$ for $K$; $+.015$ for $O, p{=}.0425$), while combining both yields a $+.294$ paired difference-of-differences interaction ($12/12, p{=}4.9{\times}10^{-4}$).
Conversely, on \emph{memory-trained caches} (\texttt{MG-3.0}, \texttt{Lyra-2}, \texttt{WorldCrafter-Fast}) and \emph{opening sinks} (\texttt{LongLive}, Appendix Table~\ref{tab:app_reg2_sana}, HF hurts DINOv2 at $p{=}1.5{\times}10^{-4}$), native timestamps stay superior.

\noindent\textbf{Finding~3.} \emph{Temporal RoPE alignment follows cache layout (HF-half on local-window anchors; native timestamps on memory-trained caches and opening sinks) and interacts super-additively with \omt{} on exact-pose 14B loops.}

%% file: v24_icml_sections/sec3_method.tex
\section{The \texorpdfstring{\loopsync{}}{LoopSync} Framework}
\label{sec:method}

The diagnosis in \S\ref{sec:diagnosis} dictates a sequential two-stage remedy.
Attention steering before kinematic alignment snaps at $12c{-}3$.
Kinematic alignment without de-crowding leaves anchors buried under stale keys.
\loopsync{} resolves both without fine-tuning, external models, or dense masks (Figure~\ref{fig:method_arch}; deployment scope in Table~\ref{tab:deploy_rule}).

\subsection{Stage~I: Online Clean-Latent Visual Calibration}
\label{sec:method_vo}

Instead of decoding RGB frames into a billion-parameter external pose network \citep{karaomer2026reaim}, Stage~I measures frame-to-frame shift directly on clean VAE latents $(z_{t-1}, z_t)$ after each chunk commits.
We center each channel, normalize jointly over a compact shift window ($|\Delta h|{\le}3, |\Delta w|{\le}24$ on 14B; $|\Delta w|{\le}18$ on 5B), and refine the peak via parabolic sub-pixel fitting ($\pm 0.5$ latent).
Shifts with correlation ${\ge}0.30$ accumulate $X_{\mathrm{vis}}[t]$ and update an exponential moving average (EMA) of rendered gain, calibrating both overshoot ($\rho{>}1$) and undershoot ($\rho{<}1$) at zero external model VRAM.

\paragraph{Action-Conditioned 5B vs.\ Pose-Conditioned 14B Control.}
The two evaluated interfaces differ in lookahead and anchor indexing.
On 5B \texttt{Matrix-Game-3.0}, Stage~I runs \emph{block-causally} (zero lookahead) to rescale turning yaw while \textbf{retaining nominal frustum lookup}.
On 14B \texttt{LingBot-World-Fast}, the primary benchmark uses the scripted remaining return angle $\Delta\theta_{\mathrm{rem}}(c)$ and \textbf{indexes anchors by visual coordinate $X_{\mathrm{vis}}$}; a zero-lookahead causal variant ($C4$, Table~\ref{tab:wave1}A) drops $\Delta\theta_{\mathrm{rem}}$ and attains statistically matched accuracy ($29.4$ vs.\ $26.9\,$px, $p{=}.62$).

On 5B \texttt{Matrix-Game-3.0} ($f_{x,\mathrm{lat}}{=}f_x/s_w$), Stage~I integrates $\Delta\psi_{\mathrm{obs}}{=}\sum{-}\arctan(\Delta w/f_{x,\mathrm{lat}})$ into $\psi_{\mathrm{obs}}$, updates directional EMA gains ($\hat{g}_R^{(0)}{=}0.90, \hat{g}_L^{(0)}{=}0.65$) when $|\Delta\psi_{\mathrm{app}}|{\ge}6^\circ$ via $\hat{g}_{\mathrm{dir}}{\leftarrow}0.65\hat{g}_{\mathrm{dir}}{+}0.35\,\mathrm{clip}(\Delta\psi_{\mathrm{obs}}/\Delta\psi_{\mathrm{app}}, 0.30, 1.60)$, and rescales turning commands ($|\Delta\psi_{\mathrm{cmd}}|{\ge}2^\circ$; strafing excluded) while preserving sign:
{\footnotesize
\begin{align}
  \Delta\psi_{\mathrm{des}} &= \mathrm{clip}_{\mathrm{sgn}}\!\Big(\Delta\psi_{\mathrm{cmd}}{+}0.6\,\mathrm{clip}(\psi_{\mathrm{cmd}}{-}\psi_{\mathrm{obs}}, \pm 22^\circ);\nonumber\\
  &\qquad\qquad [0.35, 2.20]\Delta\psi_{\mathrm{cmd}}\Big), \nonumber\\
  s_c &= \mathrm{clip}\!\big((\Delta\psi_{\mathrm{des}}/\Delta\psi_{\mathrm{cmd}})/\max(\hat{g}_{\mathrm{dir}}, 0.30),\, 0.55,\, 2.15\big),
  \label{eq:causal_vo_law}
\end{align}}
where $\mathrm{clip}_{\mathrm{sgn}}(x;[a,b]u)$ clamps $x$ to $[au,bu]$ for $u{>}0$ and $[bu,au]$ for $u{<}0$, and $\psi_{\mathrm{cmd}}$ tracks cumulative nominal yaw (Appendix Listing~1B).
On 14B \texttt{LingBot-World-Fast}, the scripted controller computes return gain from $\Delta\theta_{\mathrm{rem}}(c)$ and outbound sign $s_{\mathrm{out}}{=}\mathrm{sgn}(X_{\mathrm{vis}}[c_{\mathrm{turn}}])$ ($\epsilon{=}10^{-4}$; Appendix Listing~1A),
\begin{equation}
  g_{\mathrm{raw}}(c) = \frac{\max(0,\, s_{\mathrm{out}}\,X_{\mathrm{vis}}[c]) / \max(\epsilon,\, \Delta\theta_{\mathrm{rem}}(c))}{\hat{g}_{\mathrm{ret}}},
  \label{eq:vo_gain_law}
\end{equation}
applies slew-limited gain in 3D rotation tangent space via $R_{\mathrm{cmd,rel}}[t] = \mathrm{Exp}\!\big(g(c)\,\mathrm{Log}(R_{\mathrm{nom,rel}}[t])\big)$ (locking $I_3$ on holds), and selects anchors minimizing $|X_{\mathrm{vis}}(\mathrm{cid}) - \widehat{X}_{\mathrm{vis}}(c)|$.
Stage~I targets horizontal yaw loops; full 6-DoF translation calibration remains outside scope.

\begin{table}[t]
\centering
\caption{\textbf{Three-Axis \loopsync{} Deployment Rules and Variant Scope} (per-backbone details in Appendix Table~\ref{tab:app_exec}).}
\label{tab:deploy_rule}
\setlength{\tabcolsep}{2.2pt}
\renewcommand{\arraystretch}{0.88}
\scriptsize
\resizebox{\columnwidth}{!}{%
\begin{tabular}{lll}
\toprule
\textbf{Axis (Condition)} & \textbf{Configuration} & \textbf{Scope / Defaults} \\
\midrule
1.~Kinematics ($\rho{\neq}1$) & Stage~I ZNCC VO & $|\Delta w|{\le}24$ ($18$ 5B), corr ${\ge}.30$ \\
2.~Cache layout & HF-half / native RoPE & Local-window vs.\ memory-trained \\
3.~Attention path & Common-cap \omt{} / $b_A{=}0$ & Exact on 5B/WC; $b_A{=}0$ on \texttt{LOCI} \\
\bottomrule
\end{tabular}}
\end{table}

\subsection{Stage~II: Cache-Matched RoPE and Common-Cap \omt{}}
\label{sec:method_stage2}

\paragraph{Cache-Matched Temporal RoPE ($K$).}
On local-window backbones (\texttt{LingBot-World-Fast}, \texttt{LOCI}, \texttt{Matrix-Game-2.0}), we shift retrieved anchors to target index $t_m^{\mathrm{tgt}}$ preceding the active window ($\Delta t_m = t_m^{\mathrm{tgt}} - t_m^{\mathrm{src}}$) and rotate only the HF temporal half ($0 \le j < c_{\mathrm{HF}}$ of $c_t$ pairs), freezing LF temporal and spatial channels:
{\footnotesize
\begin{equation}
  \tilde{k}_m[2j{:}2j{+}2] =
  \begin{cases}
    \mathbf{R}(\Delta t_m\theta_j)\,k_m[2j{:}2j{+}2], & 0 \le j < c_{\mathrm{HF}}, \\
    k_m[2j{:}2j{+}2], & \text{LF/spatial}.
  \end{cases}
  \label{eq:hf_rope}
\end{equation}}
Memory-trained caches (\texttt{Matrix-Game-3.0}, \texttt{Lyra-2}, \texttt{WorldCrafter-Fast}) and opening sinks (\texttt{LongLive}) keep native timestamps.

\paragraph{Common-Cap Partition-Invariant Mass Transfer (\omt{}).}
For a fixed post-RoPE query and head with positive unsteered block masses $(p_A, p_T, p_R)$ and block value averages $(o_A, o_T, o_R)$, the operator's goal is to shift attention output strictly by $d(o_A{-}o_T)$ while leaving every residual weight inside $\mathcal{R}$ unchanged.
Let $w_{\mathrm{eff}} = \frac{p_A^2}{p_A^2+\tau_a^2}g_{\mathrm{step}}(s)r(f_q)$ combine anchor affinity ($\tau_a{=}.03$), intra-chunk ramp $r(f_q)\in[0,1]$, and optional step gate $g_{\mathrm{step}}(s)$ (default $g_{\mathrm{step}}{\equiv}1$).
Whenever $p_A{>}0$ and $p_T{>}\tau{=}.02$ (else $d{=}0$), bounding a \emph{single common transfer mass} $d$ by anchor capacity $b_{A,\mathrm{cap}}{=}1.5$ and solving both biases jointly gives
{\small
\begin{align}
  d &= \min\!\Big(\max\big(0,\, w_{\mathrm{eff}}(p_T - \tau)\big),\; p_A\big(e^{b_{A,\mathrm{cap}}} - 1\big)\Big), \label{eq:omt_cap}\\
  b_T &= \ln\!\big(1 - d / p_T\big), \qquad b_A = \ln\!\big(1 + d / p_A\big).
  \label{eq:omt_closed_form}
\end{align}}
Because $1{-}d/p_T \ge \tau$, Eqs.~\eqref{eq:omt_cap}--\eqref{eq:omt_closed_form} satisfy $Z'/Z{=}1$ identically in real arithmetic (tail clamps in App.\ Listing~2).
Exact common-cap conservation governs single-stream Softmax runs (\texttt{MG-3.0}, \texttt{WorldCrafter-Fast}); App.\ Table~\ref{tab:app_exec} logs three exceptions: legacy 14B/microbenchmarks (one-way $b_A$ cap), \texttt{LOCI} (separate \texttt{camera\_attn}, $b_A{=}0$), and per-head \texttt{MG-2.0}/\texttt{SANA-WM}.

\paragraph{Optional Coarse-Step Angular Damping (Ablation).}
We also ablate a parameter-free step-$0$ overlap damper from horizontal viewing angle $\theta_{\mathrm{fov}}{=}2\arctan(W/2f_x)$:
{\footnotesize
\begin{equation}
  \gamma_{\mathrm{self}} = \max\!\Big(0,\; 1 - \frac{|\Delta\psi_{\mathrm{cmd}}|}{\theta_{\mathrm{fov}}}\Big),\quad
  g_{\mathrm{step}}(s) = \gamma_{\mathrm{self}}^2 \text{ if } s{=}0 \text{ else } 1.
  \label{eq:step0fov}
\end{equation}}
Default 1-min and 3-min \texttt{Matrix-Game-3.0} runs use un-damped $g_{\mathrm{step}}{\equiv}1$; optional step-0 3-min, 3-seed, and \texttt{WorldMemBench} ablations retain Eq.~\eqref{eq:step0fov} and are labeled explicitly.

\begin{table*}[t]
\centering
\caption{\textbf{5B \texttt{Matrix-Game-3.0} (Native FP8) on \texttt{WBench-Long}: Full-Scale 1-Min (6-Arm), 3-Min (4-Arm), and 3-Seed Splits.}
Mixed RTX~6000 Ada / RTX~4090 GPUs ($^\ddagger p{<}.01$ vs.\ Unmodified; $K6a$ full-120 ungated controls in Panel~A). \textbf{Takeaway:} Unified un-damped \loopsync{} lifts 1-min macro closure $2.28\times$ (beating $K6a$ static-gain and equal-dose controls on Excess, $p{\le}.019$) and 3-min closure $4.85\times$ ($6.09\times$ with opt.\ step-0) without significant all-session motion regression.}
\label{tab:mg3_fp8}
\setlength{\tabcolsep}{3.2pt}
\renewcommand{\arraystretch}{0.76}
\scriptsize
\resizebox{\textwidth}{!}{%
\begin{tabular}{lcccccc}
\toprule
\textbf{Split / Method} & \textbf{Revisit Excess} & \textbf{Macro Closed\% (Micro Pairs)} & \textbf{DreamSim$\downarrow$} & \textbf{RRE / RTE ($^\circ$)$\downarrow$} & \textbf{Idle ($^\circ$/s)$\downarrow$} & \textbf{Peak VRAM} \\
\midrule
\multicolumn{7}{l}{\textbf{A. Full-Scale One-Minute ($120$ sessions: $53$ revisit / $279$ pairs, $67$ exploration; $n{=}100$ RTE, $n{=}115$ Speed)}} \\
Unmodified (Official FP8, unpatched forward) & $+19.82$ & $13.65\%$ ($46/279$) & .2369 & \textbf{6.47} / 13.56 & \textbf{0.133} & \textbf{15.91 GB} \\
\loopsync{} $+$ Step-0 Damping (Eq.~\ref{eq:step0fov}) & $+41.54$ & $28.94\%$ ($89/279$) & .1429 & 6.66 / 14.22 & 0.144 & 16.77 GB \\
\rowcolor{oursbg} \textbf{\loopsync{} (Default, Un-damped \omt{})} & \textbf{$+50.85^\ddagger$} & \textbf{$31.13\%^\ddagger$ ($95/279$)} & \textbf{$.1346^\ddagger$} & 6.72 / 14.40 & 0.140 & 16.70 GB \\
\textit{Control $K6a$: Static Gain $+$ Un-damped \omt{}} & \kSixStaticExcess & \kSixStaticClosed & \kSixStaticDS & \kSixStaticRRE & \kSixStaticIdle & \kSixStaticVRAM \\
\textit{Control $K6a$: VO $+$ Equal-Dose Unilateral Pos} & \kSixEqExcess & \kSixEqClosed & \kSixEqDS & \kSixEqRRE & \kSixEqIdle & \kSixEqVRAM \\
\midrule
\multicolumn{7}{l}{\textbf{B. Full-Scale Three-Minute ($120$ sessions: $69$ revisit / $568$ pairs, $67$ control-matched Excess; $n{=}113$ RTE, $n{=}116$ Speed)}} \\
Unmodified (Official FP8) & $+4.78$ & $2.59\%$ ($22/568$) & .3911 & \textbf{7.00} / 15.32 & 0.178 & \textbf{16.57 GB} \\
\rowcolor{oursbg} \textbf{\loopsync{} (Default, Un-damped \omt{}, $K3$)} & $+20.90^\ddagger$ & $12.58\%^\ddagger$ ($112/568$) & \textbf{$.2189^\ddagger$} & 7.21 / \textbf{14.67} & 0.185 & 17.43 GB \\
\loopsync{} ($+$ Step-0 Damping, opt.)$^\dagger$ & \textbf{$+26.55^\ddagger$} & \textbf{$15.79\%^\ddagger$ ($122/568$)} & $.2414^\ddagger$ & 7.43 / 17.21 & \textbf{0.177} & 17.13 GB \\
\midrule
\multicolumn{7}{l}{\textbf{C. Three-Seed Stability (One-Minute Dev, $3{\times}24$ sessions/arm, $9$ rev / $48$ pairs/seed, $0\%$ false positives)}} \\
Unmodified (3-seed mean$\pm$SD) & $17.04{\pm}5.59$ & $7.41{\pm}3.21\%$ & $.2028{\pm}.0120$ & \textbf{6.33} / 11.61 & \textbf{0.164} & 15.93 GB$^*$ \\
\rowcolor{oursbg} \textbf{\loopsync{} ($+$ Step-0 Damping, opt.)$^\dagger$} & \textbf{$53.30{\pm}7.72$} & \textbf{$25.93{\pm}6.68\%$} & \textbf{$.1241{\pm}.0245$} & 6.36 / \textbf{10.44} & 0.166 & 16.72 GB$^*$ \\
\bottomrule
\multicolumn{7}{@{}p{0.99\textwidth}@{}}{\scriptsize Micro pairs: $2.07\times$ (1m), $5.09\times$ bare / $5.55\times$ step-0 (3m). Exact tie-aware Wilcoxon vs.\ Unmodified: 1m Excess $p{=}8.8{\times}10^{-6}$, Closed $p{=}.0015$ ($16$W/$35$T/$2$L), DS $p{=}6.0{\times}10^{-11}$ (vs.\ $K6a$ Static/EqDose: Excess $p{=}.016/.019$, Closed n.s.\ $p{=}.077/.191$; vs.\ Step-0: Excess $p{=}.0081$, Closed $p{=}.52$). 3m bare $K3$: Excess $p{=}.0011$, Closed $p{=}6.9{\times}10^{-4}$, DS $p{=}7.1{\times}10^{-12}$, motion $p{\ge}.22$, cutting valid-$113$ RTE $-2.54^\circ$ vs.\ Step-0 ($p{=}.036$; Step-0 Closed diff $p{=}.25$ n.s., seam LP $+.0119$ bare / $+.0098$ step-0). $^\dagger$Step-0 protocol. $^*$3-seed max VRAM (mean $15.91/16.70\,$GB).}
\end{tabular}}
\end{table*}

\subsection{Zero-Materialization \texttt{Turbo-LSE} Execution}
\label{sec:method_sys}

\begin{algorithm}[t]
\caption{\loopsync{} Closed-Loop Chunk Step (Stages~I--II)}
\label{alg:loopsync}
\begin{algorithmic}[1]
\scriptsize
\STATE {\bfseries Input:} Last committed latent pair $(z_{t-1}, z_t)$, cache KV, command $u_c$
\STATE {\bfseries Stage~I:} ZNCC shift $\Delta w(z_{t-1}, z_t)$; update $X_{\mathrm{vis}}, \hat{g}$; calibrate $u_c$ (Eq.~\ref{eq:causal_vo_law} or~\ref{eq:vo_gain_law}); fetch $\mathcal{A}$
\STATE {\bfseries Stage~II:} Partition $(\mathcal{A}, \mathcal{T}, \mathcal{R})$; apply Eq.~\eqref{eq:hf_rope} if local-window
\FOR{each denoising step $s$ and steered layer}
  \STATE $(o_G, \lambda_G) \leftarrow \mathrm{FlashAttn2}(Q, K_G, V_G)$ for $G \in \{\mathcal{A}, \mathcal{T}, \mathcal{R}\}$
  \STATE $\lambda_{\mathrm{tot}} \leftarrow \mathrm{LSE}(\lambda_A,\lambda_T,\lambda_R)$; $p_G \leftarrow \exp(\lambda_G{-}\lambda_{\mathrm{tot}})$; solve $d,(b_A,b_T)$ (Eqs.~\ref{eq:omt_cap}--\ref{eq:omt_closed_form})
  \STATE Fuse $(o_A, o_T, o_R)$ via shifted FP32 LSEs $(\lambda_A{+}b_A, \lambda_T{+}b_T, \lambda_R)$
\ENDFOR
\STATE Commit clean $z_c$ (and $X_{\mathrm{vis}}[c]$ on 14B) to KV cache
\end{algorithmic}
\end{algorithm}

Materializing a dense $[B,H,N_q,N_k]$ bias tensor disables FlashAttention-2 and adds up to $9.84\,$GiB at 14B, while score-modification kernels cannot inspect full-row block sums $(p_A, p_T)$ mid-pass.
Building on partitioned FP32 LSE recombination \citep{ye2025flashinfer,draftkv2026}, \texttt{Turbo-LSE} (Algorithm~\ref{alg:loopsync}) uses the three unmasked block LSEs $(\lambda_A,\lambda_T,\lambda_R)$ directly as an $O(HN_q)$ mass oracle to solve Eqs.~\eqref{eq:omt_cap}--\eqref{eq:omt_closed_form} and fuse outputs in $O(HN_qD)$ extra memory (pre-split blocks; contiguous slicing adds $O(BHN_kD)$ when unsplit), predicting multi-GiB savings and $2\times{+}$ speedups over dense masks at long context lengths (\S\ref{sec:exp_sys}).

%% file: v24_icml_sections/sec4_experiments.tex
\section{Experiments}
\label{sec:exp}

We test whether \loopsync{} delivers full-scale closed-loop recall, isolates each lever under matched controls, and defines which cache architectures benefit across eight streaming world models ($1.3$B--$14$B, plus \texttt{LongLive}).

\paragraph{Protocol and Statistical Units.}
On \texttt{WBench-Long} \citep{ying2026wbenchlong}, sessions are the independent unit; we report session-macro \emph{Revisit}, stricter \emph{Closed} (plus pooled pairs $(x/N)$), and \emph{Revisit Excess} via exact tie-aware two-sided paired Wilcoxon.
On \texttt{WorldMemBench} ($51$ scenes $\times 3$), inference uses scene-clustered Wilcoxon over $51$ scene means.
Visual metrics track \emph{DreamSim} ($\downarrow$), DINOv2 ($\uparrow$), SIFT ($\uparrow$), PSNR ($\uparrow$), SSIM ($\uparrow$), and \emph{KonIQ} ($\uparrow$); camera metrics track relative rotation error (RRE, $\downarrow$), relative translation error (RTE, $\downarrow$), and \emph{Idle} ($^\circ$/s, $\downarrow$); seams track true-entry LPIPS ($12c{-}3$ 14B; $57{+}40(c{-}1)$ \texttt{MG-3.0}), peak flow ($\downarrow$), and luminance MAD ($\downarrow$).

\subsection{Full-Scale Action-Conditioned Loops on 5B \texttt{Matrix-Game-3.0}}
\label{sec:exp_mg3}

\begin{table*}[t]
\centering
\caption{\textbf{Dev Mechanism Controls on 5B \texttt{Matrix-Game-3.0} ($9$ Revisit Sessions, $48$ Pairs, FP8, $n{=}6$ Revisit RTE; one arm per row).}
Secondary variants appear in Appendix Table~\ref{tab:app_mg3_4090}E. \textbf{Takeaway:} Removing Stage~I cuts closed pairs $18{\to}5/48$, wrong memory collapses, and $b_A{=}{+}3$ disrupts turns, while $n{=}9$ revisits underpower static-gain and equal-dose contrasts (resolved at full $n{=}120$ in Table~\ref{tab:mg3_fp8}A, $K6a$).}
\label{tab:mg3_controls}
\setlength{\tabcolsep}{3.6pt}
\renewcommand{\arraystretch}{0.78}
\scriptsize
\resizebox{\textwidth}{!}{%
\begin{tabular}{lccccc}
\toprule
\textbf{Dev Mechanism Control Arm ($n{=}9$ revisits)} & \textbf{Revisit Excess} & \textbf{Macro Closed\% (Pairs)} & \textbf{DreamSim$\downarrow$} & \textbf{RRE / RTE ($^\circ$)$\downarrow$} & \textbf{Idle ($^\circ$/s)$\downarrow$} \\
\midrule
Unmodified (Official FP8) & $+17.78$ & $5.56\%$ ($3/48$) & .2151 & 7.05 / 14.66 & 0.149 \\
Stage~II only (Stage~I OFF $+$ Step-0 \omt{}) & $+30.69$ & $20.37\%$ ($5/48$) & .1567 & 7.38 / 19.79 & 0.149 \\
Wrong-Memory Control (mismatched clips) & $-3.44$ & $3.70\%$ ($3/48$) & .2821 & 9.26 / 17.03 & 0.179 \\
Static Constant Gain $+$ Step-0 \omt{} & $+49.21$ & \textbf{$38.89\%$ ($16/48$)} & .1225 & 6.73 / 13.16 & 0.149 \\
Equal-Dose Unilateral Boost ($\bar{b}_A{=}{+}0.652, b_T{=}0$, Step-0) & $+38.10$ & $22.22\%$ ($15/48$) & \textbf{.1090} & 6.16 / \textbf{6.35} & 0.142 \\
High-Dose Unilateral Boost ($b_A{=}{+}3, b_T{=}0$) & $+91.01$ & $59.26\%$ ($27/48$) & .0537 & 7.89 / 9.87 & 0.343 \\
\rowcolor{oursbg} \textbf{\loopsync{} (Default, Un-damped \omt{})} & \textbf{$+52.91$} & $23.46\%$ ($13/48$) & .1200 & \textbf{5.78} / 9.16 & \textbf{0.137} \\
\loopsync{} $+$ Step-0 Damping (Eq.~\ref{eq:step0fov}) & $+51.60$ & $31.48\%$ (\textbf{$18/48$}) & .1108 & 6.19 / 10.42 & 0.146 \\
\bottomrule
\end{tabular}}
\end{table*}

Within matched Step-0 dev controls (Table~\ref{tab:mg3_controls}), Stage~II alone closes only $5/48$ pairs ($19.79^\circ$ RTE), whereas restoring Stage~I causal yaw calibration reaches $18/48$ ($10.42^\circ$ RTE).
At full 120-session 1-min scale (Table~\ref{tab:mg3_fp8}A; Stage~I alone on $53$ revisits yields $+22.06$ Excess / $11.51\%$ Closed, $p{=}.49$), un-damped \loopsync{} lifts macro closure $2.28\times$ ($13.65\%{\to}31.13\%, 46{\to}95/279$ pairs) and cuts DreamSim $.2369{\to}.1346$ without significant motion regression ($p{\ge}.38$), trading small seam LPIPS ($.1301{\to}.1398$) and KonIQ ($65.48{\to}64.77, p{=}.0004$; flow seams $p{=}.23$, App.\ Table~\ref{tab:app_iqa_seam}B), while beating Step-0 damping on Excess ($+9.31, p{=}.0081$; Closed $p{=}.52$).

\paragraph{Three-Minute, Three-Seed, and \texttt{WorldMemBench Static}.}
At three minutes (Table~\ref{tab:mg3_fp8}B), unified un-damped \loopsync{} ($K3$) lifts closure $4.85\times$ ($2.59\%{\to}12.58\%, p{=}6.9{\times}10^{-4}$; DreamSim $.2189$; valid-$113$ RTE $-2.54^\circ$ vs.\ step-0, $p{=}.036$; bare seam LP $+.0119$, KonIQ $-0.81$, LP ratio $1.071$), while optional step-0 reaches $15.79\%$ ($p{=}.25$ n.s.\ vs.\ bare; seam LP $+.0098$).
Across three dev seeds (Panel~C, step-0), all seeds gain $+33.8$--$+39.5$ Excess while \texttt{whitewashed\_alley} (DreamSim $.146{\to}.273, 3/3$; App.\ Fig.~\ref{fig:app_wbench_qual}c) keeps $n{=}9$ Wilcoxon marginal ($p{=}.078/.250/.055$).
On \texttt{WorldMemBench Static} ($51$ scenes, $153$ pairs, matched \texttt{official\_fa2\_padfix}; App.\ Table~\ref{tab:app_p1_mg3_wmb}), step-0 \loopsync{} lifts DINOv2 $.475{\to}.762$ ($49/51, p{<}10^{-8}$), LPIPS $.665{\to}.597$, and PSNR $11.53{\to}12.56\,$dB ($p{=}4.6{\times}10^{-4}$), trading $+.022$ seam LPIPS (SSIM $p{=}.415$).

\paragraph{Mechanism Controls and Full-120 Attribution ($K6a$).}
In Table~\ref{tab:mg3_controls} (all-$24$ in App.\ Table~\ref{tab:app_mg3_4090}E), wrong memory falls below baseline ($p{=}.016$), and $b_A{=}{+}3$ drains $-26.04\,$pp of $p_R$ while disrupting turns (RRE $p{=}.0039$, Idle $p{=}.0059$).
Whereas $n{=}9$ dev controls are underpowered (pure-Ada \texttt{seed=0} shifts Step-0 Excess $+51.60{\to}{+}37.04$ at $18/48$ pairs), full-120 ungated controls resolve revisit separation (Table~\ref{tab:mg3_fp8}A): \kSixEqDiagNote{}

\subsection{Local-Window Caches: 14B \texttt{LingBot-World-Fast}, \texttt{Re-Aim}, 5B \texttt{LOCI}, and \texttt{WorldTrace}}
\label{sec:exp_local}

\begin{table*}[t]
\centering
\caption{\textbf{Local-Window KV Caches: 14B \texttt{LingBot-World-Fast} (\texttt{WorldKV}), 5B \texttt{LOCI}, and \texttt{WorldTrace}.}
Panel~A audits 14B rollouts at true entry $f_{189}$ (incl.\ completed $C4$ causal VO and $n{=}12$ single-branch controls); Panel~B summarizes Stage~II on \texttt{LOCI} ($b_A{=}0$), real 6-DoF 14B (legacy $12c$ seam), and full \texttt{WorldTrace}. \textbf{Takeaway:} Both scripted ($26.9\,$px, $p{=}.0093$) and zero-lookahead causal ($29.4\,$px, $p{=}.0024$) Stage~I VO beat causal \texttt{DA3-Giant} \texttt{Re-Aim} on error, flow, and runtime (\texttt{Re-Aim} wins revisit LPIPS).}
\label{tab:wave1}
\setlength{\tabcolsep}{2.7pt}
\renewcommand{\arraystretch}{0.76}
\scriptsize
\resizebox{\textwidth}{!}{%
\begin{tabular}{lcccccc}
\toprule
\textbf{A. 14B \texttt{LingBot-World-Fast} ($n{=}12$, $464\text{p}$)} & \textbf{Err (px)$\downarrow$} & \textbf{Entry LPIPS$\downarrow$} & \textbf{Peak Flow$\downarrow$} & \textbf{DINOv2$\uparrow$} & \textbf{SIFT$\uparrow$} & \textbf{Wall / $\Delta$VRAM} \\
\midrule
Unmodified (Native) & 419.8 / 418.0$^\dagger$ & 0.2638 & 25.23 & .6289 & 6.0 & $1.00\times$ / $+0\,$GB \\
Stage~II only (Uncalibrated)$^*$ & 395.7 ($1.38\times$) & 0.4996 & 33.98 & \textbf{.9262} & \textbf{85.5} & --- / $+0\,$GB \\
Static Constant Gain ($g^*{=}1/1.394$, no VO) & 84.8 ($0.98\times$) & 0.2141 & \textbf{17.49} & .7712 & 42.2 & $1.00\times$ / $+0\,$GB \\
\texttt{Re-Aim} (\texttt{DA3-Giant}, 1.36B ext., causal)$^\dagger$ & 68.7 & 0.2296 & 26.59 & .7911 & 23.5 & $1.97\times$ / $+2.1$ ($+10.3^\dagger$)\,GB \\
\rowcolor{oursbg} \textbf{Stage~I VO (Scripted, Eq.~\ref{eq:vo_gain_law})} & \textbf{27.8 / 26.9$^\dagger$} & \textbf{0.2124} & 19.13 & .8156 & 28.0 / 30.1$^\dagger$ & \textbf{$0.99\times$ / $\approx\!0\,$GB} \\
\textit{Control $C4$: Stage~I Causal VO (zero lookahead)} & \cFourCausalErr & \cFourCausalBnd & \cFourCausalFlow & \cFourCausalDINO & \cFourCausalSIFT & \cFourCausalWall \\
\textit{Control $C4$: Single-Branch \loopsync{} ($n{=}12$)} & \cFourSingleErr & \cFourSingleBnd & \cFourSingleFlow & \cFourSingleDINO & \cFourSingleSIFT & \cFourSingleWall \\
\rowcolor{oursbg} \textbf{\loopsync{} $+$ Optional Edge Blend} & 78.4 ($1.09\times$) & 0.2166 & 22.63 & .8731 & 42.7 & $1.77\times^*$ tail / $\approx\!0\,$GB \\
\midrule
\textbf{B. Exact-Pose / Symmetric Caches (Metric Pair)} & \textbf{Baseline} & \textbf{Unilateral Bias} & \textbf{Stage~II (Ours)} & \multicolumn{3}{l}{\textbf{Seam / Leak \& Paired Test}} \\
\midrule
5B \texttt{LOCI} (\texttt{WBench} Rev\% / \texttt{MIND} PSNR) & $49.4\%$ / $13.55\,$dB & n/a / $13.81\,$dB & \textbf{$58.5\%$ / $13.89\,$dB} & \multicolumn{3}{l}{\texttt{WBench} $3$W/$6$T ($p{=}.25$, Closed $18.5\%$); \texttt{MIND} vs.\ Neg.\ $33/17, p{=}.00091$} \\
14B Real 6-DoF GT ($n{=}10$, DINO / PSNR) & $.470$ / $10.83\,$dB & $.424^\ddagger$ / $10.86$ & \textbf{$.500$ / $11.35\,$dB} & \multicolumn{3}{l}{$|\Delta p_R|{=}3.1{\times}10^{-5}$; vs.\ Unil.\ PSNR $p{=}.006$ (vs.\ Nat.\ n.s.$^\ddagger$; legacy $12c$ seam)} \\
\texttt{WorldTrace Field+LM} ($264$c, DINO / PSNR) & $.651$ / $12.42\,$dB & n/a & \textbf{$.708$ / $13.54\,$dB} & \multicolumn{3}{l}{$12/12$ scenes ($p{=}4.9{\times}10^{-4}$); parity time; peak MAD $+.88$ ($p{=}.0068$)} \\
\bottomrule
\multicolumn{7}{@{}p{0.99\textwidth}@{}}{\scriptsize $^*$Neg.\ bias also snaps ($390.1\,$px, Entry $.4025$, Flow $31.57$). $1.77\times^*$ is $n{=}1$ street-tail (App.\ Fig.~\ref{fig:app_vid_car}). $^\dagger$C2 rerun (cached \texttt{DA3-GIANT-1.1}, $+2.13\,$GB offl./$+10.30\,$GB est.\ co-res.); $C4$ mean $1.23\times/1.26\times$ reflects contention on $s_{00}$--$s_{02}$ (med.\ $1.15\times/1.22\times$, VO $3.1\,$s; faster than \texttt{Re-Aim} $12/12, p{=}4.9{\times}10^{-4}$). $^\ddagger$Neg.\ bias leaks $+6.71\,$pp into $p_R$ ($p{=}.014$); 6-DoF vs.\ Native n.s.\ ($p{=}.49/.065$), legacy-$12c$ LPIPS $p{=}.027$. \texttt{LOCI}: \texttt{MIND} $p{=}8.1{\times}10^{-11}$; \texttt{WBench} pair DS $p{=}.005$, expl.\ Idle $p{=}.027$.}
\end{tabular}}
\end{table*}

Having established full-system closure on 5B action loops with nominal lookup, we next isolate how much drift latent calibration alone removes on 14B local-window caches when the remaining return angle is known, and whether Stage~II readout transfers atop external retrieval baselines.

\begin{table*}[t]
\centering
\caption{\textbf{Cross-Architecture Scope and Failure Boundaries Across Five Additional Streaming World Models ($1.3$B--$14$B; plus \texttt{LongLive}).}
Full tables in Appendix~\ref{app:extensions} and~\ref{app:wc_l3_prelim}.}
\label{tab:boundaries_all}
\setlength{\tabcolsep}{2.8pt}
\renewcommand{\arraystretch}{0.75}
\scriptsize
\begin{tabular}{@{}>{\raggedright\arraybackslash}p{0.17\textwidth}>{\raggedright\arraybackslash}p{0.14\textwidth}>{\raggedright\arraybackslash}p{0.40\textwidth}>{\raggedright\arraybackslash}p{0.25\textwidth}@{}}
\toprule
\textbf{Backbone / Bench.} & \textbf{Arch.\ Regime} & \textbf{Observed Outcome} & \textbf{Diagnostic Boundary} \\
\midrule
\texttt{Lyra-2} 14B (1m, $24$s) & Warped FramePack & Pose-gated native RoPE fixes HF-RoPE regressions; DS $p{=}.039$, Closed flat ($20.4\%$) & \textbf{Warped-cache saturation:} 3D conditioning anchors geometry \\
\texttt{WorldCrafter-Fast} 14B & Implicit 3D \texttt{RepEnc} & 1m \omt{} drops Closed ($73.0{\to}66.7\%$); 5m blind ($K4$) \omt{} lifts Closed $43.0{\to}56.4\%$ ($p{=}.0038$, DS $-23.3\%$, motion $p{\ge}.16$); \texttt{WMB-Dyn} $0/60$; $K5$ patch-max $44.2\%$ fewer false prom.\ ($5/24$ resets) & \textbf{Blind 5m \omt{} \& $K5$ limit:} \omt{} drives $66.5\%$ share; $5/24$ residual boundary vs.\ newest \\
\texttt{LingBot-World 2.0} 1.3B & Causal KV $+$ CPU & Strict Closed stalls ($3.2$--$4.8\%$); Idle/RTE spike via seam snaps & \textbf{Small-backbone drift:} native RRE ($19.9^\circ$) defeats readout \\
\texttt{Matrix-Game-2.0} 1.3B & Sliding KV window & \texttt{LoopBench} DINO $10$W--$1$T--$0$L vs.\ \texttt{WT-LM} ($11/11$ vs.\ \texttt{Scalar}; MAD $+6.13$); \texttt{WBench} $0\%$ Closed & \textbf{Unmasked closed-loop jump:} full-frame pull spikes flow residual \\
\texttt{SANA-WM} / 14B \texttt{ORBIA} & Hybrid / 3D parallax & \texttt{SANA-WM} 384f PSNR $+.036\,$dB ($p{=}.039$, DINO $.598$); \texttt{ORBIA} VO smooth ($9.50$), \texttt{Re-Aim} $4.2\times$ flow ($39.75$) & \textbf{Linear cap \& parallax:} $15/20$ linear layers; pure-rot.\ mask hard-cuts at close depth \\
\bottomrule
\end{tabular}
\end{table*}

\paragraph{14B Loops, Static Gain, and \texttt{Re-Aim} (Table~\ref{tab:wave1}A).}
At true entry $f_{189}$, unilateral bias ($.4025$) and uncalibrated Stage~II ($.4996$) snap harshly (Fig.~\ref{fig:teaser}a; street capture in App.\ Fig.~\ref{fig:app_vid_car}).
Static $1/\hat{\rho}$ scaling leaves ${>}118\,$px error on $4/12$ scenes; scripted Stage~I VO cuts error $67\%$ ($27.8$ vs.\ $84.8\,$px, $p{=}.0425$; Static edges Flow/SIFT).
Against causal \texttt{Re-Aim} \citep{karaomer2026reaim} (cached \texttt{DA3-GIANT-1.1}, 1.36B params vs.\ uncached \texttt{DA3NESTED}; App.\ Table~\ref{tab:app_c2_reaim}), scripted VO cuts error ($26.9$ vs.\ $68.7\,$px, $p{=}.0093$), peak flow ($19.13$ vs.\ $26.59, p{=}.0024$), and luminance spikes ($p{=}.00098$) at half the runtime ($0.99\times$ vs.\ $1.97\times$) and lower VRAM ($+0.008$ vs.\ $+2.13\,$GB offl./$+10.30\,$GB est.\ co-res.), while \texttt{Re-Aim} wins revisit LPIPS ($.563$ vs.\ $.627, p{=}.0425$).
\cFourSummaryNote{}
Under pure rotation, optional \texttt{+Edge} (App.~\ref{app:pseudocode}) cuts entry LPIPS below \texttt{Attn-Only} ($p{=}4.9{\times}10^{-4}$), lifts Native DINOv2 ($11/12, p{=}.00098$), and passes continuity on $10/12$ scenes.
On 3D-parallax \texttt{ORBIA} ($n{=}8$, App.\ Table~\ref{tab:app_c2_reaim}B), \texttt{Re-Aim} spikes flow $4.2\times$ ($39.75$ vs.\ $9.50, p{=}.0078$) and halves \texttt{qc} SIFT ($p{=}.0156$) at $2.72\times$ time (VO \texttt{q0} DINOv2 $.457$ vs.\ $.508$ Native, $p{=}.38$).

\begin{figure*}[t!]
  \centering
  \includegraphics[width=0.47\textwidth]{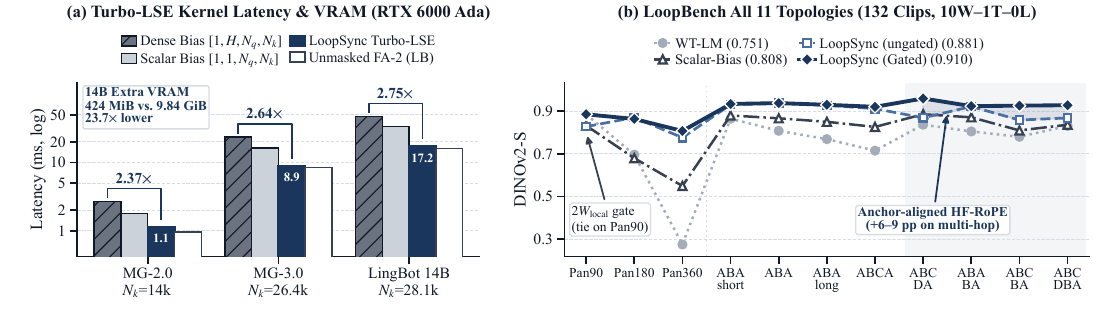}
  \caption{\textbf{\texttt{Turbo-LSE} long-context scaling and \texttt{LoopBench} generalization.}
  \textit{Left:} RTX~6000 Ada (BF16, pre-split): \texttt{Turbo-LSE} stays within $+6.5$--$19.4\%$ of unmasked attention for $N_k{\ge}14{,}040$ (full 8-shape $+6.5$--$69.8\%$, Appendix Table~\ref{tab:app_sys8}), saving up to $9.42\,$GiB ($8.89\,$GiB sliced) and running $2.37$--$2.75\times$ faster than dense BF16 masks.
  \textit{Right:} Exact-pose \texttt{LoopBench} (gated DINOv2, $11$ topologies, $132$ clips/arm): $10$W--$1$T--$0$L vs.\ \texttt{WT-LM} and $11/11$ vs.\ \texttt{Scalar-Bias}.}
  \label{fig:sys_loopbench}
\end{figure*}

\paragraph{5B \texttt{LOCI}, Real 6-DoF 14B, and \texttt{WorldTrace} (Table~\ref{tab:wave1}B).}
On \texttt{LOCI}, Stage~II ($b_A{=}0$) lifts \texttt{WBench} Revisit ($49.4\%{\to}58.5\%, p{=}.25$; Closed $18.5\%$, expl.\ Idle $p{=}.027$) and beats negative bias on \texttt{MIND}-50 ($p{=}.00091$; $+3$ boosting edges LPIPS, $p{=}.0091$).
On real 14B 6-DoF ($n{=}10$), \omt{} cuts $|\Delta p_R|$ ${>}2{,}100\times$ vs.\ negative bias and lifts PSNR ($p{=}.006$; n.s.\ vs.\ Native $p{\ge}.065$, legacy-$12c$ LPIPS $p{=}.027$).
Atop full \texttt{WorldTrace Field+Landmark} \citep{wu2026worldtrace}, \omt{} lifts $12/12$ scenes in DINOv2/LPIPS/PSNR at parity time ($+.88$ peak MAD, $p{=}.0068$).

\subsection{Cross-Architecture Boundaries and \texttt{Turbo-LSE} Efficiency}
\label{sec:exp_boundaries}
\label{sec:exp_sys}

Auditing five further backbones (plus \texttt{LongLive} and 60s \texttt{WorldKV}, App.~\ref{app:extensions}--\ref{app:v17_supp}) reveals four boundaries (Table~\ref{tab:boundaries_all}): warped 3D conditioning saturates \texttt{Lyra-2}; 1.3B models fail under drift or jumps; $15/20$ linear layers cap \texttt{SANA-WM} and parallax limits edge blending on \texttt{ORBIA}; and 60s \texttt{WorldKV} walks ($n{=}12$, App.\ Table~\ref{tab:app_wkv_60s}) lift DINOv2/KonIQ ($p{\le}.00098$) while slowing \texttt{Step15} ($p{=}.0269$, $1/12$ guard).

\paragraph{5-Min Blind \omt{} Attribution ($K4$) and Dynamic Edits ($K5$).}
On blind $96$-session \texttt{WorldCrafter-Fast} \texttt{unseen\_96} ($K4$, App.\ Table~\ref{tab:wc_l3}B; full-120 omits \texttt{Official}), \omt{} atop fixed adaptive raw routing lifts Closed $+13.38\,$pp ($43.03\%{\to}56.41\%, p{=}.0038$; $66.5\%$ share), cuts DreamSim $-23.3\%$ ($p{=}5.2{\times}10^{-8}$), and leaves motion unchanged ($p{\ge}.159$; full-120 $+13.82\,$pp, $p{=}.0015$).
Single-loop \texttt{WorldMemBench Dynamic} ($60{\times}3$, App.\ Table~\ref{tab:app_p0_wc_dyn}) logs $0/60$ resets vs.\ $26/60$ for blind earliest ($1{,}020/1{,}020$ single-visit hits).
On $24$ two-visit edit cases ($K5$, $216$ slots, App.\ Table~\ref{tab:app_k5_multivisit}), global $L_2$ mis-promotes $77/216$ ($9/24$ resets), whereas a $4{\times}4$ patch-max floor cuts false promotions $44.2\%$ ($43/216, 5/24$ resets; $p{=}.0258$ vs.\ global, $24/24$ vs.\ earliest), leaving a $5/24$ boundary vs.\ newest ($p{=}.0069$).

\paragraph{\texttt{Turbo-LSE} Execution Cost and End-to-End Overhead ($K6b$).}
Figure~\ref{fig:sys_loopbench} reports RTX~6000 Ada BF16 microbenchmarks (App.\ Table~\ref{tab:app_sys8}) and \texttt{LoopBench}.
At 14B ($N_k{=}28\text{k}$), dense masks take $47.41\,$ms ($10{,}072\,$MiB) vs.\ $15.96\,$ms unmasked; pre-split \texttt{Turbo-LSE} takes $17.23\,$ms ($2.75\times, +8.0\%, -9.42\,$GiB; $+6.5$--$19.4\%$ for $N_k{\ge}14\text{k}$, 8-shape $+6.5$--$69.8\%$), and sliced \texttt{Mono} takes $18.27\,$ms ($2.59\times, -8.89\,$GiB).
End to end, scripted 14B VO ($0.99\times$) and \texttt{LOCI} ($+2.1\,$GB) match baselines, pure-Ada \texttt{MG-3.0} Step-0 takes $368.3\,$s vs.\ $397.7\,$s ($+0.49\,$GB), and \kSixbTimingNote{} (saving $2.60\,$s/chunk on $324/576$ intervened chunks via contiguous FlashAttention dispatch; App.~\ref{app:mg3_gates}).

%% file: v24_icml_sections/sec5_related.tex
\section{Related Work}
\label{sec:related}

\paragraph{KV-Cache Systems and External Observers.}
Systems methods curb KV memory via paging, quantization, or tree compression---\texttt{WorldPager} \citep{worldpager}, \texttt{DraftKV} \citep{draftkv2026}, \texttt{Quant VideoGen} \citep{qvg2026}, \texttt{TempoKV} \citep{tempokv2026}, \texttt{ReelCache} \citep{reelcache2026}, \texttt{SAMR} \citep{samr2026}, \texttt{Future Forcing} \citep{luo2026futureforcing}, and \texttt{SedimentKV} \citep{sedimentkv2026}---without correcting skew or crowding; \texttt{Turbo-LSE} extends partitioned FP32 LSE merging \citep{ye2025flashinfer,draftkv2026} with an $O(HN_q)$ mass solve.
For drift control, \texttt{Re-Aim} \citep{karaomer2026reaim} runs external \texttt{DA3} without KV readout and \texttt{WorldZero} \citep{ren2026worldzero} post-trains weights; \loopsync{} uses zero-extra-model latent feedback (\S\ref{sec:exp_local}).

\paragraph{RoPE Steering, Attention Biasing, and Memory-Trained Models.}
\texttt{WorldKV} \citep{worldkv} retrieves by nominal pose; \texttt{Closing the Loop} \citep{ma2026closingloop} uses external depth and a spatial Gaussian key penalty (distinct from our stale negative-bias control, \S\ref{sec:diag_kl}), while \texttt{SpotLight} \citep{venkateswaran2026spotlight} motivates our positive-bias probe.
Temporal RoPE methods---\texttt{RIFLEx} \citep{zhao2025riflex}, \texttt{Deep Forcing} \citep{yi2026deepforcing}, \texttt{Infinity-RoPE} \citep{yesiltepe2026infinityrope}, \texttt{MemRoPE} \citep{kim2026memrope}, \texttt{WorldTrace} \citep{wu2026worldtrace}, and \texttt{RePhase Forcing} \citep{chen2026rephase}---lack partition-invariant transfer (distinct from quantization key stealing, \citealp{tuncer2026quantizedkeys}).
Orthogonally, autoregressive diffusion \citep{wan2025,yin2025causvid,huang2025selfforcing,rollingforcing2025,framepack2025,skyreelsv2_2025,song2025historyguided,chen2026contextforcing,zhang2026memoryforcing} powers memory-trained models \citep{xiao2025worldmem,yu2025contextasmemory,li2025vmem,relic2025,memflow2025,nam2026worldcam,xiang2026viewrope,wu2026geometryforcing,chen2026memanchor} and training-time trade-offs (\texttt{ReWorld}, \citealp{reworld2026}), whereas \loopsync{} targets frozen inference across public backbones \citep{wang2026matrixgame3,lyra2_2026,worldcrafter2026,loci2026,sana_wm,hla_wm} and benchmarks \citep{duan2025worldscore,ye2026mind,worldmembench2026,ying2026wbenchlong} (App.\ Table~\ref{tab:related_pos}).

%% file: v24_icml_sections/sec6_conclusion.tex
\section{Limitations and Conclusion}
\label{sec:conclusion}

\paragraph{Limitations.}
(1)~\emph{Controls:} $K6a$ separates Excess ($p{\le}.019$) while L1 Closed remains uncertain ($p{=}.077/.191$); L2 omits those controls/Ada timing; 3-seed/\texttt{WorldMemBench} use step-0; L1 \texttt{Official} is unpatched; \texttt{full\_L3\_120} omits \texttt{Official}.
(2)~\emph{Seams \& geometry:} Stage~I targets yaw; \texttt{+Edge} cuts under \texttt{ORBIA} parallax; 5B gains carry modest KonIQ/seam-LP shifts ($+.0097$ 1m, $+.0119$ 3m bare, $+.022$ \texttt{WorldMemBench}); \texttt{LOCI} expl.\ Idle rises ($p{=}.027$); legacy 6-DoF ($12c$)/\texttt{WC} ($32{+}33k$) scripts keep old offsets.
(3)~\emph{Boundaries:} steering saturates on \texttt{Lyra-2}, caps on $15/20$-linear \texttt{SANA-WM}, slows 60s \texttt{WorldKV} ($1/12$ guard), fails on 1.3B, and leaves a $5/24$ edit boundary ($K5$); single-branch 14B trades DINOv2/SIFT ($p{\le}.016$); \texttt{Re-Aim} uses cached \texttt{DA3-GIANT-1.1} and wins revisit LPIPS ($p{\le}.0425$); legacy 14B capped $b_A$ one-way; \texttt{RePhase}'s selector $g(j)$ stays future work.

\paragraph{Conclusion.}
Frozen closed-loop persistence breaks when return kinematics and Softmax readout oppose each other across true causal-VAE seams.
Pairing clean-latent ZNCC calibration with cache-matched RoPE, common-cap \omt{}, and \texttt{Turbo-LSE} lifts full-scale 5B closure, cuts 14B drift without lookahead or external models, and isolates blind 5-min \omt{} gains while mapping applicable caches, seam trade-offs, and edit boundaries.

%% file: v24_icml_sections/appendix_v24_part1.tex
\section{Theory, Complete Pseudocode, and Per-Backbone Execution Specs}
\label{app:theory}

\subsection{Proof of Proposition~\ref{prop:kl3} and Exact $p_R$-Invariance}
\label{app:theory_proofs}

Let $\mathcal{K} = \mathcal{A} \sqcup \mathcal{T} \sqcup \mathcal{R}$ partition the key sequence of a visual self-attention head into recalled anchor keys $\mathcal{A}$, stale recent keys $\mathcal{T}$, and the preserved residual block $\mathcal{R}$.
When no explicit frame sink is separated (single-stream \texttt{WorldKV}), $\mathcal{R} = \mathcal{C}$ (current-chunk self-attention alone); when fixed frame sinks $\mathcal{S}$ coexist alongside a separate anchor bank $\mathcal{A}$ (\texttt{LOCI} and \texttt{SANA-WM}), $\mathcal{R} = \mathcal{C} \sqcup \mathcal{S}$; and in anchor-free open-horizon Regime~II (\texttt{MG-2.0} 90s and \texttt{LongLive} 60s), $\mathcal{S}$ takes the role of $\mathcal{A}$ while $\mathcal{R} = \mathcal{C}$.
For any fixed query $q$, let $P^*$ denote the oracle attention distribution (with $\mathcal{A}$ placed at the active recency offset) and $P$ denote a candidate distribution over the same valid key set $\mathcal{K}$ with strictly positive block masses $p_G = \sum_{k \in G} P(k)$ and $p_G^* = \sum_{k \in G} P^*(k)$ for $G \in \{\mathcal{A}, \mathcal{T}, \mathcal{R}\}$.
Define total history share $h = p_A + p_T = 1 - p_R$ ($h^* = p_A^* + p_T^* = 1 - p_R^*$) and conditional anchor share within history $r = p_A / h$ ($r^* = p_A^* / h^*$).

\paragraph{Proof of Proposition~\ref{prop:kl3} (Exact 3-Way KL Identity).}
Factoring each token probability as $P(k) = p_G\,P(k \mid G)$ for $k \in G$ and similarly $P^*(k) = p_G^*\,P^*(k \mid G)$ gives the group-conditional chain rule:
{\footnotesize
\begin{align}
  D_{\mathrm{KL}}(P^* \| P)
  &= \sum_{G \in \{\mathcal{A}, \mathcal{T}, \mathcal{R}\}} \sum_{k \in G} p_G^*\,P^*(k \mid G) \nonumber\\
  &\qquad\times \left[\ln\frac{p_G^*}{p_G} + \ln\frac{P^*(k \mid G)}{P(k \mid G)}\right] \nonumber\\
  &= \sum_{G} p_G^* \ln\frac{p_G^*}{p_G} \nonumber\\
  &\qquad + \sum_{G} p_G^*\, D_{\mathrm{KL}}\!\big(P^*(\cdot \mid G)\,\|\,P(\cdot \mid G)\big).
  \label{eq:app_kl_step1}
\end{align}}
Substituting $(p_A, p_T, p_R) = (h r,\, h(1{-}r),\, 1{-}h)$ and $(p_A^*, p_T^*, p_R^*) = (h^* r^*,\, h^*(1{-}r^*),\, 1{-}h^*)$ expands the group divergence into two nonnegative binary KL terms:
{\footnotesize
\begin{align}
  \sum_{G} p_G^* \ln\frac{p_G^*}{p_G}
  &= h^* r^* \ln\frac{h^* r^*}{h r}
   + h^*(1{-}r^*) \ln\frac{h^*(1{-}r^*)}{h(1{-}r)} \nonumber\\
  &\qquad + (1{-}h^*) \ln\frac{1{-}h^*}{1{-}h} \nonumber\\
  &= \underbrace{h^* \ln\frac{h^*}{h} + (1{-}h^*) \ln\frac{1{-}h^*}{1{-}h}}_{D_{\mathrm{KL}}(h^* \| h)} \nonumber\\
  &\qquad + h^*\!\underbrace{\left[r^* \ln\frac{r^*}{r} + (1{-}r^*) \ln\frac{1{-}r^*}{1{-}r}\right]}_{D_{\mathrm{KL}}(r^* \| r)}.
  \label{eq:app_kl_step2}
\end{align}}
Combining Eqs.~\eqref{eq:app_kl_step1}--\eqref{eq:app_kl_step2} establishes Eq.~\eqref{eq:kl3} identically.
Across all $30$ layers and $3$ denoising steps on \texttt{Matrix-Game-2.0} \texttt{Swap3} ($n{=}4$), Eq.~\eqref{eq:kl3} matches to numerical precision ($\max\text{err} = 2.09{\times}10^{-12}$) on the \texttt{ZeroMask} query trajectory ($0.3361\,$nats total: $56.5\%$ anchor-vs.-stale routing $h^* D_{\mathrm{KL}}(r^*\|r)$, $34.4\%$ intra-group divergence, and $9.1\%$ history-vs.-self shift $D_{\mathrm{KL}}(h^*\|h)$); on the \texttt{Swap} query trajectory ($0.3456\,$nats), the shares are $55.1\%$, $38.1\%$, and $6.9\%$.

\paragraph{Scalar $p_R$ Leakage, Exact $p_R$-Invariance, and Clipped-$b_A$ Residual.}
Let $Z_X = \sum_{k \in X} \exp(s_k)$ for $X \in \{\mathcal{A}, \mathcal{T}, \mathcal{R}\}$ using \emph{post-$K$, pre-bias} logits $s_k = q^\top k / \sqrt{D}$ within a single forward call, and $Z = Z_A + Z_T + Z_R$ so $p_X = Z_X / Z$.
Applying blockwise biases $(b_A, b_T, 0)$ releases stale mass $d = p_T(1 - e^{b_T}) \ge 0$ (for $b_T \le 0$) and absorbs anchor mass $a = p_A(e^{b_A} - 1) \ge 0$ (for $b_A \ge 0$), scaling the partition function by
{\small
\begin{equation}
  \frac{Z'}{Z} = p_A e^{b_A} + p_T e^{b_T} + p_R = 1 - d + a.
  \label{eq:app_zratio}
\end{equation}}
\emph{(i)~Scalar negative bias ($b_A{=}0, b_T{<}0$).}
Here $a{=}0$, so $Z'/Z = 1 - d < 1$ and
{\footnotesize
\begin{equation}
  \Delta p_R = p_R' - p_R = p_R\!\left(\frac{1}{1-d} - 1\right) = p_R\,\frac{d}{1 - d} > 0,
\end{equation}}
which is Eq.~\eqref{eq:pr_leak}. Because $p_R' / p_A' = p_R / p_A$, when $p_R \approx 0.65$--$0.75 \gg p_A$, over $75\%$ of suppressed stale mass leaks into $\mathcal{R}$ instead of reaching $\mathcal{A}$.

\emph{(ii)~Capacity-coupled vs.\ one-way-clipped \omt{}.}
Setting $d = \min\!\big(w_{\mathrm{eff}}(p_T{-}\tau),\, p_A(e^{b_{A,\mathrm{cap}}}{-}1)\big)$ first and back-solving both $b_T = \ln(1 - d/p_T)$ and $b_A = \ln(1 + d/p_A)$ (Eq.~\eqref{eq:omt_closed_form}) enforces $a = d$, $Z'/Z = 1$, and $\Delta p_R = 0$ identically even when $p_A$ reaches its cap.
In the one-way-clipped execution used in our earlier 14B runs (real-world 6-DoF, synthetic \texttt{W5}, street \texttt{Single}/\texttt{Edge}, and the 8-shape microbenchmark, where $b_T$ is solved first and $b_A$ is clipped independently at $b_{A,\mathrm{cap}}{=}1.5$), whenever $b_A$ clips, the anchor absorbs $a = p_A(e^{b_{A,\mathrm{cap}}}{-}1) < d$, leaving residual $\Delta p_R = p_R(d{-}a)/(1{-}d{+}a) > 0$.
Because the quadratic gate $w_{\mathrm{qs}} = p_A^2/(p_A^2+\tau_a^2)$ throttles $d$ when $p_A$ is small, even this one-way variant keeps mean $|\Delta p_R| = 3.1{\times}10^{-5}$ across $4{,}160$ active 14B real 6-DoF forwards ($>2{,}100\times$ tighter than \texttt{Scalar-Bias}'s $0.0672$).

\paragraph{Exactness of 3-Block FlashAttention-LSE (\texttt{Turbo-LSE}).}
For any head $h$ and query $q$, let $\ell_X = \ln\sum_{k \in X} e^{s_k}$ and $o_X = \sum_{k \in X} e^{s_k - \ell_X} v_k$ be the natural-log LSE and output returned by an unmasked FlashAttention-2 call on block $X \in \{\mathcal{A}, \mathcal{T}, \mathcal{R}\}$.
Since $(b_A, b_T, 0)$ is constant across tokens within each block $X$ for a fixed $(h, q)$, biased logits $s_k' = s_k + b_X$ shift $\ell_X' = \ell_X + b_X$ while leaving $o_X$ unchanged:
{\footnotesize
\begin{align}
  o'(q) &= \frac{\sum_X \sum_{k \in X} e^{s_k + b_X} v_k}{\sum_X \sum_{k \in X} e^{s_k + b_X}} \nonumber\\
        &= \sum_{X \in \{\mathcal{A}, \mathcal{T}, \mathcal{R}\}} e^{\ell_X' - \ell'}\,o_X,
\end{align}}
with $\ell' = \mathrm{logaddexp}(\ell_A', \mathrm{logaddexp}(\ell_T', \ell_R))$.
This avoids materializing any $[B, H, N_q, N_k]$ bias matrix and keeps extra VRAM strictly $O(HN_qD)$ for pre-split blocks.

\subsection{Complete Pseudocode and Per-Backbone Execution Specs}
\label{app:pseudocode}

Below are the exact executable listings for Stage~I closed-loop latent-ZNCC visual odometry (Listing~1A: scripted-loop 14B controller, Eq.~\eqref{eq:vo_gain_law}; Listing~1B: strictly causal 5B controller, Eq.~\eqref{eq:causal_vo_law}) and Stage~II zero-mask 3-block \texttt{Turbo-LSE} (Listing~2), followed by Table~\ref{tab:app_exec} mapping all evaluated streaming backbones to their exact executed code variants (\texttt{Exec-A}--\texttt{Exec-D}).

\vspace{2pt}
{\setlength{\fboxsep}{3.0pt}%
\noindent\fcolorbox{black!22}{panelbg}{%
\begin{minipage}{\dimexpr\linewidth-2\fboxsep-2\fboxrule\relax}
\ttfamily\fontsize{6.3pt}{7.2pt}\selectfont
\color{black!65}\# Listing 1A: Stage I Scripted-Loop 1-DoF Latent VO (14B, Eq. 7)\color{black}\\
def stage1\_plan\_and\_observe(x\_vis, s\_out, nom\_rem\_deg, gain\_hat,\\
\hspace*{1.2em}g\_prev, g\_min=.45, g\_max=1.15, dg\_max=.25):\\
\hspace*{0.6em}if at\_terminal\_hold: return R\_cmd = I\_3 \color{black!65}\# zero lag\color{black}\\
\hspace*{0.6em}g\_raw = (max(0., s\_out * x\_vis) / max(1e-4, nom\_rem\_deg)) / gain\_hat\\
\hspace*{0.6em}g = clip(g\_raw, g\_min, g\_max)\\
\hspace*{0.6em}if g\_prev is not None:\\
\hspace*{1.2em}g = clip(g, g\_prev - dg\_max, g\_prev + dg\_max)\\
\hspace*{0.6em}R\_cmd = [Exp(g * Log(R\_nom\_rel[t])) for t in chunk\_c]\\
\hspace*{0.6em}rebuild\_conditioning(R\_cmd) \color{black!65}\# denoise \& t=0 commit\color{black}\\
\hspace*{0.6em}\color{black!65}\# After chunk c denoises clean latents z\_c:\color{black}\\
\hspace*{0.6em}for (z\_prev, z\_cur) in pairs(z\_c):\\
\hspace*{1.2em}dw, corr = zncc\_subpix(z\_prev, z\_cur, dh=3, dw=24)\\
\hspace*{1.2em}if corr >= 0.30:\\
\hspace*{1.8em}x\_vis += dw; update\_ema(gain\_hat, dw, R\_cmd)\\
\hspace*{0.6em}return x\_vis, gain\_hat, g
\end{minipage}}}

\vspace{4pt}
{\setlength{\fboxsep}{3.0pt}%
\noindent\fcolorbox{black!22}{panelbg}{%
\begin{minipage}{\dimexpr\linewidth-2\fboxsep-2\fboxrule\relax}
\ttfamily\fontsize{6.3pt}{7.2pt}\selectfont
\color{black!65}\# Listing 1B: Stage I Strictly Causal Latent Yaw VO (5B MG-3.0, Eq. 6)\color{black}\\
def stage1\_causal\_yaw\_step(dyaw\_cmd, has\_strafe, yaw\_cmd\_cum,\\
\hspace*{1.2em}yaw\_obs\_cum, gain\_R=0.90, gain\_L=0.65, fx\_lat=...):\\
\hspace*{0.6em}scale = 1.0\\
\hspace*{0.6em}if (not has\_strafe) and abs(dyaw\_cmd) >= 2.0:\\
\hspace*{1.2em}corr = 0.60 * clip(yaw\_cmd\_cum - yaw\_obs\_cum, -22.0, 22.0)\\
\hspace*{1.2em}dyaw\_des = dyaw\_cmd + corr\\
\hspace*{1.2em}lo, hi = (0.35*dyaw\_cmd, 2.20*dyaw\_cmd) if dyaw\_cmd > 0 else (2.20*dyaw\_cmd, 0.35*dyaw\_cmd)\\
\hspace*{1.2em}dyaw\_des = clip(dyaw\_des, lo, hi)\\
\hspace*{1.2em}g\_dir = gain\_R if dyaw\_cmd > 0 else gain\_L\\
\hspace*{1.2em}scale = clip((dyaw\_des / dyaw\_cmd) / max(g\_dir, 0.30), 0.55, 2.15)\\
\hspace*{0.6em}dyaw\_app = scale * dyaw\_cmd \color{black!65}\# apply to chunk mouse yaw \& Pluecker\color{black}\\
\hspace*{0.6em}\color{black!65}\# After chunk c denoises clean latents z\_c (dh<=3, dw<=18, corr>=0.30):\color{black}\\
\hspace*{0.6em}dyaw\_obs = sum(-deg(atan2(dw, fx\_lat)) for valid pairs in z\_c)\\
\hspace*{0.6em}if not has\_strafe: yaw\_cmd\_cum += dyaw\_cmd\\
\hspace*{0.6em}if (not has\_strafe) and n\_valid >= max(3, len(z\_c)//2):\\
\hspace*{1.2em}if abs(dyaw\_cmd) >= 2.0:\\
\hspace*{1.8em}yaw\_obs\_cum += dyaw\_obs\\
\hspace*{1.8em}if abs(dyaw\_app) >= 6.0:\\
\hspace*{2.4em}r = clip(dyaw\_obs / dyaw\_app, 0.30, 1.60)\\
\hspace*{2.4em}if dyaw\_cmd > 0: gain\_R = 0.65*gain\_R + 0.35*r else: gain\_L = 0.65*gain\_L + 0.35*r\\
\hspace*{1.2em}else: yaw\_obs\_cum += 0.25 * clip(dyaw\_obs, -5.0, 5.0)\\
\hspace*{0.6em}return scale, yaw\_cmd\_cum, yaw\_obs\_cum, gain\_R, gain\_L
\end{minipage}}}

\vspace{4pt}
{\setlength{\fboxsep}{3.0pt}%
\noindent\fcolorbox{black!22}{oursbg!55}{%
\begin{minipage}{\dimexpr\linewidth-2\fboxsep-2\fboxrule\relax}
\ttfamily\fontsize{6.0pt}{6.9pt}\selectfont
\color{black!65}\# Listing 2: Stage II Zero-Mask 3-Block Turbo-LSE (O\_MT)\color{black}\\
def loopsync\_turbo\_lse(q, kA, vA, kT, vT, kR, vR,\\
\hspace*{1.2em}r, g\_step=1.0, tau=.02, tau\_a=.03, bA\_cap=1.5):\\
\hspace*{0.6em}if kA.shape[2]==0 or kT.shape[2]==0:\\
\hspace*{1.2em}return fa(q, cat(kA, kT, kR), cat(vA, vT, vR))\\
\hspace*{0.6em}oA, lA = fa\_lse(q, kA, vA) \color{black!65}\# HF-rotated kA (if local-win)\color{black}\\
\hspace*{0.6em}oT, lT = fa\_lse(q, kT, vT); oR, lR = fa\_lse(q, kR, vR)\\
\hspace*{0.6em}la = logaddexp(lA, logaddexp(lT, lR)) \color{black!65}\# FP32\color{black}\\
\hspace*{0.6em}pA = exp(lA - la).clamp(1e-6, 1 - 1e-6)\\
\hspace*{0.6em}pT = exp(lT - la).clamp(1e-4, 1 - 1e-4)\\
\hspace*{0.6em}w = (pA**2 / (pA**2 + tau\_a**2)) * r * g\_step\\
\hspace*{0.6em}act = (pT > tau) \& (w > 1e-6)\\
\hspace*{0.6em}d0 = (w * (pT - tau)).clamp(min=0.)\\
\hspace*{0.6em}d = where(act, minimum(d0, pA * (exp(bA\_cap) - 1.)), 0.)\\
\hspace*{0.6em}bT = log((1. - d / pT).clamp(min=1e-6)).clamp(-12., 0.)\\
\hspace*{0.6em}bA = log(1. + d / pA) \color{black!65}\# exact Z'/Z == 1\color{black}\\
\hspace*{0.6em}lAp, lTp = lA + bA, lT + bT\\
\hspace*{0.6em}lp = logaddexp(lAp, logaddexp(lTp, lR))\\
\hspace*{0.6em}out = exp(lAp-lp)[...,None]*oA + exp(lTp-lp)[...,None]*oT\\
\hspace*{0.6em}return (out + exp(lR-lp)[...,None]*oR).to(q.dtype)
\end{minipage}}}
\vspace{3pt}

\begin{table*}[t]
\centering
\caption{\textbf{Exact Executed Per-Backbone \loopsync{} Specifications Across All Evaluated Streaming World Models ($1.3$B--$14$B).} Every Wan-family backbone shares $D{=}128, c_t{=}22, c_{\mathrm{HF}}{=}11$; hybrid \texttt{SANA-WM} uses $D{=}112$ with $c_t{=}20$ (\texttt{MAIN}) and half-RoPE $c_t{=}10$ (\texttt{CAM}).}
\label{tab:app_exec}
\setlength{\tabcolsep}{2.0pt}
\renewcommand{\arraystretch}{0.92}
\fontsize{6.3}{7.3}\selectfont
\begin{tabular}{@{}>{\raggedright\arraybackslash}p{0.115\textwidth}>{\raggedright\arraybackslash}p{0.135\textwidth}cc>{\raggedright\arraybackslash}p{0.07\textwidth}>{\raggedright\arraybackslash}p{0.215\textwidth}>{\raggedright\arraybackslash}p{0.085\textwidth}>{\raggedright\arraybackslash}p{0.15\textwidth}@{}}
\toprule
\textbf{Backbone} & \textbf{Executed Variant} & \textbf{Layers} & \textbf{$H/D$} & \textbf{$c_t/c_{\mathrm{HF}}$ (Ch.)} & \textbf{Gate \& Hyperparameters} & \textbf{Seam $r(f_q)$} & \textbf{Control / Boundary} \\
\midrule
\texttt{LingBot 14B} (B) & \texttt{Exec-A}: Per-query 3-Block LSE & 40/40 & 40/128 & 22/11 (3) & Synth: $\mathrm{gap}{\ge}4,\text{rot}{\le}10^\circ,t{\le}1.5\text{m},\omega{\le}5^\circ$; Real: $\text{rot}{\le}35^\circ,t{\le}2.5\text{m}$; $\tau{=}.02,\tau_a{=}.03,b_{A,\mathrm{cap}}{=}1.5$ & \texttt{MildB0}: $[.35,.75,1]$ & Single-stream visual + Pl\"ucker KV \\
\texttt{LOCI 5B} (A) & \texttt{Exec-C}: \texttt{perhead\_pagate} ($b_A{=}0$) & 15 SM + 15 KDA & 24/128 & 22/11 (5) & Frustum/VPR; HF \texttt{GAP=2}/LF \texttt{GAP=8}; $\tau_a{=}.15{\cdot}n_{\mathrm{anc}}/16, b_A{=}0$; \texttt{Gated} triggers at $\bar{p}_T^{(0)}{\ge}.108$ & $b_0{=}0$: $[0,1,1,1,1]$ & Separate \texttt{camera\_attn} ($b_{\mathrm{ctrl}}{=}0$); KDA untouched \\
\texttt{MG-3.0 5B} (A, non-KV) & \texttt{Exec-A}: Per-query 3-Block LSE & 30/30 BiDir. & 24/128 & 22/0 (14) & FoV retrieval + Stage~I yaw VO; $w_{\mathrm{qs}}$ ($\tau{=}.02,\tau_a{=}.03,b_{A,\mathrm{cap}}{=}1.5$); un-damped default (opt.\ step-0) & $f_0{=}0$, $[.40,.80,1]$ & Decoupled action path ($b_{\mathrm{ctrl}}{=}0$); native RoPE \\
\texttt{Lyra-2 14B} (B, FramePack) & \texttt{Exec-A}: Per-query 3-Block LSE & 40/40 BiDir. & 40/128 & 22/0 (20) & Causal pose-gated spatial slots; $\tau{=}.02,\tau_a{=}.03,b_{A,\mathrm{cap}}{=}1.5$; Ada FP8 + Zero-OOM & $f_0{=}0$, $[.40,.80,1]$ & Native FramePack RoPE ($t{\in}[0,44]$); warped saturation \\
\texttt{WorldCrafter 14B} (B, 3D) & \texttt{Exec-A} / Hybrid Raw Routing & 40/40 pyr. & 40/128 & 22/0 (9) & Pyramid spans ($60/240/960$); 1-min \omt{} hurts; 5-min raw override evaluated without \omt{} (newest/earliest) and with \omt{} (\texttt{dynamic\_safe}) & $f_0{=}0$, $[.40,.80,1]$ & Native bounded RoPE ($t{\in}[0,16]$); implicit 3D boundary \\
\texttt{MG-2.0 1.3B} (A, Reg.~I) & \texttt{Exec-B}: Sampled per-head ($n_{\mathrm{sub}}{=}32$) & 30/30 causal & 12/128 & 22/11 (3) & $\Delta t{>}2W_{\mathrm{local}}$ ($12$), $s_m{\ge}.90$, $4{\times}4$ dyn.\ gate, opt.\ $V$ ($\lambda{=}.25$ LB); $b_{A,\mathrm{cap}}{=}8.0$ & $r{\equiv}1$ & Decoupled key/mouse cross-attn ($b_{\mathrm{ctrl}}{=}0$) \\
\texttt{MG-2.0} 90s / \texttt{LongLive} 60s & \texttt{Exec-D}: Cap.-coupled 3-Block LSE & 30/30 causal & 12/128 & 22/0$^\dagger$ (3) & Frame-Sink $\mathcal{S}$ target ($b_{\mathrm{base}}{=}{-}0.5, b_{S,\mathrm{cap}}{=}1.5$); exact $\Delta p_{\mathrm{Cur}}{=}0$ at capacity & $b_0{=}0$: $[0,1,1]$ & Text/action cross-attn untouched; HF-RoPE off$^\dagger$ \\
\texttt{SANA-WM 2.66B} (C) & \texttt{Exec-B}: Sampled per-head ($n_{\mathrm{sub}}{\le}64$) & 5 SM + 15 GDN & 20/112 & 20/10$^\ddagger$ (3) & Applied on both \texttt{MAIN} and \texttt{CAM} Softmax branches ($\tau{=}.02$; frame~0 native SDPA) & $b_0{=}0$: $[0,1,1]$ & 15/20 GDN untouched; \texttt{CAM} steered \\
\bottomrule
\end{tabular}
\vspace{2pt}
\parbox{\textwidth}{\scriptsize $^\dagger$In Regime~II, HF-RoPE on trained Frame-Sinks is disabled (\texttt{L3} falsification, Appendix~\ref{app:extensions}). $^\ddagger$\texttt{SANA-WM} CAM branch uses UCPE half-RoPE ($56$ dims $\Rightarrow c_t{=}10, c_{\mathrm{HF}}{=}5$).}
\end{table*}

\FloatBarrier
\section{Qualitative Video Filmstrip Gallery}
\label{app:visuals}

\begin{figure*}[t]
  \centering
  \includegraphics[width=\textwidth]{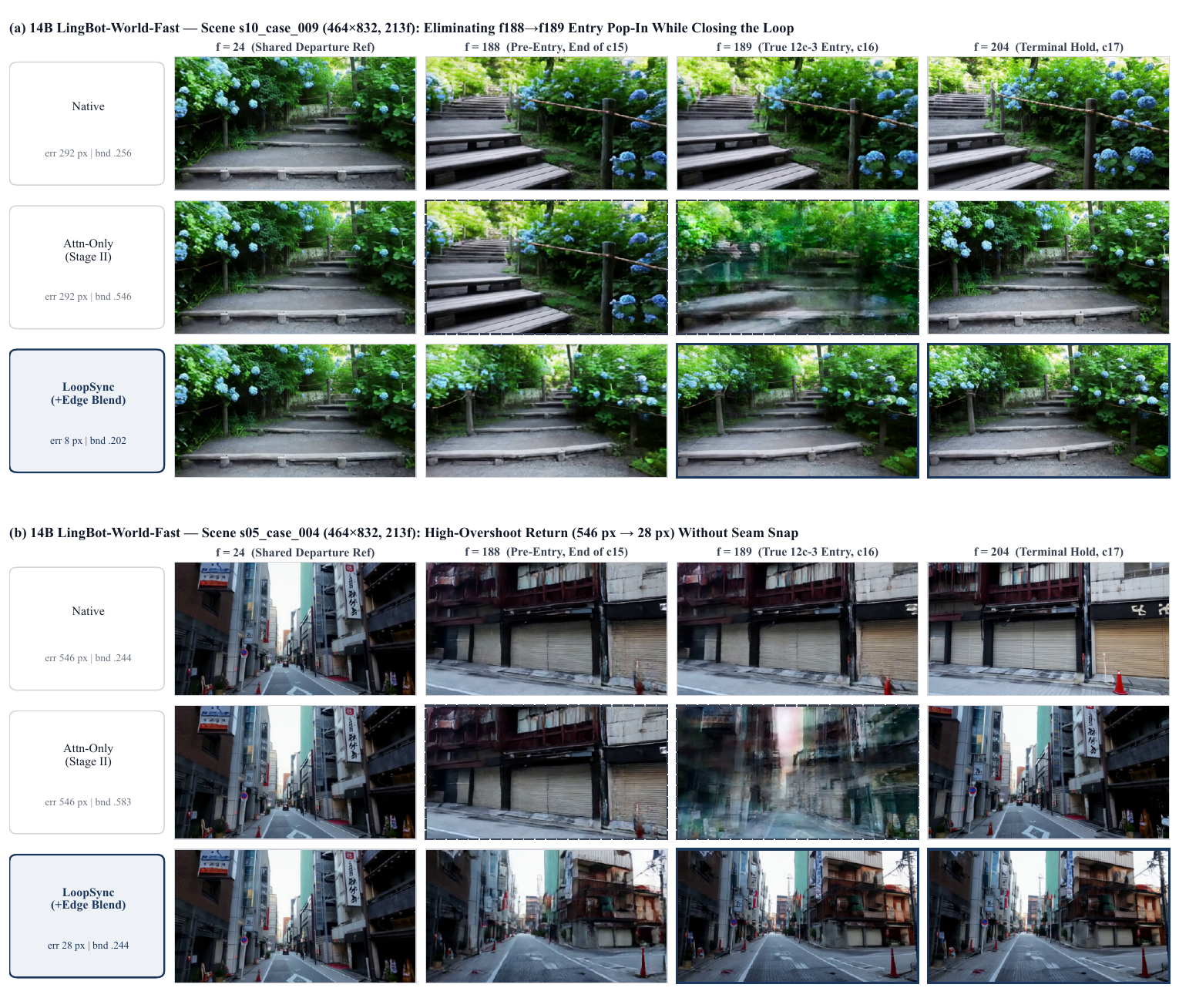}
  \caption{\textbf{Qualitative Filmstrips on 14B \texttt{LingBot-World-Fast} ($464{\times}832$, $213\,$f):} \textbf{(a)}~\texttt{s10\_case\_009} and \textbf{(b)}~\texttt{s05\_case\_004}. All arms share an identical outbound prefix through chunk $10$. \texttt{Native} overshoots past the origin by $292$--$546\,$px, while \texttt{Attn-Only} (Stage~II without VO; $40\,$px drift on $s_{10}$, $484\,$px on $s_{05}$) snaps back to the departure scene in a single frame between $f_{188}$ and $f_{189}$ (dashed border; \texttt{bnd189} LPIPS $.546 / .583$). \loopsync{} (\texttt{+Edge Blend}) aligns the return camera online and restricts strong injection to newly disoccluded edges, closing within $8$--$28\,$px while keeping $f_{188}{\to}f_{189}$ smooth (navy solid border; \texttt{bnd189} $.202 / .244$).}
  \label{fig:app_vid_wkv}
\end{figure*}

\begin{figure*}[t]
  \centering
  \includegraphics[width=\textwidth]{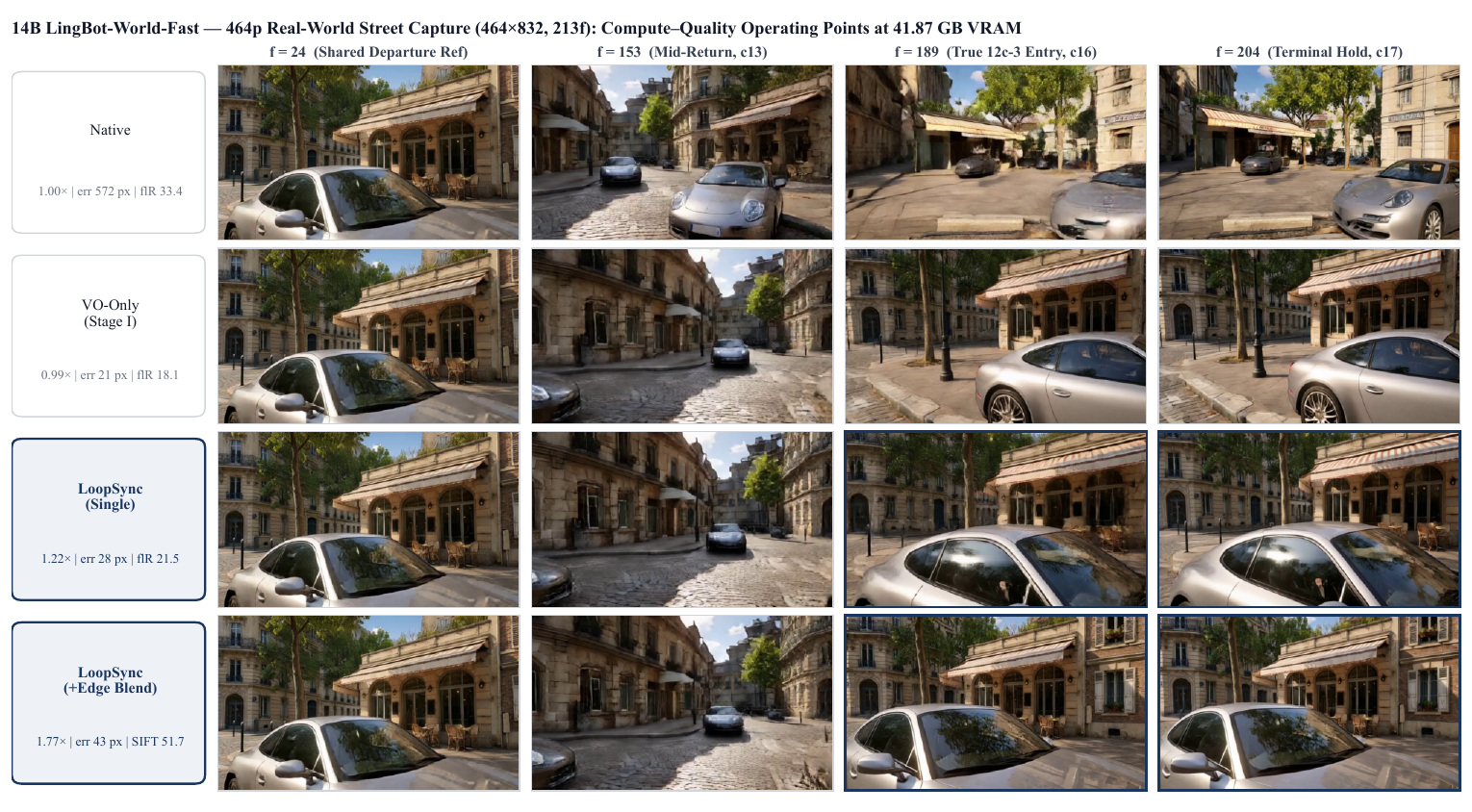}
  \caption{\textbf{Four-Arm Operating Points on 14B $464\text{p}$ Real-World Street Capture ($464{\times}832$, $213\,$f):} Direct frame comparison at $f{=}24$ (departure reference), $f{=}153$ (mid-return), $f{=}189$ (true $12c{-}3$ entry), and $f{=}204$ (hold). \texttt{Native} drifts $572\,$px past the starting viewpoint ($1.52\times$ return overshoot). \texttt{VO-Only} ($0.99\times$ wall time) cuts closure error to $20.5\,$px and lowers peak flow residual from $33.4{\to}18.1$. \loopsync{} (\texttt{Single}, $1.22\times$) adds projective $K$ and gentle step-0 \omt{} while staying smoother than \texttt{Native} (\texttt{flR} $21.5$), and \loopsync{} (\texttt{+Edge Blend}, $1.77\times$) reaches $51.7$ SIFT inliers at identical $41.87\,$GB peak VRAM (metrics in Table~\ref{tab:app_car_orbia}a).}
  \label{fig:app_vid_car}
\end{figure*}

\begin{figure*}[t]
  \centering
  \includegraphics[width=\textwidth]{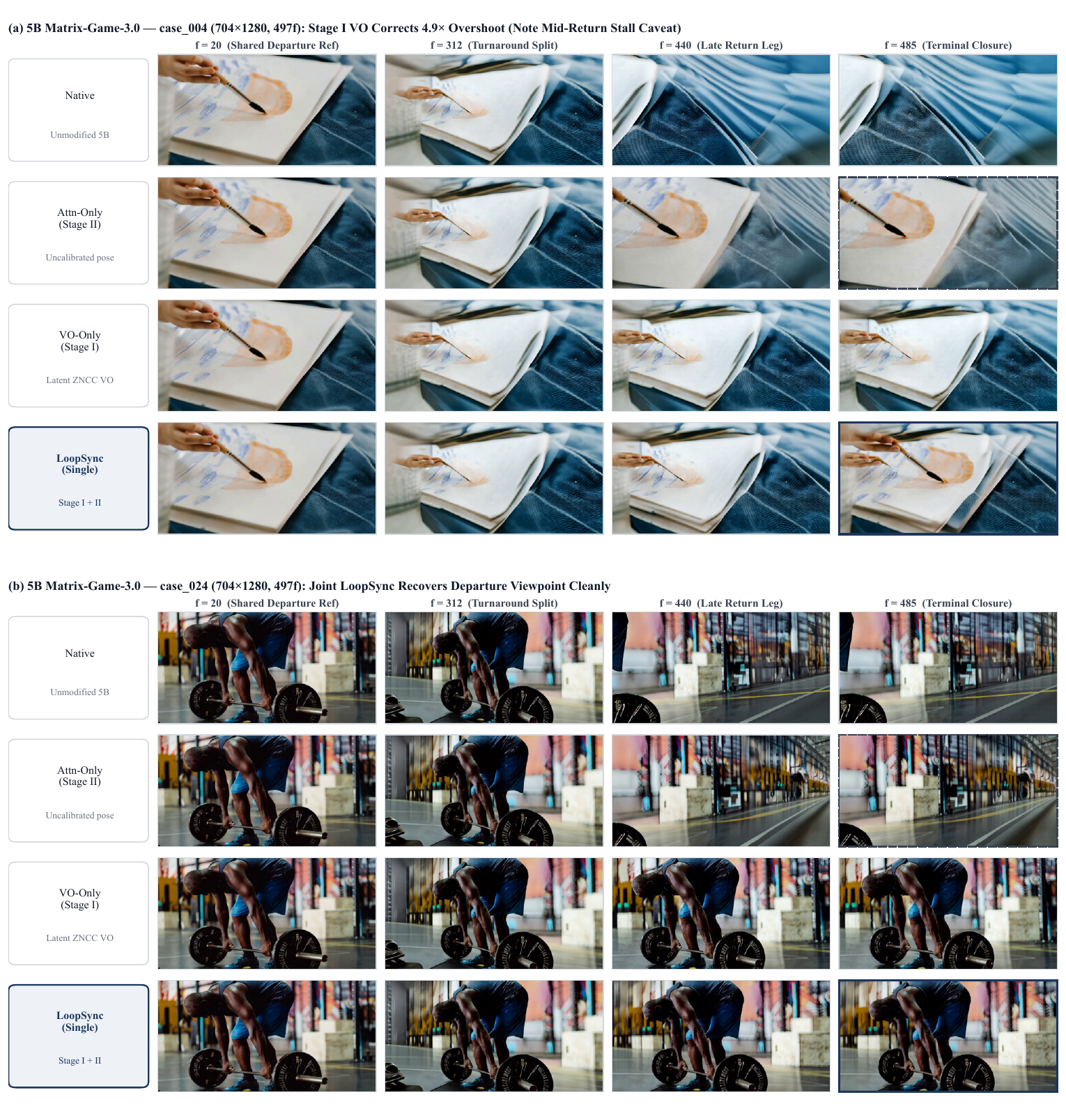}
  \caption{\textbf{Qualitative Filmstrips on 5B \texttt{Matrix-Game-3.0} ($704{\times}1280$, $497\,$f):} \textbf{(a)}~\texttt{case\_004} and \textbf{(b)}~\texttt{case\_024}. Both \texttt{Native} and \texttt{Attn-Only} overshoot severely on the return leg ($4.9\times$ mean return/outbound gain across $n{=}8$). Stage~I \texttt{VO-Only} and joint \loopsync{} (\texttt{Single}) land cleanly back on the $f{=}20$ departure view at $f{=}485$. We note transparently that on low-displacement cases like \texttt{case\_004}, Stage~I VO produces a temporary mid-return pause over $f{=}340..420$ as bounded gain clamps.}
  \label{fig:app_vid_mg3}
\end{figure*}

\begin{figure*}[t]
  \centering
  \includegraphics[width=\textwidth]{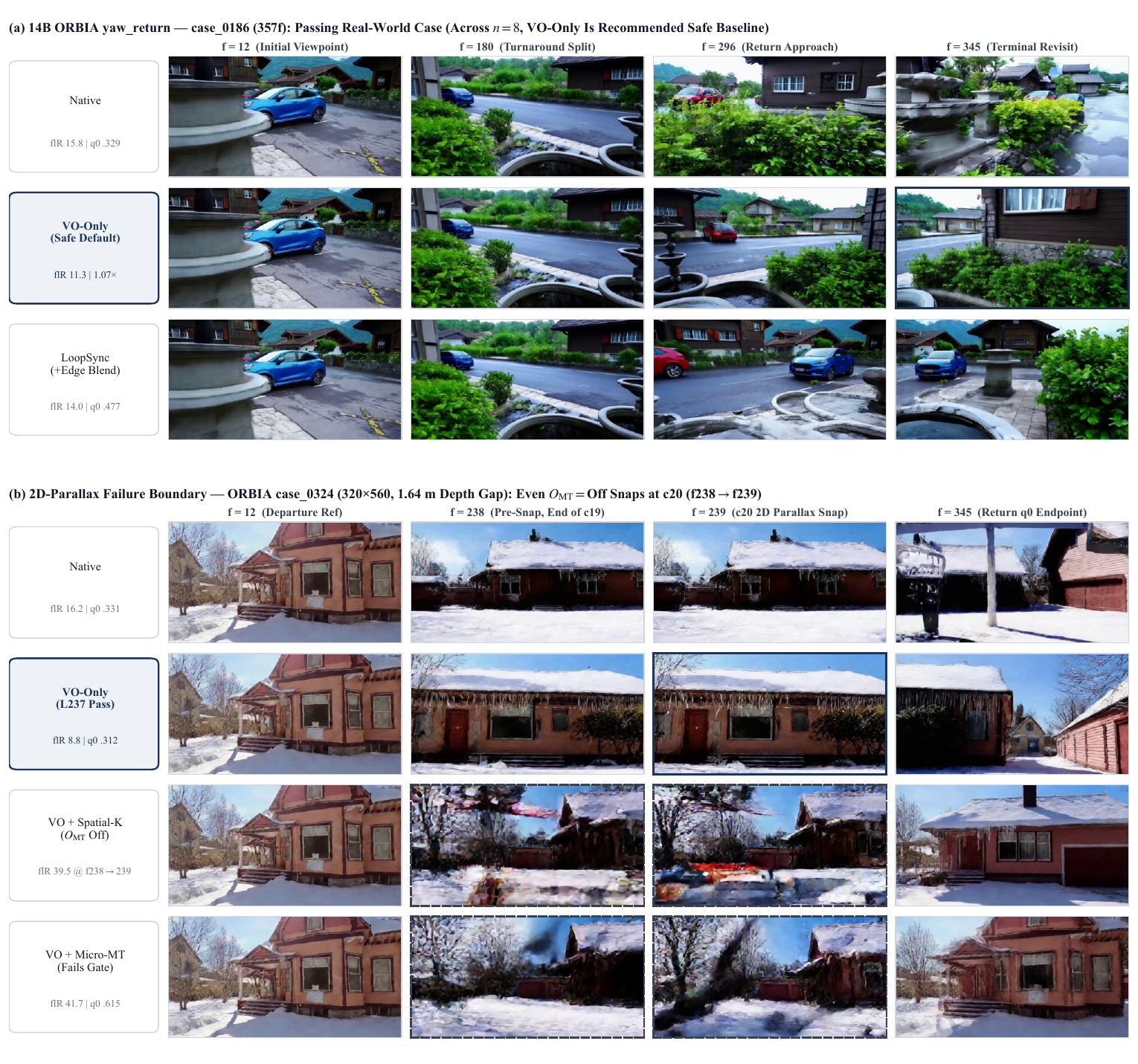}
  \caption{\textbf{14B \texttt{ORBIA} Multi-Source Rollouts and 2D-Parallax Failure Diagnosis ($357\,$f):} \textbf{(a)}~On passing real-world yaw loop \texttt{case\_0186}, \loopsync{} (\texttt{+Edge Blend}) sharpens endpoint recall (DINO $.329{\to}.477$) with lower flow residual than \texttt{Native} ($14.0$ vs.\ $15.8$), though across all $n{=}8$ cases \texttt{VO-Only} remains our recommended zero-hard-cut baseline. \textbf{(b)}~On the wide 2D oval loop \texttt{case\_0324} ($320{\times}560$, $1.64\,$m $t_z$ depth offset between outbound and return), even pure \texttt{VO + Spatial-K} with \omt{} disabled snaps at $f_{238}{\to}f_{239}$ (\texttt{flR} $39.5$; dashed border) because 2D planar RoPE shifts closer outbound features onto a further-back return camera, confirming the scope boundary of 2D-shift alignment.}
  \label{fig:app_vid_orbia}
\end{figure*}

To inspect both loop closure and single-frame continuity directly on rendered pixels, Figures~\ref{fig:app_vid_wkv}--\ref{fig:app_vid_orbia} extract unedited keyframes from our generated rollout videos across four distinct settings:
(1)~14B \texttt{LingBot-World-Fast} Full-12 ($464{\times}832$, Figure~\ref{fig:app_vid_wkv}), highlighting the true Wan-VAE boundary $f_{188}{\to}f_{189}$ where \texttt{Attn-Only} teleports abruptly while \loopsync{} (\texttt{+Edge Blend}) arrives smoothly;
(2)~14B $464\text{p}$ real-world street capture (Figure~\ref{fig:app_vid_car}), contrasting four post-prefix tail-generation operating points (\texttt{Native}, \texttt{VO-Only}, \texttt{Single}, \texttt{+Edge Blend}; $41.87\,$GiB cumulative pre-decode peak);
(3)~5B non-KV \texttt{Matrix-Game-3.0} ($704{\times}1280$, Figure~\ref{fig:app_vid_mg3}), showing Stage~I VO correcting $4.9\times$ return overshoot; and
(4)~14B multi-source \texttt{Orbia} (Figure~\ref{fig:app_vid_orbia}), pairing a passing real-world yaw loop (\texttt{case\_0186}) with our honest 2D-parallax failure diagnosis on \texttt{case\_0324} ($f_{238}{\to}f_{239}$).

\FloatBarrier
\section{Full 14B Per-Scene Tables and Extended 14B Stage~II Audits}
\label{app:perscene}

\paragraph{Complete 12-Scene 14B \texttt{LingBot-World-Fast} Table.}
Table~\ref{tab:app_wave1} lists every individual scene in our primary $n{=}12$ $464\text{p}$ \texttt{LingBot-World-Fast} (\texttt{WorldKV}) evaluation (corresponding to Table~\ref{tab:wave1}).
On $10/12$ scenes, \loopsync{} (\texttt{+Edge Blend}, abbreviated \texttt{Stk}) passes strict continuity gating while cutting closure error from $419.8{\to}78.4\,$px and cutting $c_{16}$ entry LPIPS (\texttt{bnd189}) from $.4996$ (\texttt{Attn-Only}) and $.4025$ (\texttt{Scalar-Bias}) down to $.2166$ ($12/12$ wins vs.\ both, $p{=}4.9{\times}10^{-4}$).
The two scenes where \texttt{+Edge Blend} trips the offline safety audit (\texttt{s00\_worldkv}, where $x_0$-blending perturbs VO tracking to $307.1\,$px, and \texttt{s06\_case\_005}, where \texttt{maxFlRes} rises from $14.0{\to}18.2$) are explicitly marked.

\begin{table*}[t]
\centering
\caption{\textbf{Per-Scene 14B \texttt{LingBot-World-Fast} Full-12 Breakdown ($464{\times}832/848$, $213\,$f, \texttt{seed=42}).} Reports net closure error $|\text{err}|$ (px), true Wan-VAE entry LPIPS (\texttt{bnd189}), peak optical-flow residual (\texttt{maxFlRes} over $f_{128..212}$), return DINOv2, and SIFT inliers vs.\ departure $f_{24}$.}
\label{tab:app_wave1}
\setlength{\tabcolsep}{2.2pt}
\renewcommand{\arraystretch}{0.82}
\scriptsize
\resizebox{\textwidth}{!}{%
\begin{tabular}{l|ccc|ccccc|cccc|cccc|cccc}
\toprule
 & \multicolumn{3}{c|}{\textbf{$|\text{err}|$ (px)$\downarrow$}} & \multicolumn{5}{c|}{\textbf{Entry \texttt{bnd189} LPIPS$\downarrow$}} & \multicolumn{4}{c|}{\textbf{\texttt{maxFlRes}$\downarrow$}} & \multicolumn{4}{c|}{\textbf{Return DINOv2$\uparrow$}} & \multicolumn{4}{c}{\textbf{Return SIFT$\uparrow$}} \\
\textbf{Scene} & \textbf{Nat} & \textbf{VO} & \textbf{Stk} & \textbf{Nat} & \textbf{Sc} & \textbf{Attn} & \textbf{VO} & \textbf{Stk} & \textbf{Nat} & \textbf{Attn} & \textbf{VO} & \textbf{Stk} & \textbf{Nat} & \textbf{Attn} & \textbf{VO} & \textbf{Stk} & \textbf{Nat} & \textbf{Attn} & \textbf{VO} & \textbf{Stk} \\
\midrule
\texttt{s00\_worldkv}$^\dagger$ & 96.4 & \textbf{1.9} & 307.1 & \textbf{.156} & .194 & .340 & .160 & .176 & 16.4 & 17.5 & \textbf{15.1} & 24.1 & .838 & \textbf{.939} & .861 & .784 & 17.3 & \textbf{65.0} & 21.3 & 26.3 \\
\texttt{s01\_case\_000} & 286.3 & \textbf{6.9} & 63.3 & .331 & .357 & .384 & .235 & \textbf{.211} & 36.2 & 36.2 & 22.8 & \textbf{21.0} & .690 & \textbf{.895} & .776 & .852 & 4.4 & \textbf{29.1} & 3.7 & 5.4 \\
\texttt{s02\_case\_001} & 493.3 & \textbf{12.4} & 69.9 & .330 & .403 & .527 & .289 & \textbf{.245} & 41.2 & 41.2 & \textbf{28.2} & 38.2 & .696 & \textbf{.935} & .748 & .888 & 4.3 & \textbf{91.9} & 4.6 & 75.3 \\
\texttt{s03\_case\_002} & 513.2 & \textbf{56.5} & 123.2 & .264 & .292 & .552 & .212 & \textbf{.196} & 13.4 & 43.5 & \textbf{11.2} & 12.4 & .548 & .917 & \textbf{.927} & .895 & 5.7 & \textbf{82.0} & 61.1 & 62.9 \\
\texttt{s04\_case\_003} & 439.1 & \textbf{15.0} & 17.2 & .256 & .329 & .510 & .239 & \textbf{.093} & 25.1 & 34.7 & 23.1 & \textbf{22.0} & .479 & \textbf{.952} & .889 & .930 & 4.6 & \textbf{93.1} & 46.0 & 53.0 \\
\texttt{s05\_case\_004} & 546.1 & 48.7 & \textbf{27.6} & .244 & .637 & .583 & \textbf{.228} & .244 & 26.9 & 40.6 & \textbf{25.8} & 26.9 & .459 & \textbf{.952} & .664 & .762 & 5.3 & \textbf{120.9} & 5.4 & 6.1 \\
\texttt{s06\_case\_005}$^\dagger$ & 386.4 & 23.0 & \textbf{12.7} & .176 & .299 & .426 & .148 & \textbf{.139} & 14.0 & 21.8 & \textbf{11.6} & 18.2 & .386 & .887 & \textbf{.890} & .868 & 4.6 & 58.4 & 51.1 & \textbf{63.4} \\
\texttt{s07\_case\_006} & 571.6 & \textbf{3.1} & 59.4 & .224 & .344 & .531 & \textbf{.217} & .230 & 12.7 & 38.6 & 11.4 & \textbf{9.2} & .737 & .929 & .941 & \textbf{.944} & 5.1 & \textbf{63.0} & 44.4 & 38.0 \\
\texttt{s08\_case\_007} & 426.6 & \textbf{43.8} & 66.7 & .289 & .611 & .511 & \textbf{.196} & .343 & 31.1 & 31.1 & \textbf{18.5} & 25.4 & .549 & \textbf{.938} & .822 & .912 & 5.0 & \textbf{116.4} & 4.1 & 53.6 \\
\texttt{s09\_case\_008} & 440.2 & 60.1 & \textbf{55.1} & .424 & .453 & .572 & .310 & \textbf{.277} & 37.7 & 39.5 & 28.2 & \textbf{26.7} & .653 & \textbf{.917} & .844 & .858 & 5.6 & \textbf{138.7} & 8.9 & 36.3 \\
\texttt{s10\_case\_009} & 292.3 & 46.5 & \textbf{8.0} & .256 & .614 & .546 & \textbf{.155} & .202 & 28.4 & 37.3 & \textbf{20.1} & 24.2 & .811 & \textbf{.953} & .539 & .911 & 5.0 & \textbf{72.6} & 4.9 & 17.3 \\
\texttt{s11\_case\_010} & 545.9 & \textbf{15.4} & 130.6 & .216 & .297 & .514 & \textbf{.160} & .244 & 19.5 & 25.8 & \textbf{13.5} & 23.2 & .701 & \textbf{.899} & .886 & .874 & 4.7 & \textbf{94.9} & 80.1 & 74.9 \\
\midrule
\rowcolor{oursbg} \textbf{Mean ($n{=}12$)} & 419.8 & \textbf{27.8} & 78.4 & .264 & .403 & .500 & \textbf{.212} & .217 & 25.2 & 34.0 & \textbf{19.1} & 22.6 & .629 & \textbf{.926} & .816 & .873 & 6.0 & \textbf{85.5} & 28.0 & 42.7 \\
\bottomrule
\multicolumn{21}{@{}p{0.99\textwidth}@{}}{\scriptsize $^\dagger$Offline safety audit flags \texttt{s00\_worldkv} and \texttt{s06\_case\_005} ($10/12$ pass). Paired static constant-gain control ($g^*{=}1/1.394$, zero VO, $n{=}12$): mean $|\text{err}|{=}84.8\,$px (per-scene \texttt{ret/out} $0.770$--$1.123$, leaving $118$--$211\,$px error on $4/12$ scenes), \texttt{bnd189} $.214$, \texttt{maxFlRes} $17.5$, DINO $.771$, SIFT $42.2$; online \texttt{VO} cuts $|\text{err}|$ by $-57.0\,$px ($p{=}.0425$). Abbreviations: \texttt{Nat}=\texttt{Native}, \texttt{Sc}=\texttt{Scalar-Bias}, \texttt{Attn}=\texttt{Attn-Only}, \texttt{VO}=\texttt{VO-Only}, \texttt{Stk}=\loopsync{} (\texttt{+Edge Blend}).} \\
\end{tabular}}
\end{table*}

\paragraph{464p Street Capture, \texttt{Orbia} Per-Case Breakdown, 3-Case Refined-Mask Negative Audit, and \texttt{case\_0324}.}
Table~\ref{tab:app_car_orbia} consolidates all four detailed 14B real-world and multi-source evaluations:
(a)~the $464\text{p}$ real-world street capture comparing \texttt{Native}, \texttt{VO-Only}, \loopsync{} (\texttt{Single}), \loopsync{} (\texttt{+Edge Blend}), and uncalibrated \texttt{Attn-Only};
(b)~all $8$ paired \texttt{Orbia yaw\_return} cases alongside our 3-case refined-mask negative audit (\texttt{case\_0005/0186/0555}), showing that tightening the disocclusion mask still trails \texttt{VO-Only} on \texttt{maxFlRes} ($24.86/17.80/8.94$ vs.\ $5.63/11.27/7.64$); and
(c)~the 2D oval loop \texttt{Orbia case\_0324} ($1.64\,$m depth offset), where \texttt{VO-Only} passes late smoothness (\texttt{L237 flR} $8.82 < 11.96$) while both \texttt{VO+Spatial-K} (\omt{} off) and \texttt{VO+Micro-MT} snap at $f_{238}{\to}f_{239}$ (\texttt{flR} $39.5/41.7$).

\begin{table*}[t]
\centering
\caption{\textbf{Detailed 14B Street Capture, \texttt{Orbia} Per-Case ($n{=}8$), 3-Case Refined-Mask Negative Audit, and 2D-Parallax \texttt{case\_0324}.}}
\label{tab:app_car_orbia}
\setlength{\tabcolsep}{2.2pt}
\renewcommand{\arraystretch}{0.82}
\scriptsize
\begin{subtable}[t]{0.49\textwidth}
\centering
\caption{14B $464\text{p}$ Street Capture ($213\,$f, post-prefix tail time, $41.87\,$GiB pre-decode peak)}
\resizebox{\textwidth}{!}{%
\begin{tabular}{lccccccc}
\toprule
\textbf{Arm ($464{\times}832$)} & \textbf{Err} & \textbf{Ret/Out} & \textbf{bnd189} & \textbf{flR} & \textbf{DINO} & \textbf{SIFT} & \textbf{Wall (s)} \\
\midrule
\texttt{Native} & 571.8 & $1.520\times$ & .1144 & 33.43 & .700 & 7.7 & 174.4 \\
\texttt{Attn-Only} (ref.) & 489.8 & $1.445\times$ & .4143 & 33.85 & \textbf{.923} & \textbf{89.4} & n/a \\
\texttt{VO-Only} & \textbf{20.5} & \textbf{0.981$\times$} & \textbf{.0842} & \textbf{18.07} & .735 & 26.4 & \textbf{172.2} \\
\rowcolor{oursbg} \textbf{\loopsync{} (\texttt{Single})} & 28.3 & $1.026\times$ & .1016 & 21.47 & .753 & 27.1 & 211.9 \\
\rowcolor{oursbg} \textbf{\loopsync{} (\texttt{+Edge Blend})} & 43.0 & $1.039\times$ & .0973 & 29.70 & .796 & 51.7 & 308.9 \\
\bottomrule
\end{tabular}}
\end{subtable}\hfill
\begin{subtable}[t]{0.49\textwidth}
\centering
\caption{2D Oval Loop \texttt{Orbia case\_0324} ($320{\times}560$, $1.64\,$m $t_z$ Gap)}
\resizebox{\textwidth}{!}{%
\begin{tabular}{lcccccc}
\toprule
\textbf{Arm ($357\,$f, \texttt{case\_0324})} & \textbf{Gate} & \textbf{F177 flR} & \textbf{L237 flR} & \textbf{q0 DINO} & \textbf{q0 PSNR} & \textbf{FB Ratio} \\
\midrule
\texttt{Native} & Ref & 16.19 & 11.96 & .331 & 8.16 & $1.378\times$ \\
\texttt{VO-Only} & L237 Pass & 32.61$^\dagger$ & \textbf{8.82} & .312 & 8.13 & $1.164\times$ \\
\texttt{VO + Spatial-K} (\omt{} off) & Fail & 39.53$^\ddagger$ & 39.53$^\ddagger$ & .478 & 11.32 & $0.922\times$ \\
\texttt{VO + Micro-MT} & Fail & 41.70$^\ddagger$ & 41.70$^\ddagger$ & \textbf{.615} & \textbf{12.53} & \textbf{1.096$\times$} \\
\bottomrule
\multicolumn{7}{@{}p{0.96\linewidth}@{}}{\scriptsize $^\dagger$Turnaround jump at $f_{178{\to}179}$ from abrupt $g_t{=}0.25$. $^\ddagger$2D parallax snap at $f_{238{\to}239}$ ($c_{20}$).} \\
\end{tabular}}
\end{subtable}\\[4pt]
\begin{subtable}[t]{\textwidth}
\centering
\caption{14B \texttt{Orbia yaw\_return} Full-8 Per-Case Audit + 3-Case Refined-Mask Negative Audit (\texttt{RefMask} column)}
\resizebox{\textwidth}{!}{%
\begin{tabular}{lc|ccc|ccc|cccc|ccc}
\toprule
 & \textbf{Gate} & \multicolumn{3}{c|}{\textbf{\texttt{q0\_ret\_dino}$\uparrow$}} & \multicolumn{3}{c|}{\textbf{\texttt{qc\_rev\_dino}$\uparrow$}} & \multicolumn{4}{c|}{\textbf{\texttt{maxFlRes} (Return)$\downarrow$}} & \multicolumn{3}{c}{\textbf{Stop-Seam LPIPS$\downarrow$}} \\
\textbf{Case ($357\,$f)} & \textbf{Pass} & \textbf{Nat} & \textbf{VO} & \textbf{Stk} & \textbf{Nat} & \textbf{VO} & \textbf{Stk} & \textbf{Nat} & \textbf{VO} & \textbf{Stk} & \textbf{RefMask$^*$} & \textbf{Nat} & \textbf{VO} & \textbf{Stk} \\
\midrule
\texttt{case\_0005} & No & .524 & \textbf{.818} & .792 & .351 & .537 & \textbf{.585} & 5.73 & \textbf{5.63} & 38.21 & 24.86 & \textbf{.021} & .053 & .022 \\
\texttt{case\_0026} & No & .287 & \textbf{.373} & .256 & .757 & .737 & \textbf{.774} & 9.57 & \textbf{9.08} & 16.20 & unmeas. & .046 & \textbf{.035} & .164 \\
\texttt{case\_0097} & No & .654 & .398 & \textbf{.839} & .752 & \textbf{.783} & .700 & \textbf{6.57} & 8.59 & 9.35 & unmeas. & \textbf{.084} & .147 & .316 \\
\texttt{case\_0186} & Yes & .329 & .180 & \textbf{.477} & .221 & .253 & \textbf{.303} & 15.82 & \textbf{11.27} & 13.95 & 17.80 & .315 & \textbf{.194} & .223 \\
\texttt{case\_0321} & No & .330 & .429 & \textbf{.444} & .240 & \textbf{.396} & .234 & 12.61 & \textbf{8.86} & 18.07 & unmeas. & .242 & \textbf{.235} & .255 \\
\texttt{case\_0439} & No & .571 & \textbf{.774} & .683 & .752 & \textbf{.836} & .815 & 16.35 & \textbf{15.56} & 25.10 & unmeas. & .313 & \textbf{.258} & .315 \\
\texttt{case\_0555} & Yes & .764 & \textbf{.775} & .720 & .795 & .784 & \textbf{.828} & \textbf{7.09} & 7.64 & 8.27 & 8.94 & \textbf{.184} & .227 & .249 \\
\texttt{case\_0639} & Yes & \textbf{.608} & .533 & .442 & \textbf{.891} & .842 & .839 & \textbf{4.52} & 4.96 & 4.60 & unmeas. & \textbf{.005} & .010 & .069 \\
\midrule
\rowcolor{oursbg} \textbf{Mean ($n{=}8$)} & \textbf{3/8} & .508 & .535 & \textbf{.582} & .595 & \textbf{.646} & .635 & 9.78 & \textbf{8.95} & 16.72 & unmeas. & .151 & \textbf{.145} & .201 \\
\bottomrule
\end{tabular}}
\vspace{2pt}
\parbox{\textwidth}{\scriptsize $^*$3-case refined-mask negative audit (\texttt{case\_0005/0186/0555}): tightening the mask reduces \texttt{case\_0005} ($38.2{\to}24.9$) yet worsens \texttt{case\_0186/0555} ($14.0{\to}17.8$, $8.3{\to}8.9$), trailing \texttt{VO-Only} on all 3/3. Note: the later shared-prefix C2 \texttt{Re-Aim} rerun (Appendix Table~\ref{tab:app_c2_reaim}B) re-generated \texttt{Stage1\_LatentVO} under a unified prefix harness, diverging on $5/8$ cases (\texttt{0005/0026/0186/0321/0439}; \texttt{q0 DINO} $.457$, \texttt{maxFlRes} $9.50$).}
\end{subtable}
\end{table*}

\paragraph{Extended 14B Stage~II Exact-Pose Audits ($2{\times}2$ Causal, Real 3D GT, Topologies, $b_0$ Pareto, 40-Layer Depth).}
Tables~\ref{tab:app_wkv_ae}--\ref{tab:app_wkv_depth_b0} record our six exact-pose 14B Stage~II suites:
(1)~the $n{=}12$ $2{\times}2$ causal ablation (Table~\ref{tab:app_wkv_ae}) proving $16.5\times$ super-additivity between HF-RoPE ($K$) and \omt{} ($O$) ($12/12, p{=}4.9{\times}10^{-4}$);
(2)~the real-world 3D external pixel-aligned GT benchmark (Table~\ref{tab:app_wkv_af}: $8$ Replica $+$ $2$ Tanks \& Temples $+$ $2$ zero-trigger Deep Blending), where \texttt{Scalar-Bias} leaks $6.72\%$ mass into $p_R$ and hurts \texttt{Native} ($p{=}.014$), while \loopsync{} holds $|\Delta p_R|{=}3.1{\times}10^{-5}$;
(3)~the 3-seed disjoint-support audit, incremental $V$-axis check, monotonic \texttt{spin360}, and double-return \texttt{multicycle} topologies (Table~\ref{tab:app_wkv_topo}); and
(4)~the $b_0$ transition Pareto and 40-layer depth ablation (Table~\ref{tab:app_wkv_depth_b0}), where no single third triggers recall, \texttt{L0..26} reaches $14.8\times$ additive DINO ($14.846\times$) with a frame-190 spike ($56.68$ MAD), and full depth \texttt{L0..39} removes the spike ($37.41$ MAD).

\begin{table*}[t]
\centering
\caption{\textbf{14B \texttt{WorldKV} Exact-Pose $2{\times}2$ Causal Ablation ($n{=}12$, \texttt{seed=42}):} Super-additive interaction $I_i = (K{+}O)_i - O_i - K_i + \mathrm{Nat}_i$ is strictly positive on $12/12$ scenes (exact two-sided Wilcoxon $p{=}4.9{\times}10^{-4}$).}
\label{tab:app_wkv_ae}
\setlength{\tabcolsep}{2.4pt}
\renewcommand{\arraystretch}{0.82}
\scriptsize
\resizebox{\textwidth}{!}{%
\begin{tabular}{lccccccccccccc}
\toprule
\textbf{Arm ($n{=}12$)} & \textbf{$K$/$O$} & \textbf{DINO$\uparrow$} & \textbf{PSNR$\uparrow$} & \textbf{SSIM$\uparrow$} & \textbf{LP(A)$\downarrow$} & \textbf{SIFT$\uparrow$} & \textbf{Yaw$^\circ$$\downarrow$} & \textbf{bnd192$\downarrow$} & \textbf{maxMAD$\downarrow$} & \textbf{$p_A^{(0)}{\to}p_A$} & \textbf{$p_T^{(0)}{\to}p_T$} & \textbf{$|\Delta p_R|$$\downarrow$} \\
\midrule
\texttt{Native} & $\times$/$\times$ & .6244 & 9.48 & .2126 & .6803 & 6.8 & 15.27 & .1788 & 36.21 & n/a & n/a & n/a \\
\texttt{O-Only} (\omt{}, \texttt{MildB0}) & $\times$/$\checkmark$ & .6395 & 9.66 & .2153 & .6732 & 7.8 & 15.16 & .1638 & \textbf{36.12} & .202$\to$.280 & .183$\to$.104 & .00138 \\
\texttt{K-Only} (HF-RoPE) & $\checkmark$/$\times$ & .6283 & 9.74 & .2157 & .6736 & 8.8 & 15.37 & \textbf{.1509} & 36.16 & .238$\to$.238 & .176$\to$.176 & \textbf{.00000} \\
\rowcolor{oursbg} \textbf{Stage~II ($K{+}O$)} & $\checkmark$/$\checkmark$ & \textbf{.9375} & \textbf{13.11} & \textbf{.2728} & \textbf{.5097} & \textbf{164.4} & \textbf{7.26} & .2905 & 41.86 & \textbf{.302$\to$.359} & \textbf{.112$\to$.055} & \textbf{.00010} \\
\texttt{Scalar-Bias} ($b_T{<}0,b_A{=}0$) & $\times$/sc. & .6676 & 10.24 & .2299 & .6666 & 12.2 & 10.20 & .2677 & 41.02 & unmeas. & unmeas. & .064--.094$^\dagger$ \\
\midrule
\multicolumn{13}{@{}p{0.99\textwidth}@{}}{\scriptsize \textbf{$2{\times}2$ Interaction $I$ ($n{=}12$, $12/12$ positive, $p{=}.000488$):} DINO $+.294{\pm}.139$ ($16.5\times$ additive); PSNR $+3.18{\pm}1.83\,$dB ($8.2\times$); LPIPS $-.157$ ($12.3\times$); SIFT $+154.6$ ($52.5\times$). $^\dagger$1-GPU \texttt{seed=42} range.} \\
\end{tabular}}
\end{table*}

\begin{table*}[t]
\centering
\caption{\textbf{14B \texttt{WorldKV} Real-World 3D External Pixel-Aligned GT ($12$ Environments, $48$ Videos):} Smooth 6-DoF ($8$ Replica $+$ $2$ Tanks \& Temples), $2$ sparse Deep Blending ($0$ triggers), and $p_R$ telemetry across $4{,}160$ active forwards.}
\label{tab:app_wkv_af}
\setlength{\tabcolsep}{2.4pt}
\renewcommand{\arraystretch}{0.82}
\scriptsize
\begin{subtable}[t]{0.57\textwidth}
\centering
\caption{External Pixel-Aligned GT ($n{=}10$ Smooth 6-DoF \& $n{=}12$ All)}
\resizebox{\textwidth}{!}{%
\begin{tabular}{lccccc}
\toprule
\textbf{Metric (vs.\ External GT)} & \textbf{SlidWin} & \textbf{Native} & \textbf{Scalar-Bias} & \textbf{Stage~II} & \textbf{Wilcoxon $p$ (vs.\ SW / Sc / Nat)} \\
\midrule
ALL DINOv2 ($n{=}10$) & .4132 & .4702 & .4237$^\dagger$ & \textbf{.5002} & \textbf{.027} / \textbf{.027} / .492 \\
ALL PSNR dB ($n{=}10$) & 10.141 & 10.831 & 10.863 & \textbf{11.354} & \textbf{.0020} / \textbf{.0059} / .0645 \\
ALL SSIM / LPIPS ($n{=}10$) & .374/.680 & .413/.655 & .417/.664 & \textbf{.426/.646} & \textbf{.004/.006} / .43/\textbf{.039} / .13/.13 \\
ALL / REV SIFT ($n{=}10$) & 8.7 / 7.3 & 9.2 / 8.2 & 7.2 / 5.1$^\dagger$ & \textbf{11.9 / 23.1} & .56 / \textbf{.027,.012} / .85,.70 \\
maxMAD / bndLP ($n{=}10$) & 56.1/.305 & \textbf{49.8}/.312 & 51.6/\textbf{.271} & 50.4/.343 & MAD \textbf{.037} / bnd .010,.027 \\
All Real ($n{=}12$) D/P & .363/10.17 & .412/10.81 & .373/10.84 & \textbf{.437/11.25} & D \textbf{.012}/\textbf{.027}, P \textbf{.0005}/\textbf{.006} \\
\bottomrule
\multicolumn{6}{@{}p{0.96\linewidth}@{}}{\scriptsize $^\dagger$\texttt{Scalar-Bias} degrades \texttt{Native} on DINO ($-.0465, p{=}.014$) and SIFT ($-1.98, p{=}.010$). Sparse DB ($n{=}2$): $0$ triggers, identical $.120/10.71\,$dB.} \\
\end{tabular}}
\end{subtable}\hfill
\begin{subtable}[t]{0.41\textwidth}
\centering
\caption{$p_R$ Conservation ($n{=}10$, $4{,}160$ Forwards)}
\resizebox{\textwidth}{!}{%
\begin{tabular}{lcccc}
\toprule
\textbf{Arm} & \textbf{$p_A^{(0)}{\to}p_A$} & \textbf{$p_T^{(0)}{\to}p_T$} & \textbf{$p_R^{(0)}{\to}p_R$} & \textbf{$|\Delta p_R|$} \\
\midrule
\texttt{Native} & .182$\to$.182 & .149$\to$.149 & .669$\to$.669 & .00000 \\
\texttt{Scalar-Bias} & .188$\to$.218 & .125$\to$.028 & .687$\to$.754 & .06715 \\
\rowcolor{oursbg} \textbf{Stage~II} & \textbf{.255$\to$.306} & .100$\to$.049 & \textbf{.645$\to$.645} & \textbf{.000031} \\
\bottomrule
\multicolumn{5}{@{}p{0.96\linewidth}@{}}{\scriptsize $2{,}166\times$ tighter scene-mean ($2{,}118\times$ record-weighted) vs.\ \texttt{Scalar-Bias}; $b_T/b_A{=}{-}0.59/{+}0.15$.} \\
\end{tabular}}
\end{subtable}
\end{table*}

\begin{table*}[t]
\centering
\caption{\textbf{14B \texttt{WorldKV} 3-Seed Disjoint Support ($n{=}4{\times}3$), Incremental $V$-Axis Check, Monotonic \texttt{spin360}, and Double-Return \texttt{multicycle} ($n{=}4$).}}
\label{tab:app_wkv_topo}
\setlength{\tabcolsep}{2.2pt}
\renewcommand{\arraystretch}{0.82}
\scriptsize
\begin{subtable}[t]{0.47\textwidth}
\centering
\caption{3-Seed Support (\texttt{seeds=[42,123,2026]}) \& $+V$ Check}
\resizebox{\textwidth}{!}{%
\begin{tabular}{lccccc}
\toprule
\textbf{Suite / Arm} & \textbf{DINO$\uparrow$} & \textbf{PSNR$\uparrow$} & \textbf{LP(A)$\downarrow$} & \textbf{SIFT$\uparrow$} & \textbf{$|\Delta p_R|$} \\
\midrule
s42 ($n{=}4$): \texttt{Native} & .5979 & 9.83 & .6798 & 5.5 & n/a \\
s42 ($n{=}4$): \texttt{Scalar-Bias} (1G) & .6227 & 11.31 & .6342 & 12.1 & .0799 \\
\rowcolor{oursbg} s42 ($n{=}4$): \textbf{Stage~II ($K{+}O$)} & \textbf{.9358} & \textbf{12.70} & \textbf{.5434} & 191.8 & .00010 \\
s42 ($n{=}4$): $K{+}O{+}V$ ($\lambda{=}.5$) & .9352 & 12.67 & .5457 & \textbf{203.2} & \textbf{.00006} \\
\midrule
3-Seed ($12$ clips): \texttt{Native} & .574$\pm$.028 & 9.96 & .681 & 5.2 & n/a \\
3-Seed ($12$ clips): \texttt{Scalar-Bias} & .637$\pm$.035 & 11.64 & .637 & 7.5 & .0759 \\
\rowcolor{oursbg} 3-Seed ($12$ clips): \textbf{Stage~II} & \textbf{.933$\pm$.007} & \textbf{12.62} & \textbf{.543} & \textbf{199.9} & \textbf{.000083} \\
\bottomrule
\multicolumn{6}{@{}p{0.96\linewidth}@{}}{\scriptsize Disjoint 12-clip DINO support: Stage~II $[.874,.959]$ vs.\ Nat $[.242,.777]$ / Sc $[.339,.827]$ ($12/12, p{=}.00049$; 4-scene clustered $p{=}.125$).} \\
\end{tabular}}
\end{subtable}\hfill
\begin{subtable}[t]{0.51\textwidth}
\centering
\caption{Zero-Reversal \texttt{spin360} ($249\,$f) \& \texttt{multicycle} ($381\,$f, $n{=}4$)}
\resizebox{\textwidth}{!}{%
\begin{tabular}{llccccc}
\toprule
\textbf{Topology / Window} & \textbf{Arm} & \textbf{DINO$\uparrow$} & \textbf{PSNR$\uparrow$} & \textbf{LP(A)$\downarrow$} & \textbf{SIFT$\uparrow$} & \textbf{$|\Delta p_R|$} \\
\midrule
\multirow{2}{*}{\texttt{spin360} ($0{\to}360^\circ$)} & \texttt{Native} / \texttt{Scalar} & .635/.659 & 9.83/11.14 & .682/.671 & 5.7/5.4 & n/a/.073 \\
 & \cellcolor{oursbg}\textbf{Stage~II ($K{+}O$)} & \cellcolor{oursbg}\textbf{.775} & \cellcolor{oursbg}\textbf{12.19} & \cellcolor{oursbg}\textbf{.590} & \cellcolor{oursbg}\textbf{44.2} & \cellcolor{oursbg}\textbf{.00013} \\
\midrule
\multirow{2}{*}{\texttt{multicycle} Rev1 (\texttt{c15})} & \texttt{Native} / \texttt{Scalar} & .562/.656 & 9.66/10.69 & .685/.655 & 17.4/4.6 & n/a/.072 \\
 & \cellcolor{oursbg}\textbf{Stage~II ($K{+}O$)} & \cellcolor{oursbg}\textbf{.770} & \cellcolor{oursbg}\textbf{12.11} & \cellcolor{oursbg}\textbf{.540} & \cellcolor{oursbg}\textbf{160.9} & \cellcolor{oursbg}\textbf{.00015} \\
\midrule
\multirow{2}{*}{\texttt{multicycle} Rev2 (\texttt{c29})} & \texttt{Native} / \texttt{Scalar} & .650/.611 & 10.44/\textbf{11.47} & .669/.649 & 5.7/4.7 & n/a/.078 \\
 & \cellcolor{oursbg}\textbf{Stage~II ($K{+}O$)} & \cellcolor{oursbg}\textbf{.797} & \cellcolor{oursbg}11.37 & \cellcolor{oursbg}\textbf{.605} & \cellcolor{oursbg}\textbf{126.0} & \cellcolor{oursbg}\textbf{.00006} \\
\bottomrule
\multicolumn{7}{@{}p{0.96\linewidth}@{}}{\scriptsize \texttt{Rev2 vs.\ Rev1} cross-cycle consistency: Stage~II DINO $.872$, SIFT $180.8$ ($35.5\times$ Native; $4/4$ scenes).} \\
\end{tabular}}
\end{subtable}
\end{table*}

\begin{table*}[t]
\centering
\caption{\textbf{14B \texttt{WorldKV} Transition-Boundary $b_0$ Pareto ($n{=}4$) and 40-Layer Depth Ablation ($n{=}4$, \texttt{seed=42}).}}
\label{tab:app_wkv_depth_b0}
\setlength{\tabcolsep}{2.2pt}
\renewcommand{\arraystretch}{0.82}
\scriptsize
\begin{subtable}[t]{0.47\textwidth}
\centering
\caption{Transition-Boundary $b_0$ Ramp (Synth / Real 6-DoF $n{=}4$)}
\resizebox{\textwidth}{!}{%
\begin{tabular}{lcccccc}
\toprule
\textbf{Arm ($r(f_0,f_1,f_2)$)} & \textbf{Syn D} & \textbf{Syn SIFT} & \textbf{Syn MAD} & \textbf{Real D} & \textbf{Real P} & \textbf{Real MAD} \\
\midrule
\texttt{Native} & .598 & 5.5 & \textbf{34.23} & .370 & 9.30 & \textbf{61.48} \\
\texttt{ZeroB0} $[0,1,1]$ & .670 & 51.7 & 40.14 & .428 & 9.83 & 73.23 \\
\texttt{ZeroBias\_HF} & .729 & 82.2 & 44.73 & .404 & 9.39 & 66.86 \\
\rowcolor{oursbg} \textbf{\texttt{MildB0} $[.35,.75,1]$} & .936 & 191.8 & 37.41 & .478 & \textbf{10.05} & 61.56 \\
\texttt{FullB0} $[1,1,1]$ & \textbf{.944} & \textbf{232.0} & 42.78 & \textbf{.480} & 9.92 & 66.66 \\
\bottomrule
\end{tabular}}
\end{subtable}\hfill
\begin{subtable}[t]{0.51\textwidth}
\centering
\caption{14B 40-Layer Depth Ablation ($n{=}4$: \texttt{s05, s06, s10, s11})}
\resizebox{\textwidth}{!}{%
\begin{tabular}{lcccccc}
\toprule
\textbf{Depth Band} & \textbf{Layers} & \textbf{DINO$\uparrow$} & \textbf{PSNR$\uparrow$} & \textbf{SIFT$\uparrow$} & \textbf{bnd192$\downarrow$} & \textbf{maxMAD$\downarrow$} \\
\midrule
\texttt{Native} & 0 / 40 & .5979 & 9.83 & 5.5 & .1617 & 34.23 \\
\texttt{Early} (\texttt{L0..13}) & 14 / 40 & .6287 & 9.95 & 4.7 & \textbf{.0972} & 34.23 \\
\texttt{Mid} (\texttt{L14..26}) & 13 / 40 & .5898 & 9.98 & 5.4 & .1104 & 34.23 \\
\texttt{Deep} (\texttt{L27..39}) & 13 / 40 & .5952 & 10.13 & 5.4 & .2451 & 34.23 \\
\texttt{Early+Mid} (\texttt{L0..26}) & 27 / 40 & .9349$^\dagger$ & 12.64 & 174.7 & .2603 & 56.68 \\
\rowcolor{oursbg} \textbf{\texttt{All} (\texttt{L0..39})} & \textbf{40 / 40} & \textbf{.9358} & \textbf{12.70} & \textbf{191.8} & .3180 & \textbf{37.41} \\
\bottomrule
\multicolumn{7}{@{}p{0.96\linewidth}@{}}{\scriptsize $^\dagger$\texttt{L0..26} reaches $14.8\times$ ($14.846\times$) additive over \texttt{Early+Mid} but spikes at $f_{190}$ ($56.68$ MAD); \texttt{All} cuts MAD to $37.41$.} \\
\end{tabular}}
\end{subtable}
\end{table*}

%% file: v24_icml_sections/appendix_v24_part2.tex
\FloatBarrier
\section{Extended 5B and 1.3B Stage~II Benchmarks}
\label{app:stage2_full}

\subsection{\texttt{LOCI-5B}: Official \texttt{WBench-Long}, UE5 \texttt{MIND}-50, 50-Step, 3-Seed, VPR, and Dynamic Edits}
\label{app:loci}

Tables~\ref{tab:app_loci_wbench}--\ref{tab:app_loci_50s_vpr} detail our \texttt{LOCI-5B} \citep{loci2026} benchmarks using \texttt{Exec-C} ($b_A{=}0$ per-head $p_A$-gated suppression with direct-split HF-\texttt{GAP=2}/LF-\texttt{GAP=8} RoPE).
First, on official \texttt{WBench-Long} (\texttt{dev\_L1\_24}, $24$ paired sessions against unmodified official \texttt{LOCI-5B}, seed~0; Table~\ref{tab:app_loci_wbench}), \loopsync{} lifts official session-pooled revisit success from $49.38\%{\to}58.52\%$ ($+9.14\,$pp; $3$ wins, $0$ losses, $6$ ties at $0\%/100\%$, session Wilcoxon $p{=}.25$), lifts pair-level revisit pass rate from $29/48$ ($60.4\%$) to $34/48$ ($70.8\%$, $+5$ gained / $0$ lost, exact McNemar $p{=}.0625$), reduces pair-level DreamSim from $.0985{\to}.0857$ ($30/48$, exact Wilcoxon $p{=}.0050$; session mean $.1393{\to}.1111$, $6/9$), and improves or matches RRE, RTE, and speed error across all $24$ sessions (RRE $3.28^\circ{\to}3.21^\circ$, $8/9$ on revisit sessions; RTE $10.05^\circ{\to}9.61^\circ$; speed error $.611{\to}.558$; mean gen time $76.5{\to}73.8\,$s; peak VRAM $17.0{\to}19.1\,$GB), while strict \texttt{Closed} stays flat at $18.52\%$ ($13/48$ pairs) and stationary \texttt{Idle} drift edges from $0.276{\to}0.280^\circ$/s overall with a significant increase on the $15$ exploration sessions ($30$ intervened chunks, exact Wilcoxon $p{=}.0273$).
On the longer \texttt{dev\_L2\_24} split ($24$ sessions, $100$ return pairs), single-arm \loopsync{} completes cleanly at $28.57\%$ session-pooled / $40.0\%$ pair-level revisit success ($19.41\,$GB peak VRAM, $229.5\,$s gen; unpaired single-arm telemetry, no paired official \texttt{L2} baseline evaluated).

\begin{table*}[t]
\centering
\caption{\textbf{Official \texttt{WBench-Long} \texttt{dev\_L1\_24} Paired Audit on 5B \texttt{LOCI} (Unmodified Official \texttt{LOCI-5B} vs.\ \loopsync{}, 24 Sessions, 48 Return Pairs, Seed~0).} All $9$ revisit sessions are listed individually; $0$ sessions and $0$ pairs lose pass status.}
\label{tab:app_loci_wbench}
\setlength{\tabcolsep}{2.4pt}
\renewcommand{\arraystretch}{0.82}
\scriptsize
\resizebox{\textwidth}{!}{%
\begin{tabular}{lc|cc|cc|cc|l}
\toprule
 & & \multicolumn{2}{c|}{\textbf{Revisit Success (\%)$\uparrow$}} & \multicolumn{2}{c|}{\textbf{Revisit DreamSim$\downarrow$}} & \multicolumn{2}{c|}{\textbf{Camera RRE ($^\circ$)$\downarrow$}} & \\
\textbf{Revisit Session (\texttt{dev\_L1\_24})} & \textbf{Pairs} & \textbf{Official} & \textbf{\loopsync{}} & \textbf{Official} & \textbf{\loopsync{}} & \textbf{Official} & \textbf{\loopsync{}} & \textbf{Per-Session Outcome} \\
\midrule
\texttt{L1\_excursion\_bamboo\_grove} & 1 & 0.0 & 0.0 & .4407 & \textbf{.2599} & 5.07 & \textbf{4.54} & $-41\%$ DreamSim error \\
\texttt{L1\_excursion\_castle\_great\_hall} & 6 & 100.0 & 100.0 & .0629 & \textbf{.0478} & \textbf{1.33} & 1.67 & $-24\%$ DreamSim error \\
\texttt{L1\_excursion\_market\_street} & 9 & 55.6 & \textbf{66.7} & .0881 & \textbf{.0864} & 3.13 & \textbf{2.92} & $+11.1\,$pp pass; better RRE \\
\texttt{L1\_excursion\_open\_office} & 9 & 88.9 & \textbf{100.0} & .0565 & \textbf{.0556} & 8.35 & \textbf{8.07} & $+11.1\,$pp (100\% revisit) \\
\texttt{L1\_retrace\_farm\_road\_barn} & 5 & 0.0 & \textbf{60.0} & .1414 & \textbf{.1002} & 2.13 & \textbf{1.94} & $+60.0\,$pp; $-29\%$ DreamSim \\
\texttt{L1\_retrace\_whitewashed\_alley} & 5 & 0.0 & 0.0 & .1813 & \textbf{.1469} & 4.16 & \textbf{3.86} & $-19\%$ DreamSim error \\
\texttt{L1\_shuttle\_oak\_clearing} & 3 & 0.0 & 0.0 & \textbf{.1944} & .2061 & 2.84 & \textbf{2.68} & tie pass; better RRE \\
\texttt{L1\_shuttle\_saguaro\_trail} & 3 & 100.0 & 100.0 & \textbf{.0516} & .0605 & 0.94 & \textbf{0.84} & 100\% pass; better RRE \\
\texttt{L1\_shuttle\_stone\_catacomb} & 7 & 100.0 & 100.0 & \textbf{.0365} & .0366 & 3.501 & \textbf{3.499} & 100\% pass preserved \\
\midrule
\rowcolor{oursbg} \textbf{Session Pooled ($n{=}9$ rev / $24$ all)} & \textbf{48} & 49.4\% & \textbf{58.5\% ($+9.1\,$pp)} & .1393 & \textbf{.1111} & 3.28$^\circ$ & \textbf{3.21$^\circ$} & \textbf{3/0/6 W/L/T}; RRE 8/9$^*$ on rev. \\
\rowcolor{oursbg} \textbf{Pair-Level Pooled ($n{=}48$ pairs)} & \textbf{48} & 60.4\% (29) & \textbf{70.8\% (34)} & .0985 & \textbf{.0857} & RTE $10.05^\circ$ & \textbf{9.61$^\circ$} & \textbf{$+5/0$} pairs (McNemar $.0625$); DS \textbf{$p{=}.0050$} \\
\midrule
\multicolumn{9}{@{}l@{}}{\scriptsize \textbf{Bilateral $b_A{>}0$ ablation (\texttt{Exec-A}, $24/24$ paired):} Rev.\ Excess $53.97\%$ ($31/48$ pairs), Closed drops $18.52\%{\to}16.93\%$ ($12/48$), DS $.1374$, RRE $3.27^\circ$, RTE $9.18^\circ$, Idle $0.256^\circ$/s---confirming $b_A{=}0$ (\texttt{Exec-C}) on \texttt{LOCI}.} \\
\bottomrule
\multicolumn{9}{@{}p{0.99\textwidth}@{}}{\scriptsize $^*$Verified from unrounded per-session JSON: $8/9$ revisit sessions have lower RRE (\texttt{stone\_catacomb} improves $3.5012^\circ{\to}3.4986^\circ$, displayed to 3 decimals above; $1/9$ increases on \texttt{castle\_great\_hall} $1.33^\circ{\to}1.67^\circ$). Strict \texttt{Closed} stays flat at $18.52\%$ ($13/48$ pairs); all-24 stationary \texttt{Idle} drift edges $0.276{\to}0.280^\circ$/s, with a significant increase on the $15$ exploration sessions ($30$ intervened chunks, $p{=}.0273$). Exploration subset ($n{=}15$): RRE $3.14^\circ{\to}\mathbf{3.13^\circ}$, RTE $10.58^\circ{\to}\mathbf{10.18^\circ}$, speed err $.710{\to}\mathbf{.618}$. Gen time $76.5{\to}$\textbf{73.8\,s}; peak VRAM $17.0{\to}19.1\,$GB.} \\
\end{tabular}}
\end{table*}
On official $n{=}50$ 4-step \texttt{MIND}-50 \citep{ye2026mind} ($n{=}34$ first seams, $874$ switch events; $887$ gate calls on \texttt{Gated}), unconditional \texttt{HF+pA} achieves $13.894\,$dB ($+0.347$ vs.\ \texttt{Matched-ZM}, $p{=}8.1{\times}10^{-11}$; $+0.089$ vs.\ \texttt{Scalar-Bias}, $33/17$, exact Wilcoxon $p{=}.00091$; $+0.055$ vs.\ \texttt{HardEvict}, $p{=}.044$).
We also report the constant positive-boost reference \texttt{Ref\_AnchorBoost} ($+3$ on $\mathcal{A}$: $13.957\,$dB, $.5854$ LPIPS, leading \texttt{HF+pA} by $+.062\,$dB n.s.\ $p{=}.484$ and $-.0040$ LPIPS $p{=}.0091$), illustrating the trade-off of zero positive logit injection ($b_A{=}0$).
Conflict-gated \texttt{Gated-HF} triggers on $400/887$ ($45.1\%$) switches, maximizes win rate vs.\ \texttt{Matched-ZM} ($47/3, p{=}4.2{\times}10^{-12}$), and recovers $77.6\%$ of excess all-switch seam error ($.1453{\to}.1308$).
At 50 steps ($n{=}20$, $0.816\,$ms/call $=0.80\%$ gen time), \loopsync{} wins all three $p_T(0)$ terciles ($+0.379\,$dB vs.\ \texttt{Matched-ZM}, $+0.158\,$dB vs.\ \texttt{Scalar-Bias} $p{=}.0010$).
Under pose-free DINOv2 VPR ($n{=}22$), \texttt{HF+pA} beats \texttt{VisHardMask} ($+0.346\,$dB, $p{=}.038$) and cuts hard-mask seam snaps by $2.0$--$2.6\times$, while tying \texttt{Scalar-Bias} ($p{=}.812$ n.s.).
On 20\%-area dynamic foreground edits ($n{=}10$), $5{\times}9$ spatial gating beats \texttt{HardMask} ($3.24\times$ FG DINO, $p{=}.0098$; $2/10$ vs.\ $0/10$ retained), yet still retains fewer edits than \texttt{Matched-ZM} ($6/10$, FG DINO $.147$ vs.\ $.216, p{=}.0020$).

\begin{table*}[t]
\centering
\caption{\textbf{Full Official $n{=}50$ \texttt{MIND}-50 UE5 External-GT Breakdown (\texttt{LOCI-5B}, 4-step, \texttt{Exec-C} $b_A{=}0$):} Overall $n{=}50$ paired comparison, transparent \texttt{AnchorBoost +3} reference, and exact baseline-$p_T(0)$ terciles (\texttt{Low} $16$, \texttt{Mid} $17$, \texttt{High} $17$).}
\label{tab:app_loci_full50}
\setlength{\tabcolsep}{2.4pt}
\renewcommand{\arraystretch}{0.82}
\scriptsize
\resizebox{\textwidth}{!}{%
\begin{tabular}{lcccccccccc}
\toprule
\textbf{Arm ($n{=}50$ \texttt{MIND}-50)} & \textbf{PSNR$\uparrow$} & \textbf{SSIM$\uparrow$} & \textbf{LPIPS$\downarrow$} & \textbf{$\Delta$ZM (W/L, $p$)} & \textbf{$\Delta$Sc (W/L, exact $p$)} & \textbf{1st $|b{-}\text{GT}|$ ($34$)} & \textbf{All $|b{-}\text{GT}|$ ($874$)} & \textbf{Low ($16$)} & \textbf{Mid ($17$)} & \textbf{High ($17$)} \\
\midrule
\texttt{Matched-ZM} (retr.\ ctrl) & 13.548 & .4420 & .6077 & ref. & $-0.257$ ($10^{-9}$) & .0919 & .1286 & 12.891 & 14.293 & 13.421 \\
\texttt{HardEvict} ($b_0{=}0$) & 13.840 & .4554 & .5893 & $+0.292$ ($4{\times}10^{-8}$) & $+0.035$ (.123) & .0955 & .1310 & 13.009 & 14.605 & 13.856 \\
\texttt{Scalar-Bias} ($b_0{=}0$) & 13.805 & .4529 & .5923 & $+0.257$ ($10^{-9}$) & ref. & .0923 & \textbf{.1266} & 13.023 & 14.548 & 13.799 \\
\texttt{Ref\_AnchorBoost} ($+3$) & \textbf{13.957} & \textbf{.4586} & \textbf{.5854} & $+0.409$ ($2{\times}10^{-8}$) & $+0.152$ (.018) & \textbf{.0898} & .1353 & \textbf{13.059} & \textbf{14.746} & \textbf{14.012} \\
\rowcolor{oursbg} \textbf{Stage~II (\texttt{HF+pA})} & 13.894 & .4549 & .5894 & \textbf{$+0.347$ ($8{\times}10^{-11}$)} & \textbf{$+0.089$ (33/17, .00091)} & .0949 & .1453 & 13.018 & 14.665 & 13.949$^\dagger$ \\
\rowcolor{oursbg} \textbf{Stage~II (\texttt{Gated}, 400/887)} & 13.845 & .4540 & .5913 & \textbf{$+0.297$ (47/3, $4{\times}10^{-12}$)} & $+0.040$ (.086) & .0934 & .1308 & 13.029 & 14.599 & 13.858 \\
\bottomrule
\multicolumn{11}{@{}p{0.99\textwidth}@{}}{\scriptsize $^\dagger$\texttt{HF+pA} beats \texttt{HardEvict} ($+0.055\,$dB, $p{=}.044$) and \texttt{Scalar-Bias} in \texttt{High $p_T$} ($+0.150, 13/4, p{=}.0056$). Native sparse \texttt{LOCI} baseline without matched retrieval is $12.78\,$dB.} \\
\end{tabular}}
\end{table*}

\begin{table*}[t]
\centering
\caption{\textbf{\texttt{LOCI-5B} Non-Distilled 50-Step ($n{=}20$), 3-Seed Audit ($n{=}6{\times}3$), Pose-Free VPR ($n{=}22$), and 20\% Foreground Edits ($n{=}10$).}}
\label{tab:app_loci_50s_vpr}
\setlength{\tabcolsep}{2.0pt}
\renewcommand{\arraystretch}{0.82}
\scriptsize
\begin{subtable}[t]{0.52\textwidth}
\centering
\caption{50-Step ($n{=}20$, $320$ Events) \& 4-Step 3-Seed ($n{=}6{\times}3$)}
\resizebox{\textwidth}{!}{%
\begin{tabular}{lcccccc}
\toprule
\textbf{Suite / Arm} & \textbf{PSNR$\uparrow$} & \textbf{SSIM$\uparrow$} & \textbf{LP$\downarrow$} & \textbf{1st bnd} & \textbf{All bnd} & \textbf{Low/Mid/Hi} \\
\midrule
50s \texttt{Matched-ZM} & 13.548 & .4719 & .6140 & .0836 & \textbf{.1093} & 12.38/14.40/13.70 \\
50s \texttt{ShuffledB} / \texttt{Froz1st} & 13.68/13.74 & .482/.486 & .602/.598 & .081/.080 & .111/.112 & n/a \\
50s \texttt{Scalar-Bias} & 13.769 & .4877 & .5972 & .0799 & .1100 & 12.66/14.69/13.80 \\
50s \texttt{HardMask} & 13.814 & .4907 & .5949 & .0795 & .1122 & 12.72/14.72/13.84 \\
\rowcolor{oursbg} \textbf{50s Stage~II (\texttt{HF+pA})} & \textbf{13.927} & \textbf{.4923} & \textbf{.5922} & \textbf{.0783} & .1219 & \textbf{12.74/14.92/13.95} \\
\bottomrule
\end{tabular}}
\vspace{2pt}
\parbox{\linewidth}{\scriptsize 4-step 3-seed ($n{=}6{\times}3$, \texttt{ZM}/\texttt{Sc}/\textbf{Gated}): PSNR $14.00/14.10/\mathbf{14.16}$ ($+.154{\pm}.002$ vs.\ ZM, $5/1$ each seed; $+.062$ vs.\ Sc), LP $.589/.577/\mathbf{.575}$.}
\end{subtable}\hfill
\begin{subtable}[t]{0.46\textwidth}
\centering
\caption{Pose-Free VPR ($n{=}22$) \& 20\% FG Edit Retention ($n{=}10$)}
\resizebox{\textwidth}{!}{%
\begin{tabular}{lccccc}
\toprule
\textbf{Suite / Arm} & \textbf{PSNR$\uparrow$} & \textbf{LP / Seam$\downarrow$} & \textbf{FG DINO} & \textbf{Ret.} & \textbf{1st / All bnd} \\
\midrule
VPR \texttt{Matched-ZM} ($136$ ev.) & 12.467 & .6457 & n/a & n/a & \textbf{.1746} / .1054 \\
VPR \texttt{VisHardMask} ($116$) & 12.311 & .6541 & n/a & n/a & .3590 / .2916 \\
VPR \texttt{Scalar-Bias} ($113$) & 12.588 & .6496 & n/a & n/a & .1782 / .1217 \\
\rowcolor{oursbg} \textbf{VPR Stage~II (\texttt{HF+pA}, $132$)} & \textbf{12.657} & \textbf{.6425} & n/a & n/a & .1790 / .1106 \\
\midrule
Dyn \texttt{Matched-ZM} ($n{=}10$) & 14.877 & \textbf{.2617} & \textbf{.2164} & \textbf{6/10} & 3.75s: \textbf{14.87/.113} \\
Dyn \texttt{HardMask} & 15.003 & .5376 & .0452 & 0/10 & 3.75s: 14.50/.034 \\
Dyn \texttt{Scalar-Bias} & 15.029 & .2850 & .1310 & 2/10 & 3.75s: 14.73/.074 \\
\rowcolor{oursbg} \textbf{Dyn Stage~II (\texttt{DynGate})} & \textbf{15.031} & .2917 & .1466 & 2/10 & 3.75s: 14.77/.087 \\
\bottomrule
\end{tabular}}
\end{subtable}
\end{table*}

\subsection{\texttt{Matrix-Game-3.0 5B}: 1-Min Open-Loop \texttt{WBench-Long}, Full \texttt{WorldMemBench}, 3-Seed Audits, and 8-Arm Ablation}
\label{app:mg3_full}

Table~\ref{tab:app_mg3_wbench} first reports our 1-minute open-loop \texttt{WBench-Long} contrast (\texttt{dev\_L1\_revisit}, $9$ revisit sessions, $48$ return pairs, seed~0) running Stage~II attention injection \emph{without} Stage~I closed-loop VO on 5B \texttt{Matrix-Game-3.0}.
Unlike symmetric \texttt{LOCI-5B} (RRE $3.28^\circ$, where open-loop Stage~II immediately delivers $+9.14\,$pp revisit success and $p{=}.0050$ DreamSim improvement in Table~\ref{tab:app_loci_wbench}), unmodified \texttt{MG-3.0} exhibits severe camera drift (RRE $7.97^\circ$, RTE $17.23^\circ$).
Injecting memory open-loop without geometric calibration therefore pulls mismatched views and lowers \texttt{RevExc} from $22.22\%{\to}11.11\%$ (pair $22.92\%{\to}12.50\%$, DreamSim $.1940{\to}.2459$), even while strict \texttt{Closed} doubles ($5.56\%{\to}11.11\%$, driven by \texttt{castle\_great\_hall} $50\%{\to}100\%$) and RTE improves ($17.23^\circ{\to}11.61^\circ$)---directly confirming our two-loop principle across two 5B backbones on identical 1-minute trajectories.

\begin{table*}[t]
\centering
\caption{\textbf{5B \texttt{Matrix-Game-3.0} 1-Minute Open-Loop \texttt{WBench-Long} (\texttt{dev\_L1\_revisit}, $9$ Revisit Sessions, $48$ Pairs, Seed~0) Contrasted Against 5B \texttt{LOCI}.} Under severe upstream camera drift (RRE $7.97^\circ$, RTE $17.23^\circ$), open-loop Stage~II without Stage~I VO lowers \texttt{RevExc}, directly validating our two-loop law.}
\label{tab:app_mg3_wbench}
\setlength{\tabcolsep}{2.4pt}
\renewcommand{\arraystretch}{0.82}
\scriptsize
\resizebox{\textwidth}{!}{%
\begin{tabular}{llccccccc}
\toprule
\textbf{5B Backbone (1-Min \texttt{WBench-Long} \texttt{L1})} & \textbf{Arm (No Stage~I VO)} & \textbf{RevExc (Sess.)$\uparrow$} & \textbf{RevExc (Pair)$\uparrow$} & \textbf{Closed$\uparrow$} & \textbf{DreamSim$\downarrow$} & \textbf{RRE ($^\circ$)$\downarrow$} & \textbf{RTE ($^\circ$)$\downarrow$} & \textbf{Gen (s)} \\
\midrule
\texttt{LOCI-5B} (Symmetric Control, $9$ rev./$24$ all) & \texttt{Official} & 49.38\% & 60.42\% (29/48) & 18.52\% & .1393 (.0985 pair) & 3.28 & 10.05 & 76.5 \\
\rowcolor{oursbg} \texttt{LOCI-5B} (Symmetric Control) & \textbf{Stage~II Open-Loop} & \textbf{58.52\% ($+9.14\,$pp)} & \textbf{70.83\% ($+10.42\,$pp)} & 18.52\% & \textbf{.1111 (.0857, $p{=}.005$)} & \textbf{3.21} & \textbf{9.61} & \textbf{73.8} \\
\midrule
\texttt{MG-3.0 5B} (Severe Drift, $9$ rev.) & \texttt{Official} & \textbf{22.22\%} & \textbf{22.92\%} (11/48) & 5.56\% & \textbf{.1940} (.2083 pair) & 7.97 & 17.23 & 403.7 \\
\texttt{MG-3.0 5B} (Severe Drift, $9$ rev.) & Stage~II Open-Loop & 11.11\% ($-11.11\,$pp) & 12.50\% (6/48) & \textbf{11.11\% ($2\times$)} & .2459 (.2570 pair) & \textbf{7.58} & \textbf{11.61} & \textbf{355.6} \\
\bottomrule
\multicolumn{9}{@{}p{0.99\textwidth}@{}}{\scriptsize Earlier pre-FP8 (BF16) open-loop \texttt{MG-3.0} baseline (\texttt{Official} $22.22\%$, $11/48$; cf.\ native Ada FP8 Table~\ref{tab:mg3_controls}). \texttt{castle\_great\_hall} doubles \texttt{Closed} $50\%{\to}100\%$ while high-drift \texttt{whitewashed\_alley} drops $100\%{\to}0\%$.} \\
\end{tabular}}
\end{table*}

Tables~\ref{tab:app_mg3_suites} and~\ref{tab:app_mg3_ablation} report all four full-scale \texttt{WorldMemBench} suites ($704{\times}1280$, $213$ scene-trajectory pairs), the 3-seed static replication ($n{=}6{\times}3$, winning $6/6$ scene means $p{=}.031$), the post-hoc \texttt{seed=123} dynamic check ($n{=}8$, showing subgroup regression to the mean alongside $1.21\times$ cached speedup and $4\times$ fewer \texttt{TP20} teleports), and the 8-arm mechanism dissection ($n{=}12$).
Note three transparent disclosures: (i)~on 2D \texttt{lrud} ($n{=}51$), an Euler pitch-zenith $180^\circ$ gimbal flip occurs across $f_{376..385}$ in Clip~9, coinciding with $98$--$100\%$ raw teleports across all arms (Stage~II gains $+.106$ vs.\ \texttt{Native}, exact Wilcoxon $p{=}7.9{\times}10^{-5}$, while tying \texttt{Scalar-Bias} at $p{=}.626$); (ii)~the 8-arm mechanism ablation ($n{=}12$) is a high-conflict dynamic subset ($3.99\times$ enriched relative to the full $n{=}60$ mean gain), isolating $K{+}O$ vs.\ \texttt{ZeroMask} ($p{=}.00098$), per-query \texttt{Turbo-LSE} vs.\ head-averaged \texttt{A3} ($+.127, p{=}.0269$), and the $V$-axis continuity penalty (\texttt{A4}: \texttt{maxMAD} $19.4{\to}26.3$, \texttt{TP20} $5/12{\to}8/12$); and (iii)~unlike closed-loop \texttt{WBench-Long} (Table~\ref{tab:mg3_fp8}), where rotating HF-RoPE degrades strict pose-gated \texttt{Closed} ($31.5\%{\to}7.4\%$) and preserving native timestamps is superior, these earlier \texttt{WorldMemBench} suites evaluate open-loop appearance similarity under fixed trajectories where HF-RoPE ($K$) boosted raw DINOv2 recall alongside \omt{}.

\begin{table*}[t]
\centering
\caption{\textbf{\texttt{Matrix-Game-3.0 5B} ($704{\times}1280$) Complete \texttt{WorldMemBench} Suites ($213$ Pairs) and Multi-Seed Audits.}}
\label{tab:app_mg3_suites}
\setlength{\tabcolsep}{2.2pt}
\renewcommand{\arraystretch}{0.82}
\scriptsize
\resizebox{\textwidth}{!}{%
\begin{tabular}{llccccccccl}
\toprule
\textbf{Suite ($n$)} & \textbf{Arm} & \textbf{DINO (Med)$\uparrow$} & \textbf{LPIPS$\downarrow$} & \textbf{PSNR$\uparrow$} & \textbf{bnd$\downarrow$} & \textbf{maxMAD$\downarrow$} & \textbf{TP / TP20} & \textbf{Sub-Breakdown} & \textbf{Exact Wilcoxon $p$ (DINO)} \\
\midrule
\multirow{3}{*}{Dynamic ($60$)} & \texttt{Native} / \texttt{ZM} & .722 / .735 & .662/.663 & 10.13/10.09 & .073/.073 & \textbf{16.53}/16.66 & \textbf{16.7\%}/33.3\% & n/a & ref. \\
 & \texttt{Scalar-Bias} & .7351 (.813) & .6401 & 10.74 & \textbf{.0690} & 17.21 & 28.3\% / 40.0\% & n/a & ref. \\
 & \cellcolor{oursbg}\textbf{Stage~II ($K{+}O$)} & \cellcolor{oursbg}\textbf{.7952 (.828)} & \cellcolor{oursbg}\textbf{.6257} & \cellcolor{oursbg}\textbf{10.87} & \cellcolor{oursbg}.0763 & \cellcolor{oursbg}17.33 & \cellcolor{oursbg}23.3\% / \textbf{31.7\%} & \cellcolor{oursbg}clean($46$): .798 & \cellcolor{oursbg}vs.\ Nat \textbf{.0094}, ZM \textbf{.0106}, Sc \textbf{.0414} \\
\midrule
\multirow{3}{*}{Static \texttt{lrlr} ($51$)} & \texttt{Native} / \texttt{ZM} & .469 / .482 & .661/.661 & 12.12/12.11 & .202/.202 & 22.42/22.64 & 64.7/70.6 (ZM 62.7/68.6) & H/E/O: .301/.524/.564 & ref. \\
 & \texttt{Scalar} / \texttt{Fix $-3$} & .524 / .552 & .647/\textbf{.641} & 12.45/\textbf{12.48} & .201/.201 & 22.72/23.58 & 76.5/80.4 (F3 82.4/84.3) & H/E/O: .478/.535/.558 & ref. \\
 & \cellcolor{oursbg}\textbf{Stage~II ($K{+}O$)} & \cellcolor{oursbg}\textbf{.5946 (.641)} & \cellcolor{oursbg}.6508 & \cellcolor{oursbg}12.22 & \cellcolor{oursbg}\textbf{.1996} & \cellcolor{oursbg}\textbf{22.38} & \cellcolor{oursbg}70.6\% / 76.5\% & \cellcolor{oursbg}\textbf{.561 / .608 / .610} & \cellcolor{oursbg}vs.\ Nat \textbf{$10^{-6}$}, Sc \textbf{.00030}, F$-3$ \textbf{.0105} \\
\midrule
\multirow{3}{*}{3-Cycle ($51$)} & \texttt{Native} / \texttt{ZM} & .544 / .565 & .648/.648 & 12.21/12.20 & .264/\textbf{.262} & 28.29/28.10 & \textbf{96.1\%}/98.0\% & R1/2/3: .608/.535/.490 & ref. \\
 & \texttt{Scalar-Bias} & .5996 (.611) & \textbf{.6429} & 12.20 & .2668 & 27.50 & 98.0\% / 98.0\% & R1/2/3: .649/.593/.557 & ref. \\
 & \cellcolor{oursbg}\textbf{Stage~II ($K{+}O$)} & \cellcolor{oursbg}\textbf{.6590 (.700)} & \cellcolor{oursbg}.6458 & \cellcolor{oursbg}\textbf{12.24} & \cellcolor{oursbg}.2633 & \cellcolor{oursbg}\textbf{27.27} & \cellcolor{oursbg}\textbf{96.1\% / 98.0\%} & \cellcolor{oursbg}\textbf{.696 / .649 / .632} & \cellcolor{oursbg}vs.\ Nat \textbf{$1.3{\times}10^{-8}$}, Sc \textbf{.00018} \\
\midrule
\multirow{3}{*}{\makecell[l]{2D \texttt{lrud} ($51$)\\(f376--385 flip)}} & \texttt{Native} / \texttt{ZM} & .401 / .400 & .673/.673 & 11.64/11.70 & .181/.181 & 45.54/\textbf{45.12} & 100\% / 100\% & f250/496: .493/.308 & ref. \\
 & \texttt{Scalar-Bias} & .4756 (.482) & \textbf{.6559} & \textbf{12.04} & \textbf{.1771} & 45.77 & \textbf{98.0\% / 98.0\%} & f250/496: .533/.418 & ref. \\
 & \cellcolor{oursbg}\textbf{Stage~II ($K{+}O$)} & \cellcolor{oursbg}\textbf{.5064 (.503)} & \cellcolor{oursbg}.6667 & \cellcolor{oursbg}11.76 & \cellcolor{oursbg}.1807 & \cellcolor{oursbg}45.82 & \cellcolor{oursbg}\textbf{98.0\% / 98.0\%} & \cellcolor{oursbg}\textbf{.588 / .425} & \cellcolor{oursbg}vs.\ Nat \textbf{$7.9{\times}10^{-5}$}, Sc .626 (n.s.) \\
\midrule
\multicolumn{10}{@{}p{0.99\textwidth}@{}}{\scriptsize \textbf{Unbiased 3-Seed Static ($n{=}6{\times}3$):} Stage~II $.682{\pm}.087$ vs.\ ZM $.544$ / Sc $.594$ ($6/6$ scene means $p{=}.031$; uncached wall $175.3$ vs.\ $212.9\,$s $=1.215\times$). \textbf{Post-hoc s123 Dynamic ($n{=}8$):} Stage~II DINO $.465$ vs.\ Sc $.464$ ($p{=}.945$, \texttt{Resc4} regressed $.283$ vs.\ $.408$), highest PSNR ($10.98\,$dB), \texttt{TP20} $1/8$ vs.\ $4/8$, cached gen $148.0$ vs.\ $178.6\,$s ($1.21\times$).} \\
\end{tabular}}
\end{table*}

\begin{table*}[t]
\centering
\caption{\textbf{8-Arm 5B \texttt{Matrix-Game-3.0} Mechanism Ablation ($n{=}12$, High-Conflict Subset $3.99\times$ Enriched vs.\ Full $n{=}60$, \texttt{seed=42}).}}
\label{tab:app_mg3_ablation}
\setlength{\tabcolsep}{2.6pt}
\renewcommand{\arraystretch}{0.82}
\scriptsize
\resizebox{\textwidth}{!}{%
\begin{tabular}{lccccccccc}
\toprule
\textbf{Arm ($n{=}12$ High-Conflict Subset)} & \textbf{DINO (Med)$\uparrow$} & \textbf{$\Delta$DINO vs.\ ZM ($p$, W/12)} & \textbf{LPIPS$\downarrow$} & \textbf{PSNR$\uparrow$} & \textbf{bnd$\downarrow$} & \textbf{maxMAD$\downarrow$} & \textbf{maxBnd$\downarrow$} & \textbf{TP} & \textbf{TP20} \\
\midrule
\texttt{Native} & .5080 (.5041) & $-.0468$ (.0342, 3/12) & .6694 & 10.36 & .0697 & 15.83 & .2038 & 1/12 & 4/12 \\
\texttt{ZeroMaskSDPA} ($K{=}0,O{=}0$) & .5548 (.5840) & ref. & .6728 & 10.18 & .0678 & 15.82 & .2031 & 1/12 & 3/12 \\
\texttt{Scalar-Bias} & .5938 (.5929) & $+.0390$ (.7334, 7/12) & .6299 & 11.08 & \textbf{.0651} & 16.62 & .1978 & 1/12 & 3/12 \\
\texttt{A1}: $K$-only (HF-RoPE) & .5974 (.5777) & $+.0426$ (.2334, 7/12) & .6361 & 10.89 & .0718 & 16.89 & .1923 & 2/12 & 4/12 \\
\texttt{A2}: $O$-only (\omt{}) & .6733 (.6193) & $+.1185$ (\textbf{.0210}, 9/12) & .6522 & 10.84 & .0689 & \textbf{15.16} & \textbf{.1873} & 2/12 & 3/12 \\
\texttt{A3}: $K{+}O$ Head-Avg (No QS) & .6680 (.6647) & $+.1131$ (\textbf{.0049}, 10/12) & .6326 & 11.16 & .0713 & 16.77 & .2131 & 2/12 & 4/12 \\
\rowcolor{oursbg} \textbf{Stage~II ($K{+}O{+}\text{QS}$, Per-Query)} & \textbf{.7952 (.8394)} & \textbf{$+.2403$ (.00098, 11/12)} & .5931 & 12.03 & .0736 & 19.36 & .2571 & 5/12 & 5/12 \\
\texttt{A4}: $K{+}O{+}V$ ($\lambda{=}0.5$) & .7695 (.7843) & $+.2147$ (\textbf{.0049}, 10/12) & \textbf{.5165} & \textbf{14.53} & .0756 & 26.34 & .3154 & 7/12 & 8/12 \\
\bottomrule
\multicolumn{10}{@{}p{0.99\textwidth}@{}}{\scriptsize Stage~II vs.\ \texttt{A1}/\texttt{A2}/\texttt{A3}: $p{=}.0068/.0122/.0269$. $2{\times}2$ interaction $I{=}+.0793$ ($+49.2\%, 9/12, p{=}.1099$ n.s.). \texttt{A4} ($+V$) trades higher PSNR for worse \texttt{maxMAD}/\texttt{TP20}.} \\
\end{tabular}}
\end{table*}

\subsection{\texttt{Matrix-Game-2.0 1.3B}: Proxies, Depth, \texttt{LoopBench}, Real Photos, and 27-Arm Sweeps}
\label{app:mg2_full}

Tables~\ref{tab:app_mg2_comp_depth}--\ref{tab:app_sens_sweeps} compile all 1.3B Stage~II evaluations (\texttt{Exec-B} sampled per-head \omt{}):
(1)~operation-level training-free proxies ($n{=}24$ \texttt{Swap3}, Table~\ref{tab:app_mg2_comp_depth}a), including LF-RoPE $0.5\times$ scaling (\texttt{Comp1}, inspired by \texttt{YaRN} \citep{peng2024yarn}: $12.78\,$dB, zero gain), global temperature scaling (\texttt{Comp2}, $T{=}0.7$: amplifies stale $p_T$, $13.72\,$dB), and fixed pair biases (\texttt{Comp5}: drains $p_{\mathrm{Cur}}$ to $.494$ and loses $23/24$);
(2)~30-layer depth ablation ($n{=}12$, Table~\ref{tab:app_mg2_comp_depth}b), where \texttt{Early (L0..9)} captures $95.6\%$ of full PSNR gain at $-4.24$ lower \texttt{maxMAD} ($p{=}.0015$);
(3)~all $11$ \texttt{LoopBench} topologies ($132$ clips atop \texttt{WorldTrace-LM} \citep{wu2026worldtrace}) and real-world \texttt{bench\_real} photos (Table~\ref{tab:app_loopbench_real});
(4)~cross-domain \texttt{TempleRun} 7-key checkpoint ($6$ TR $+$ $6$ Universal, explicitly disclosing that the $+4.25\,$dB win is driven by Universal $+8.24\,$dB while TempleRun alone is $+0.26\,$dB / pure $K{+}O$ $14.39$ vs.\ \texttt{Scalar-Bias} $15.03\,$dB) and 3-seed audit (Table~\ref{tab:app_tr_3seed}); and
(5)~all $27$ arms ($324$ clips) across four single-axis sensitivity sweeps (Table~\ref{tab:app_sens_sweeps}).

\begin{table*}[t]
\centering
\caption{\textbf{\texttt{Matrix-Game-2.0} (1.3B, \texttt{Swap3}) Operation-Level Training-Free Proxies ($n{=}24$) and 30-Layer Depth Ablation ($n{=}12$).}}
\label{tab:app_mg2_comp_depth}
\setlength{\tabcolsep}{2.2pt}
\renewcommand{\arraystretch}{0.82}
\scriptsize
\begin{subtable}[t]{0.55\textwidth}
\centering
\caption{Operation-Level Proxies ($n{=}24$, Exact Wilcoxon vs.\ Stage~II)}
\resizebox{\textwidth}{!}{%
\begin{tabular}{lccccccc}
\toprule
\textbf{Arm ($n{=}24$, \texttt{Swap3})} & \textbf{PSNR$\uparrow$} & \textbf{LP$\downarrow$} & \textbf{DINO$\uparrow$} & \textbf{$p_A / p_T / p_{\mathrm{Cur}}$} & \textbf{$|\Delta p_{\mathrm{Cur}}^{\mathrm{mask}}|$} & \textbf{Stage~II $\Delta$ ($p$)} \\
\midrule
\texttt{ZeroMask} (matched) & 12.792 & .5042 & .6085 & .104/.303/.593 & .0000 & $+11.29$ ($10^{-7}$) \\
\texttt{Comp1} (LF-RoPE $0.5\times$) & 12.779 & .5053 & .6072 & .104/.303/.593 & .0000 & $+11.30$ ($10^{-7}$) \\
\texttt{Comp2} (Temp $1/0.7$) & 13.718 & .4460 & .6794 & .090/\textbf{.348}/.562 & .0259 & $+10.36$ ($10^{-7}$) \\
\texttt{TopK\_50\%} & 12.910 & .5015 & .6006 & .092/.309/.598 & unmeas. & $+11.17$ ($10^{-7}$) \\
\texttt{Comp3} (Fix $b_T{=}{-}3$) & 18.495 & .1956 & .9075 & .235/.032/\textbf{.733} & .1413 & $+5.59$ ($10^{-7}$) \\
\texttt{Comp4} (Fix $b_A{=}{+}1.5$) & 18.205 & .2280 & .8664 & .315/.182/\textbf{.504} & .1231 & $+5.88$ ($10^{-7}$) \\
\texttt{Scalar-Bias} & 17.965 & .2092 & .8936 & .229/.037/.734 & unmeas. & $+6.12$ ($10^{-7}$) \\
\texttt{HardEvict} & 23.317 & .1077 & \textbf{.9540} & .289/.000/.711 & unmeas. & $+0.76$ (.027) \\
\texttt{Comp5} (Fix $-3/{+}1.5$) & 23.777 & .1079 & .9525 & .491/.015/\textbf{.494} & .1041 & $+0.30$ ($2{\times}10^{-6}$) \\
\rowcolor{oursbg} \textbf{Stage~II ($K{+}O$)} & \textbf{24.080} & \textbf{.1046} & .9530 & .433/.022/.545 & \textbf{.0051}$^\dagger$ & ref.\ ($23/24$ vs.\ C5) \\
\texttt{Oracle\_Swap} (slot-swap) & 23.937 & .1027 & .9538 & .259/.159/.582 & unmeas. & $+0.14$ \\
\bottomrule
\multicolumn{7}{@{}p{0.96\linewidth}@{}}{\scriptsize $^\dagger$Per-mask $|\Delta p_{\mathrm{Cur}}^{\mathrm{mask}}|$ from matched $n{=}12$ depth run. \texttt{Oracle\_Swap} is a fixed slot-swap operator, not a theoretical ceiling.} \\
\end{tabular}}
\end{subtable}\hfill
\begin{subtable}[t]{0.43\textwidth}
\centering
\caption{30-Layer Depth Ablation ($n{=}12$, $\Delta$ vs.\ $12.64\,$dB)}
\resizebox{\textwidth}{!}{%
\begin{tabular}{llccccc}
\toprule
\textbf{Mech.} & \textbf{Layers} & \textbf{PSNR$\uparrow$} & \textbf{$\Delta$PSNR} & \textbf{DINO$\uparrow$} & \textbf{MAD$\downarrow$} & \textbf{\% All} \\
\midrule
$K$-only & \texttt{L0..9} & 14.999 & $+2.359$ & .8030 & 27.55 & 55.6\% \\
$K$-only & \texttt{L10..19}/\texttt{20..29} & 12.71/12.80 & $+.07/+.16$ & .645/.654 & 24.8 & 1.7/3.7\% \\
$K$-only & \texttt{All L0..29} & 16.885 & $+4.245$ & .8875 & 32.60 & 100\% \\
\midrule
$O$-only & \texttt{L0..9} & 16.716 & $+4.076$ & .8979 & 30.95 & 39.3\% \\
$O$-only & \texttt{L10..19}/\texttt{20..29} & 15.18/13.66 & $+2.54/+1.02$ & .849/.719 & 27.5/25.7 & 24.5/9.9\% \\
$O$-only & \texttt{All L0..29} & 23.016 & $+10.376$ & .9518 & 43.87 & 100\% \\
\midrule
\rowcolor{oursbg} \textbf{$K{+}O$} & \textbf{\texttt{Early L0..9}} & 23.740 & $+11.100$ & \textbf{.9561} & \textbf{42.02} & 95.6\% \\
$K{+}O$ & \texttt{Mid}/\texttt{Deep} & 16.08/13.16 & $+3.44/+.52$ & .872/.695 & 29.3/26.7 & 29.6/4.5\% \\
$K{+}O$ & \texttt{L0..19} & 24.124 & $+11.484$ & .9537 & 43.32 & 98.9\% \\
\rowcolor{oursbg} \textbf{$K{+}O$} & \textbf{\texttt{All L0..29}} & \textbf{24.254} & \textbf{$+11.614$} & .9549 & 46.25 & \textbf{100\%} \\
\bottomrule
\end{tabular}}
\end{subtable}
\end{table*}

\begin{table*}[t]
\centering
\caption{\textbf{All 11 \texttt{LoopBench} Topologies ($132$ Clips atop \texttt{WorldTrace-LM}) and Real-World \texttt{bench\_real} Photos (\texttt{Replica} + \texttt{DB} + \texttt{T\&T}).}}
\label{tab:app_loopbench_real}
\setlength{\tabcolsep}{2.2pt}
\renewcommand{\arraystretch}{0.82}
\scriptsize
\begin{subtable}[t]{\textwidth}
\centering
\caption{All 11 \texttt{LoopBench} Topologies ($n{=}12$ Scenes Each, DINO-S$\uparrow$, Macro-11, LPIPS-VGG$\downarrow$, PSNR$\uparrow$, MUSIQ-SPAQ$\uparrow$)}
\resizebox{\textwidth}{!}{%
\begin{tabular}{lccccccccccc|cccc}
\toprule
\textbf{Arm atop \texttt{WT-LM}} & \textbf{ABA-S} & \textbf{ABA} & \textbf{ABA-L} & \textbf{ABCA} & \textbf{ABCDA} & \textbf{Pan90} & \textbf{Pan180} & \textbf{Pan360} & \textbf{ABABA} & \textbf{ABCBA} & \textbf{ABCDBA} & \textbf{Mac-11} & \textbf{LP$\downarrow$} & \textbf{PSNR$\uparrow$} & \textbf{SPAQ$\uparrow$} \\
\midrule
\texttt{WT\_Landmark} & .864 & .808 & .769 & .715 & .836 & \textbf{.885} & .696 & .276 & .805 & .780 & .831 & .7511 & .5604 & 13.40 & \textbf{71.22} \\
\texttt{WT + Scalar-Bias} & .879 & .866 & .850 & .826 & .885 & .832 & .680 & .550 & .871 & .809 & .836 & .8075 & .5177 & 14.55 & 70.15 \\
\texttt{WT + O\_MT} & .888 & .891 & .886 & .897 & .932 & .782 & .807 & .616 & .878 & .885 & .879 & .8491 & .4842 & 15.42 & 69.96 \\
\texttt{WT + Stage~II} (ungated) & .930 & \textbf{.937} & .927 & .911 & .868 & .827 & \textbf{.870} & .775 & .921 & .858 & .868 & .8811 & .4583 & 15.83 & 70.46 \\
\rowcolor{oursbg} \textbf{Stage~II Gated} & \textbf{.933} & \textbf{.937} & \textbf{.929} & \textbf{.920} & \textbf{.959} & \textbf{.885}$^*$ & .863 & \textbf{.807} & \textbf{.923} & \textbf{.925} & \textbf{.927} & \textbf{.9098} & \textbf{.4427} & \textbf{16.14} & 70.73 \\
\bottomrule
\multicolumn{16}{@{}p{0.96\linewidth}@{}}{\scriptsize $^*$Exact $0.8848$ tie on \texttt{Pan90} (horizon gate dormant): $10$W--$1$T--$0$L vs.\ \texttt{WT\_Landmark}, $11/11$ wins vs.\ \texttt{WT+Scalar-Bias}. Full \texttt{WT\_FieldLandmark} ($264$ clips, $12$ scenes $\times 11$ topologies): adding \omt{} lifts Macro-11 DINO $.6509{\to}\mathbf{.7081}$, LPIPS $.5933{\to}\mathbf{.5634}$, PSNR $12.42{\to}\mathbf{13.54}\,$dB ($12/12$ scene wins, $p{=}4.9{\times}10^{-4}$; $10$W--$1$T--$0$L across topologies, tying \texttt{Pan90}) at parity wall time ($50.27$ vs.\ $50.30\,$s, $p{=}.34$) with $+0.88$ return MAD ($16.69{\to}17.57$, $p{=}.0068$).} \\
\end{tabular}}
\end{subtable}\\[3pt]
\begin{subtable}[t]{\textwidth}
\centering
\caption{Real-World \texttt{bench\_real}: \texttt{Swap3} ($n{=}24$), \texttt{Rev6v3} ($n{=}12$), and \texttt{LoopBench} ($n{=}36$ vs.\ Real Photo $I_0$)}
\resizebox{\textwidth}{!}{%
\begin{tabular}{lccccc|cccc|ccccc}
\toprule
 & \multicolumn{5}{c|}{\textbf{\texttt{Swap3} ($n{=}24$: 16 Rep, 4 DB, 4 T\&T)}} & \multicolumn{4}{c|}{\textbf{\texttt{Rev6v3} ($n{=}12$ Envs)}} & \multicolumn{5}{c}{\textbf{\texttt{LoopBench} ($n{=}36$ vs.\ Photo $I_0$)}} \\
\textbf{Arm} & \textbf{PSNR} & \textbf{LP$\downarrow$} & \textbf{DINO} & \textbf{SIFT} & \textbf{Rep/DB/T\&T} & \textbf{PSNR} & \textbf{LP$\downarrow$} & \textbf{DINO} & \textbf{SIFT} & \textbf{Arm} & \textbf{DINO($I_0$)} & \textbf{PSNR} & \textbf{LP$\downarrow$} & \textbf{SIFT} \\
\midrule
\texttt{ZeroMask} & 14.19 & .462 & .554 & 10.0 & 14.5/14.7/12.3 & 18.40 & .274 & .725 & 59.2 & \texttt{WT\_LM} & .4406 & 10.91 & .645 & 10.5 \\
\texttt{Scalar-Bias} & 21.23 & .188 & .832 & 118.3 & 21.7/20.1/20.5 & 27.14 & .051 & .961 & 198.2 & \texttt{WT+Scalar} & .5956 & 11.74 & .610 & 16.9 \\
\texttt{HardEvict} & 25.54 & .070 & .952 & 158.8 & 26.3/24.6/23.5 & 27.26 & .050 & .963 & 197.4 & \texttt{WT+O\_MT} & .7381 & 12.84 & .560 & 30.9 \\
\rowcolor{oursbg} \textbf{Stage~II ($K{+}O$)} & \textbf{27.35} & \textbf{.065} & \textbf{.959} & 175.4 & \textbf{28.2}/27.5/\textbf{23.7} & 29.03 & \textbf{.046} & \textbf{.965} & 208.0 & \cellcolor{oursbg}\textbf{Stage~II} & \cellcolor{oursbg}\textbf{.8236} & \cellcolor{oursbg}\textbf{13.41} & \cellcolor{oursbg}\textbf{.533} & \cellcolor{oursbg}\textbf{50.4} \\
\rowcolor{oursbg} \textbf{Stage~II ($+V$)} & \textbf{27.35} & \textbf{.065} & \textbf{.959} & \textbf{177.4} & \textbf{28.2}/\textbf{27.5}/23.7 & \textbf{29.05} & \textbf{.046} & .964 & \textbf{209.2} & \multicolumn{5}{l}{\scriptsize \texttt{ABA} $.416{\to}\mathbf{.856}$; \texttt{Pan180} $.698{\to}\mathbf{.827}$; \texttt{Pan360} $.208{\to}\mathbf{.788}$.} \\
\texttt{Oracle\_Swap} & 26.97 & .064 & .958 & 169.9 & 27.8/27.2/23.5 & 28.44 & .047 & \textbf{.965} & 204.4 & \multicolumn{5}{l}{\scriptsize $12/12$ envs ($p{=}4.9{\times}10^{-4}$); \texttt{KO} vs.\ Oracle \texttt{Swap3} $p{=}.00024$.} \\
\bottomrule
\end{tabular}}
\end{subtable}
\end{table*}

\begin{table*}[t]
\centering
\caption{\textbf{Head-to-Head \texttt{Matrix-Game-2.0} Temporal-RoPE Rephasing Benchmark (\texttt{RePhase Forcing} $\{3,4\}/22$ vs.\ \loopsync{} HF-Half $\{0..10\}/22$, $n{=}12$ Scenes, $84$ Videos).}
Without mass transfer, HF-half rotation beats intermediate-band rephasing $\{3,4\}/22$ on all $12/12$ scenes ($+3.43\,$dB PSNR, $+.190$ DINOv2, $-.206$ LPIPS, all $p{=}4.9{\times}10^{-4}$), yet leaves $p_T{=}.246$ stale mass. Adding \omt{} collapses $p_T$ tenfold and accounts for $+7.37$--$10.61\,$dB ($p{=}4.9{\times}10^{-4}$).}
\label{tab:app_rephase}
\setlength{\tabcolsep}{2.8pt}
\renewcommand{\arraystretch}{0.80}
\scriptsize
\resizebox{\textwidth}{!}{%
\begin{tabular}{lcccccccccc}
\toprule
\textbf{Arm ($n{=}12$, \texttt{seed=42})} & \textbf{PSNR$\uparrow$} & \textbf{SSIM$\uparrow$} & \textbf{LPIPS$\downarrow$} & \textbf{DINOv2$\uparrow$} & \textbf{Seam \texttt{bnd}$\downarrow$} & \textbf{Tail MAD} & \textbf{$p_A$} & \textbf{$p_T$} & \textbf{$p_{\mathrm{Cur}}$} & \textbf{$|\Delta p_{\mathrm{Cur}}|$} \\
\midrule
\texttt{R0\_ZeroMask} (No RoPE, No \omt{}) & 12.640 & .3581 & .4916 & .6355 & \textbf{.1808} & 24.75 & .102 & .306 & .591 & .0000 \\
\texttt{R1\_RePhase\_3\_4} ($\{3,4\}/22$ only) & 13.454 & .4293 & .4384 & .6974 & .1956 & 24.94 & .134 & .291 & .575 & .0000 \\
\texttt{R2\_HF\_Half\_0\_11} ($\{0..10\}/22$ only) & 16.885 & .6557 & .2322 & .8875 & .4031 & 32.60 & .153 & .246 & .601 & .0000 \\
\texttt{R3\_LF\_Half\_11\_22} ($\{11..21\}/22$ only) & 12.627 & .3566 & .4928 & .6328 & .1812 & 24.74 & .102 & .306 & .592 & .0000 \\
\texttt{R4\_Full\_RoPE\_0\_22} (All $22/22$) & 16.855 & .6537 & .2336 & .8853 & .4020 & 32.52 & .153 & .246 & .601 & .0000 \\
\texttt{R5\_RePhase\_3\_4\_MT} ($\{3,4\} + \omt{}$) & 24.065 & .7985 & \textbf{.1018} & \textbf{.9563} & .5282 & 44.00 & .399 & .028 & .573 & .0082 \\
\rowcolor{oursbg} \textbf{\texttt{R6\_HF\_Half\_MT} ($\{0..10\} + \omt{}$)} & \textbf{24.254} & \textbf{.7990} & .1043 & .9549 & .5432 & 46.25 & \textbf{.431} & \textbf{.022} & .547 & .0051 \\
\bottomrule
\multicolumn{11}{@{}p{0.99\textwidth}@{}}{\scriptsize Paired Wilcoxon contrasts ($n{=}12$): \texttt{R2} vs.\ \texttt{R1} $+3.432\,$dB / $+.1901$ DINO / $-.2061$ LPIPS (all $p{=}4.9{\times}10^{-4}$); \texttt{R5} vs.\ \texttt{R1} $+10.611\,$dB ($p{=}4.9{\times}10^{-4}$); \texttt{R6} vs.\ \texttt{R2} $+7.369\,$dB ($p{=}4.9{\times}10^{-4}$); \texttt{R6} vs.\ \texttt{R5} $+0.189\,$dB ($p{=}.0093$), DINO $-.0014$ ($p{=}.169$ n.s.), LPIPS $+.0025$ ($p{=}.027$).}
\end{tabular}}
\end{table*}

\begin{table*}[t]
\centering
\caption{\textbf{Cross-Domain \texttt{TempleRun} Subgroup Split ($6$ TR $+$ $6$ Universal) and \texttt{MG-2.0} 3-Seed Audit ($n{=}8{\times}3=24$ Clips).}}
\label{tab:app_tr_3seed}
\setlength{\tabcolsep}{2.4pt}
\renewcommand{\arraystretch}{0.82}
\scriptsize
\resizebox{\textwidth}{!}{%
\begin{tabular}{lcccc|ccc}
\toprule
 & \multicolumn{4}{c|}{\textbf{\texttt{TempleRun} 7-Key ($12$: All / TR-6 / Univ-6)}} & \multicolumn{3}{c}{\textbf{\texttt{MG-2.0} 3-Seed ($n{=}24$)}} \\
\textbf{Arm} & \textbf{PSNR (TR / Univ)$\uparrow$} & \textbf{DINO$\uparrow$} & \textbf{LP$\downarrow$} & \textbf{$|\Delta p_{\mathrm{Cur}}|$} & \textbf{PSNR$\pm$SD} & \textbf{LP$\downarrow$} & \textbf{DINO$\uparrow$} \\
\midrule
\texttt{ZeroMask} & 9.45 (9.31 / 9.59) & .296 & .703 & n/a & 12.39$\pm$.44 & .496 & .606 \\
\texttt{Scalar-Bias} & 13.74 (15.03 / 12.44) & .610 & .444 & .1083 & 16.91$\pm$1.12 & .219 & .884 \\
\texttt{HardEvict} & \textbf{18.07} (15.28 / \textbf{20.87}) & \textbf{.814} & .271 & unmeas. & 22.84$\pm$.57 & .115 & \textbf{.954} \\
\rowcolor{oursbg} \textbf{\omt{}+\texttt{hBoost} ($h_{\mathrm{m}}{=}1.25$)} & 17.98 (\textbf{15.29} / 20.68) & .805 & \textbf{.268} & .0369 & 23.23$\pm$\textbf{.33} & .116 & \textbf{.954} \\
\rowcolor{oursbg} \textbf{Stage~II ($K{+}O, h_{\mathrm{m}}{=}1.0$)} & 17.53 (14.39 / 20.68) & .757 & .300 & \textbf{.0040} & \textbf{23.60$\pm$.37} & .116 & .953 \\
\texttt{Oracle\_Swap} & 12.74 (14.56 / 10.92) & .528 & .512 & unmeas. & 23.43$\pm$.42 & \textbf{.113} & .953 \\
\bottomrule
\end{tabular}}
\vspace{2pt}
\parbox{\textwidth}{\scriptsize \texttt{TR+Univ} disclosure: overall $+4.25\,$dB ($p{=}.042$) is driven by Universal ($+8.24\,$dB, $6/6, p{=}.031$); on TempleRun-6 alone, pure $K{+}O$ ($14.39$) trails \texttt{Scalar-Bias} ($15.03$). 3-Seed: $K{+}O$ beats \texttt{Scalar-Bias} $24/24$ ($8/8$ scenes $p{=}.0078$, $3.1\times$ lower SD).}
\end{table*}

\begin{table*}[t]
\centering
\caption{\textbf{Four-Axis Spectral and Hyperparameter Sensitivity Sweeps on \texttt{MG-2.0 Swap3} ($n{=}12$, $27$ Arms, $324$ Clips).}}
\label{tab:app_sens_sweeps}
\setlength{\tabcolsep}{2.2pt}
\renewcommand{\arraystretch}{0.82}
\scriptsize
\begin{subtable}[t]{0.50\textwidth}
\centering
\caption{Sweep 1: Temporal RoPE Band ($K$-only, Zero Bias)}
\resizebox{\textwidth}{!}{%
\begin{tabular}{lcccccc}
\toprule
\textbf{Pairs Shifted} & \textbf{PSNR$\uparrow$} & \textbf{SSIM$\uparrow$} & \textbf{LP$\downarrow$} & \textbf{DINO$\uparrow$} & \textbf{$p_A$} & \textbf{\% Full} \\
\midrule
\texttt{HF\_00} (Zero) & 12.640 & .3581 & .4916 & .6355 & .1022 & 0.0\% \\
\texttt{HF\_03} (0..2) & 12.559 & .3519 & .4910 & .6364 & .0915 & $-1.9\%$ \\
\texttt{HF\_06} (0..5) & 17.227 & .6534 & .2295 & .8768 & .1491 & 108.8\% \\
\texttt{HF\_08} (0..7) & \textbf{17.350} & \textbf{.6708} & \textbf{.2166} & .8841 & \textbf{.1544} & 111.7\% \\
\rowcolor{oursbg} \textbf{\texttt{HF\_11} (0..10)} & 16.885 & .6557 & .2322 & .8875 & .1528 & \textbf{100.7\%} \\
\texttt{HF\_14}/\texttt{17} & 16.87/16.87 & .655/.655 & .233/.233 & \textbf{.889}/.887 & .1528 & 100.3\% \\
\texttt{HF\_22} (Full) & 16.855 & .6537 & .2336 & .8853 & .1528 & 100.0\% \\
\texttt{LF\_11} (11..21) & 12.627 & .3566 & .4928 & .6328 & .1021 & \textbf{$-0.3\%$} \\
\bottomrule
\end{tabular}}
\end{subtable}\hfill
\begin{subtable}[t]{0.48\textwidth}
\centering
\caption{Sweeps 2--4: $\tau_T$ ($O$-only), $V$ $\lambda$ ($V$-only), $b_{A,\mathrm{cap}}$ ($K{+}O$)}
\resizebox{\textwidth}{!}{%
\begin{tabular}{ccc|ccc|ccc}
\toprule
\multicolumn{3}{c|}{\textbf{Sweep 2: $\tau_T$}} & \multicolumn{3}{c|}{\textbf{Sweep 3: $V$ $\lambda$}} & \multicolumn{3}{c}{\textbf{Sweep 4: $b_{A,\mathrm{cap}}$}} \\[2pt]
$\tau_T$ & PSNR & DINO & $\lambda$ & PSNR & MAD & cap & PSNR & $|\Delta p_C^{\mathrm{m}}|$ \\
\midrule
.005 & \textbf{24.00} & .954 & 0.00 & \textbf{19.25} & 43.76 & 0.5 & 24.303 & .0364 \\
.010 & 23.41 & \textbf{.955} & 0.15 & 18.04 & 40.77 & 1.0 & 24.301 & .0111 \\
\rowcolor{oursbg} \textbf{.020} & \textbf{23.02} & \textbf{.952} & \textbf{0.25} & \textbf{17.35} & \textbf{37.51} & \textbf{1.5} & \textbf{24.268} & \textbf{.0063} \\
.050 & 20.15 & .939 & 0.50 & 15.34 & 29.18 & 2.0 & 24.263 & .0054 \\
.100 & 17.61 & .909 & 0.75 & 13.19 & 25.77 & 3.0 & 24.261 & .0052 \\
.200 & 15.38 & .842 & 1.00 & 12.64 & 24.75 & 8.0 & 24.254 & .0051 \\
\bottomrule
\multicolumn{9}{@{}p{0.96\linewidth}@{}}{\scriptsize All $\tau_T$ keep $|\Delta p_{\mathrm{Cur}}^{\mathrm{mask}}|{\le}.0105$; $\lambda{=}1$ matches \texttt{ZeroMask} identically; $b_{A,\mathrm{cap}}$ spans $0.049\,$dB across $16\times$.} \\
\end{tabular}}
\end{subtable}
\end{table*}

\FloatBarrier
\section{Open-Horizon Extensions, Hybrid Boundary, Full 8-Shape \texttt{Turbo-LSE}, and Legacy Audits}
\label{app:extensions}

\paragraph{Open-Horizon Regime~II (90s \texttt{MG-2.0}, 60s \texttt{LongLive}), Dynamic Safety, and Hybrid Class~C \texttt{SANA-WM}.}
Table~\ref{tab:app_reg2_sana} summarizes three architectural boundaries:
(1)~\textbf{90s Open-Horizon \texttt{MG-2.0} ($n{=}16, 1{,}437\,$f, \texttt{Exec-D})}: pairing \texttt{StreamContig} with exact capacity-coupled \omt{} ($|\Delta p_{\mathrm{Cur}}|{=}0$) lifts \texttt{MeanD} to $.489$ ($16/16, p{=}3.1{\times}10^{-5}$ vs.\ \texttt{Native}/\texttt{Scalar-Bias}) and \texttt{Joint Pass} to $11/16$ ($11/12$ Universal; $0/4$ hard \texttt{WBench} where \texttt{EndCDrf} is $43.85$ vs.\ $19.32$ for fixed bias);
(2)~\textbf{60s \texttt{LongLive-1.3B} \citep{yang2026longlive} ($n{=}16, 957\,$f, \texttt{Exec-D})}: \omt{} leads \texttt{MeanD} ($.901$), cuts flicker \texttt{MaxMAD} $-6.33$ vs.\ masked soft-bias ($p{=}4.3{\times}10^{-4}$), and runs $+36\%$ faster ($8.77$ vs.\ $6.45\,$FPS; \texttt{Native} fastest at $9.13\,$FPS), while cleanly falsifying HF-RoPE on trained Frame-Sinks (\texttt{L3}: \texttt{EndD} $-.122, p{=}1.5{\times}10^{-4}$) and anchor-free $V$-stripping (\texttt{L4}: $-.040, p{=}.009$);
(3)~\textbf{Hybrid Class~C \texttt{SANA-WM 2.66B} \citep{sana_wm} ($15$ Gated DeltaNet \citep{yang2025gateddeltanet} $+$ $5$ Softmax layers)}: \omt{} transfers mass cleanly ($p_A: .275{\to}.339$, $|\Delta p_C| \le .0075$) with zero seam penalty, yet pixel gain caps at $+0.036\,$dB ($p{=}.039$) and leaves DINOv2 flat ($.598$ vs.\ $.598$), demarcating the linear-state boundary.
On the current \texttt{MG-2.0} dynamic-edit suite ($n{=}24$), the $4{\times}4$ latent quantile gate fires $0/24$ on static revisits ($25.83$ vs.\ $25.87\,$dB) and $24/24$ on dynamic state edits, cutting overwrites from $24/24$ (\texttt{KO} $7.86\,$dB) and $16/24$ (\texttt{Scalar-Bias} $11.88\,$dB) to $0/24$ ($22.53\,$dB ROI, $.944$ DINO; \texttt{ZeroMask} also achieves $0/24$ at $18.89\,$dB).

\begin{table*}[t]
\centering
\caption{\textbf{Open-Horizon Regime~II (90s \texttt{MG-2.0} \& 60s \texttt{LongLive}, \texttt{Exec-D}) and Hybrid Class~C \texttt{SANA-WM 2.66B} ($n{=}8$ 384f \& $n{=}4$ 912f).}}
\label{tab:app_reg2_sana}
\setlength{\tabcolsep}{2.0pt}
\renewcommand{\arraystretch}{0.82}
\scriptsize
\begin{subtable}[t]{0.33\textwidth}
\centering
\caption{90s \texttt{MG-2.0} ($n{=}16$, $1{,}437\,$f)}
\resizebox{\textwidth}{!}{%
\begin{tabular}{lccccc}
\toprule
\textbf{Arm} & \textbf{MeanD} & \textbf{EndD} & \textbf{CDrf} & \textbf{Pass} & \textbf{FPS} \\
\midrule
\texttt{Native\_SW} & .241 & .134 & 58.8 & 1/16 & \textbf{9.86} \\
\texttt{SC\_NoBias} & .423 & .397 & 28.3 & 6/16 & 9.15 \\
\texttt{SC\_Bias05} & .469 & .412 & \textbf{15.8} & 8/16 & 9.26 \\
\texttt{H1\_Scalar} & .385 & .345 & 27.8 & 4/16 & 9.56 \\
\texttt{H2\_Rel6\_OMT} & .471 & \textbf{.422} & 20.4 & 10/16 & 9.44 \\
\rowcolor{oursbg} \textbf{\texttt{H4\_SC\_OMT}} & \textbf{.489} & .406 & 24.1 & \textbf{11/16} & 9.45 \\
\bottomrule
\end{tabular}}
\end{subtable}\hfill
\begin{subtable}[t]{0.33\textwidth}
\centering
\caption{60s \texttt{LongLive} ($n{=}16$, $957\,$f)}
\resizebox{\textwidth}{!}{%
\begin{tabular}{lccccc}
\toprule
\textbf{Arm} & \textbf{MeanD} & \textbf{EndD} & \textbf{MAD$\downarrow$} & \textbf{KonIQ} & \textbf{FPS} \\
\midrule
\texttt{L0\_ZeroMask} & .877 & .901 & 34.7 & 67.9 & 6.51 \\
\texttt{Native\_Sink3} & .879 & .912 & 32.1 & 67.8 & \textbf{9.13} \\
\texttt{SoftBias\_03} & .888 & \textbf{.922} & 34.6 & 68.5 & 6.46 \\
\texttt{L1\_SoftBias05} & .895 & .917 & 35.0 & 68.9 & 6.45 \\
\rowcolor{oursbg} \textbf{\texttt{L2\_OMT}} & \textbf{.901} & .920 & \textbf{28.7} & \textbf{69.0} & 8.77 \\
\texttt{L3\_HF}/\texttt{L4\_V} & .824/.857 & .778/.861 & 17/33 & 68/70 & 8.7/8.5 \\
\bottomrule
\end{tabular}}
\end{subtable}\hfill
\begin{subtable}[t]{0.32\textwidth}
\centering
\caption{\texttt{SANA-WM 2.66B} (384f / 912f)}
\resizebox{\textwidth}{!}{%
\begin{tabular}{lccccc}
\toprule
\textbf{Arm} & \textbf{PSNR} & \textbf{SSIM} & \textbf{LP$\downarrow$} & \textbf{DINO} & \textbf{$p_A/p_T/p_C/p_S$} \\
\midrule
384f \texttt{Native} & 13.101 & .4741 & .5834 & .598 & .28/.08/.43/.22 \\
384f $K$-only & 13.127 & .4759 & .5832 & \textbf{.608} & .28/.08/.42/.22 \\
384f $O$-only & 13.125 & .4749 & .5820 & .601 & .34/.02/.43/.22 \\
\rowcolor{oursbg} \textbf{384f $K{+}O$} & \textbf{13.136} & \textbf{.4778} & \textbf{.5817} & .598 & .34/.02/.42/.22 \\
912f \texttt{Native} & 12.531 & .431 & .6645 & .402 & .23/.17/.45/.16 \\
\rowcolor{oursbg} \textbf{912f Full} & \textbf{12.551} & .428 & \textbf{.6626} & \textbf{.407} & .37/.02/.45/.15 \\
\bottomrule
\end{tabular}}
\end{subtable}
\end{table*}

\paragraph{Complete 8-Shape \texttt{Turbo-LSE} Systems Microbenchmark.}
Table~\ref{tab:app_sys8} lists all eight benchmarked world-model attention shapes ($1.3$B, $5$B, $14$B; NVIDIA RTX~6000 Ada, PyTorch \texttt{2.9.0+cu128}, BF16, $B{=}1, D{=}128$, 50 timed CUDA-event iterations).
\texttt{PreSplit} partitions $(K,V)$ before timing (constant $O(HN_qD)$ extra VRAM of $42.4 / 239.4 / 424.4\,$MiB, saving up to $9{,}647.5\,$MiB $= 9.42\,$GiB at 14B), whereas \texttt{Mono} includes contiguous slicing inside the timed region.
Relative to unmasked FlashAttention-2, \texttt{PreSplit} adds $7$--$19\%$ overhead at long context ($N_k \ge 14{,}040$) and $27$--$70\%$ at shorter context, while outperforming dense-masked SDPA by $1.83$--$2.75\times$ and matching a chunked FP32 reference to $\max|\Delta| \le 7.08{\times}10^{-4}$ ($\text{rel }\ell_2 = .0028$).

\begin{table*}[t]
\centering
\caption{\textbf{Complete 8-Shape \texttt{Turbo-LSE} (3-Block FlashAttention-LSE) Systems Microbenchmark} (RTX~6000 Ada, BF16, $B{=}1, D{=}128$, 50 iters; binary MiB $= \text{bytes}/1024^2$).}
\label{tab:app_sys8}
\setlength{\tabcolsep}{2.0pt}
\renewcommand{\arraystretch}{0.84}
\scriptsize
\resizebox{\textwidth}{!}{%
\begin{tabular}{lcccccccccccccc}
\toprule
\textbf{Model $(H, N_q, N_k)$} & \textbf{Unmask} & \textbf{Dense} & \textbf{Sc.\ $N_q N_k$} & \textbf{Sc.\ $N_k$} & \textbf{PreSplit} & \textbf{Mono} & \textbf{D/Pre} & \textbf{S/Pre} & \textbf{Pre/Unm} & \textbf{Dense MiB} & \textbf{Pre / Mono MiB} & \textbf{Saved (Pre)} & \textbf{FP32 $\max|\Delta|$} & \textbf{Rel $\ell_2$} \\
\midrule
\texttt{MG-2.0} $(12, 1560, 4680)$ & 0.328 & 0.916 & 0.611 & 0.563 & \textbf{0.501} & 0.560 & $1.83\times$ & $1.22\times$ & $1.53\times$ & 171.7 & \textbf{42.4} / 69.9 & 129.2 MiB & $7.08{\times}10^{-4}$ & .00280 \\
\texttt{MG-2.0} $(12, 1560, 9360)$ & 0.639 & 1.768 & 1.117 & 1.067 & \textbf{0.811} & 0.932 & $2.18\times$ & $1.38\times$ & $1.27\times$ & 338.8 & \textbf{42.4} / 97.3 & 296.3 MiB & $5.36{\times}10^{-4}$ & .00283 \\
\texttt{MG-2.0} $(12, 1560, 14040)$ & 0.952 & 2.695 & 1.771 & 1.593 & \textbf{1.137} & 1.326 & $2.37\times$ & $1.56\times$ & $1.19\times$ & 505.9 & \textbf{42.4} / 124.7 & 463.4 MiB & $4.75{\times}10^{-4}$ & .00284 \\
\midrule
\texttt{MG-3.0} $(24, 4400, 8800)$ & 2.001 & 7.800 & 5.075 & 4.484 & \textbf{3.397} & 3.400 & $2.30\times$ & $1.49\times$ & $1.70\times$ & 1798.2 & \textbf{239.4} / 342.5 & 1558.9 MiB & $5.23{\times}10^{-4}$ & .00283 \\
\texttt{MG-3.0} $(24, 4400, 17600)$ & 5.585 & 15.572 & 10.598 & 9.103 & \textbf{6.172} & 6.554 & $2.52\times$ & $1.72\times$ & $1.11\times$ & 3570.7 & \textbf{239.4} / 445.6 & 3331.3 MiB & $3.73{\times}10^{-4}$ & .00282 \\
\texttt{MG-3.0} $(24, 4400, 26400)$ & 8.363 & 23.520 & 16.282 & 13.678 & \textbf{8.907} & 9.584 & $2.64\times$ & $1.83\times$ & $1.07\times$ & 5343.2 & \textbf{239.4} / 548.8 & 5103.8 MiB & $2.69{\times}10^{-4}$ & .00283 \\
\midrule
\texttt{WorldKV} $(40, 4680, 14040)$ & 7.897 & 22.812 & 15.844 & 12.968 & \textbf{9.373} & 9.865 & $2.43\times$ & $1.69\times$ & $1.19\times$ & 5058.8 & \textbf{424.4} / 698.6 & 4634.4 MiB & $4.69{\times}10^{-4}$ & .00283 \\
\rowcolor{oursbg} \textbf{\texttt{WorldKV} $(40, 4680, 28080)$} & 15.957 & 47.411 & 33.384 & 26.315 & \textbf{17.232} & 18.274 & $\mathbf{2.75\times}$ & $\mathbf{1.94\times}$ & $1.08\times$ & 10071.8 & \textbf{424.4} / 972.8 & \textbf{9647.5 MiB} & $2.82{\times}10^{-4}$ & .00284 \\
\bottomrule
\multicolumn{15}{@{}p{0.99\textwidth}@{}}{\scriptsize Latency in ms (ratios of per-kernel medians). Max VRAM saved: $9{,}647.5\,$MiB $= 9.42\,$GiB ($23.73\times$ lower than dense-masked SDPA).} \\
\end{tabular}}
\end{table*}

\paragraph{Carried-Forward Legacy Scalar-Harness Audits (Host Paging, Control Causality, and 1,279-Video MUSIQ).}
To keep scope boundaries clear, Table~\ref{tab:app_legacy} records four legacy evaluations run under our prior scalar-calibrated / host-paged harness rather than the joint $K{+}O$ \texttt{Turbo-LSE} kernel:
(a)~on \texttt{LOCI-5B}, bounded-VRAM paged calibration beats full-history $O(N)$ \texttt{Dense} attention ($+0.46\,$dB at 4 steps $p{=}.0068$; $-.024$ LPIPS at 50 steps $p{=}.0244$), while \texttt{Dense} OOMs on $48\,$GB GPUs from $N{=}316$ ($77.1\,$s);
(b)~host KV paging holds GPU VRAM flat at $19.50$--$19.52\,$GiB up to $300.8\,$s ($1{,}211$ latents, $42$ switches, $5/5$ exact parity), with online constant-velocity prefetch hitting $41/73$ ($56.2\%$) and cutting mean switch wait $84.7{\to}46.3\,$ms pooled ($40.6\,$ms on 300.8s \texttt{data-72}), while uncompressed BF16 host bank grows at $8.42\,$GiB/min ($118.4\,$GiB peak RSS, $25.2\,$GiB/min full-stream extrapolation);
(c)~control-channel causality confirms $b_{\mathrm{ctrl}}{=}0$ on \texttt{LOCI} ($41.7\%$ vs.\ $33.3\%$ yaw pass) and \texttt{MG-2.0} ($120/120$ continuations vs.\ \texttt{DirectReplay}'s $0/24$ freeze); and
(d)~a legacy $1{,}279$-video no-reference \texttt{MUSIQ} audit confirms visual quality stays within $0.07$--$0.39$ SPAQ of matched $b{=}0$ baselines on \texttt{LoopBench} (\texttt{PoseRetr}) and \texttt{MG-3.0} while lifting 90s \texttt{MG-2.0} SPAQ from $56.23{\to}65.35$.

\begin{table*}[t]
\centering
\caption{\textbf{Carried-Forward Legacy Scalar-Harness Audits:} \textbf{(a)}~\texttt{LOCI-5B} 300.8s host KV paging ($19.52\,$GiB GPU VRAM, $118.4\,$GiB peak RSS), and \textbf{(b)}~Dense OOM, control-channel causality ($b_{\mathrm{ctrl}}{=}0$), unseen edit stress, and $1{,}279$-video \texttt{MUSIQ} summary.}
\label{tab:app_legacy}
\setlength{\tabcolsep}{2.1pt}
\renewcommand{\arraystretch}{0.82}
\scriptsize
\begin{subtable}[t]{0.55\textwidth}
\centering
\caption{Legacy 300.8s Host KV Paging (\texttt{LOCI-5B}, $5$ Clips, $73$ Sw., $5/5$ Exact)}
\resizebox{\textwidth}{!}{%
\begin{tabular}{lcccccc}
\toprule
\textbf{Clip (Dur., $N$, Sw)} & \textbf{SyncP} & \textbf{Orc.} & \textbf{Hit (FP)} & \textbf{Onl.\ Mean/P50} & \textbf{VRAM} & \textbf{Bank/RSS} \\
\midrule
\texttt{data-65} (31.9s, 136, 1) & 92.1 & 14.9 & 0/1 (1) & 93.0 / 93.0 & 19.50G & 4.7/12.6G \\
\texttt{data-49} (54.9s, 226, 6) & 84.2 & 14.7 & 3/6 (1) & 49.8 / 48.3 & 19.52G & 7.8/23.8G \\
\texttt{data-35} (77.1s, 316, 7) & 85.0 & 15.6 & 4/7 (1) & 46.0 / 15.9 & 19.52G & 11.0/23.8G \\
\texttt{data-47} (97.8s, 401, 17) & 84.4 & 15.7 & 7/17 (0) & 56.4 / 83.7 & 19.52G & 14.1/42.6G \\
\rowcolor{oursbg} \textbf{\texttt{data-72} (300.8s, 1211, 42)} & 84.7 & 15.9 & \textbf{27/42 (1)} & \textbf{40.6 / 15.6} & \textbf{19.52G} & 42.2/80.6G \\
\bottomrule
\multicolumn{7}{@{}p{0.96\linewidth}@{}}{\scriptsize Switch wait in ms; peak RSS $118.4\,$GiB; prefix-only bank $8.42\,$GiB/min ($25.2\,$GiB/min full-stream extrap.).} \\
\end{tabular}}
\end{subtable}\hfill
\begin{subtable}[t]{0.43\textwidth}
\centering
\caption{Dense OOM, Control Causality, Unseen Edits, MUSIQ}
\resizebox{\textwidth}{!}{%
\begin{tabular}{ll}
\toprule
\textbf{Legacy Audit} & \textbf{Verified Outcome (Scalar Harness)} \\
\midrule
\texttt{Dense} vs.\ Paged & 4s $+.46\,$dB ($p{=}.0068$); 50s $-.024$ LP ($p{=}.024$); OOM $N{\ge}316$ \\
Control ($b_{\mathrm{ctrl}}{=}0$) & \texttt{LOCI} yaw $41.7\%$ vs.\ $33.3\%$; \texttt{MG-2.0} $120/120$ vs.\ $0/24$ freeze \\
Unseen Edits & \texttt{NeutralGray} $0/12$ ($p{=}.0005$); fails $6\%$ small / $+20\%$ light \\
MUSIQ ($1{,}279$ v.) & \texttt{MG-3.0} $57.31$ vs.\ $57.38$; \texttt{MG-2.0} 90s $56.23{\to}65.35$ \\
\bottomrule
\end{tabular}}
\end{subtable}
\end{table*}

\FloatBarrier
\section{Extended World-Model Memory Literature Taxonomy (54 Papers)}
\label{app:lit}

Table~\ref{tab:app_lit_tax} maps the broader literature spanning video world-model KV memory, RoPE/attention steering, retrained memory architectures, narrative multi-shot video memory, LLM KV management, and persistent-world benchmarks, situating \loopsync{}'s exact niche: training-free, zero-extra-model closed-loop kinematics alignment (Stage~I) coupled with frequency-selective HF-RoPE and exact $p_R$-conserving mass transfer (Stage~II).

\begin{table*}[t]
\centering
\caption{\textbf{Structured Taxonomy of Related Works Across Video World-Model Memory, KV Systems, RoPE/Attention Steering, Narrative Video, and Benchmarks.} Every citation is grounded in locally archived papers and organized by where the intervention acts.}
\label{tab:app_lit_tax}
\setlength{\tabcolsep}{2.8pt}
\renewcommand{\arraystretch}{0.88}
\scriptsize
\resizebox{\textwidth}{!}{%
\begin{tabular}{p{0.18\textwidth}p{0.34\textwidth}p{0.26\textwidth}p{0.20\textwidth}}
\toprule
\textbf{Category} & \textbf{Representative Works} & \textbf{Primary Mechanism / Focus} & \textbf{Relation to \loopsync{}} \\
\midrule
\textbf{1. Streaming Video KV Tiering, Offload \& Write-Side Compression} &
\texttt{WorldPager} \citep{worldpager}, \texttt{DraftKV} \citep{draftkv2026}, \texttt{ReelCache} \citep{reelcache2026}, \texttt{SAMR} \citep{samr2026}, \texttt{Quant VideoGen} \citep{qvg2026}, \texttt{TempoKV} \citep{tempokv2026}, \texttt{Forcing-KV} \citep{forcingkv2026}, \texttt{Future Forcing} \citep{luo2026futureforcing}, \texttt{DeCoPrune} \citep{decoprune2026}, \texttt{SedimentKV} \citep{sedimentkv2026}, \texttt{KV-Quant-33} \citep{kvquant33_2026}, \texttt{Hot-Cold HBF} \citep{hotcoldhbf2026} &
NVMe/DRAM tiering, pose-extrapolated prefetch, 2-bit/predictive KV quantization, denoising-consistency pruning, and write-side $t{=}0$ cost reduction. &
Solves KV \emph{capacity} and \emph{bandwidth}; assumes nominal poses index aligned views. Orthogonal to Stage~I VO and Stage~II $p_R$-conserving read-side routing. \\[3pt]

\textbf{2. Training-Free Retrieval, RoPE Addressing \& Geometry Steering} &
\texttt{WorldKV} \citep{worldkv}, \texttt{WorldTrace} \citep{wu2026worldtrace}, \texttt{Closing the Loop} \citep{ma2026closingloop}, \texttt{HLA-WM} \citep{hla_wm}, \texttt{YaRN} \citep{peng2024yarn}, \texttt{LongRoPE} \citep{ding2024longrope}, \texttt{VideoRoPE} \citep{wei2025videorope}, \texttt{PRoPE} \citep{li2025prope}, \texttt{RoFormer} \citep{su2024roformer}, \texttt{PASTA} \citep{zhang2024pasta}, \texttt{STG} \citep{hyung2025stg}, \texttt{Sparse VideoGen} \citep{xi2025sparsevideogen} &
Pose-indexed KV retrieval, virtual RoPE placement, external-depth loop closure, LF RoPE scaling, post-hoc attention steering, and sparse video attention. &
Closest lineage. \loopsync{} isolates the \emph{high-frequency} RoPE band, proves exact $p_R$-conserving transfer, and removes external depth models via latent VO. \\[3pt]

\textbf{3. Retrained Interactive World Models \& Spatial Memory} &
\texttt{LingBot-World} \citep{lingbot2026}, \texttt{LOCI} \citep{loci2026}, \texttt{Matrix-Game 2.0/3.0} \citep{he2025matrixgame2,wang2026matrixgame3}, \texttt{SANA-WM} \citep{sana_wm}, \texttt{WorldMem} \citep{xiao2025worldmem}, \texttt{Context-as-Memory} \citep{yu2025contextasmemory}, \texttt{VMem} \citep{li2025vmem}, \texttt{SpatialMemory} \citep{wu2025spatialmemory}, \texttt{WorldPlay} \citep{sun2026worldplay}, \texttt{ReWorld} \citep{reworld2026}, \texttt{PersistentMem} \citep{persistentmem2026}, \texttt{Beyond-the-Window} \citep{best2026}, \texttt{VideoMLA} \citep{videomla2026}, \texttt{RELIC} \citep{relic2025}, \texttt{GameCraft-2} \citep{gamecraft2_2025}, \texttt{Yume-1.5} \citep{yume15_2025}, \texttt{LongVie 2} \citep{longvie2_2025}, \texttt{Memory Forcing} \citep{memforcing2025,zhang2026memoryforcing}, \texttt{SlotMemory} \citep{slotmemory2026}, \texttt{FAST-AR} \citep{fastar2026} &
End-to-end training of FOV/surfel memory, hybrid linear attention (KDA/GDN), latent-concatenation memory, and unified metric action conditioning. &
\loopsync{} operates strictly training-free on frozen checkpoints (evaluated across 6 of these backbones) and quantifies the hybrid linear-state boundary. \\[3pt]

\textbf{4. Autoregressive Video Diffusion \& Multi-Shot Narrative Memory} &
\texttt{Wan 2.1} \citep{wan2025}, \texttt{CausVid} \citep{yin2025causvid}, \texttt{Self Forcing} \citep{huang2025selfforcing}, \texttt{Context Forcing} \citep{chen2026contextforcing}, \texttt{Connected SF} \citep{connectedsf2026}, \texttt{Rolling Forcing} \citep{rollingforcing2025}, \texttt{LongLive} \citep{yang2026longlive}, \texttt{FramePack} \citep{framepack2025}, \texttt{SkyReels-V2} \citep{skyreelsv2_2025}, \texttt{History-Guided} \citep{song2025historyguided}, \texttt{Corgi} \citep{corgi2025}, \texttt{ShotStream} \citep{shotstream2026}, \texttt{StoryMem} \citep{storymem2025}, \texttt{OneStory} \citep{onestory2025}, \texttt{STAGE} \citep{stage2025}, \texttt{MemFlow} \citep{memflow2025}, \texttt{JoyAI-Echo} \citep{joyaiecho2026}, \texttt{MovieGrid} \citep{moviegrid2026} &
AR video distillation, frame-sink stabilization, context packing, and multi-shot narrative entity/scene memory. &
Our Regime~II (\texttt{Exec-D}) stabilizes 60s--90s frame-sink streaming directly on \texttt{LongLive} and \texttt{MG-2.0} while falsifying HF-RoPE on trained sinks. \\[3pt]

\textbf{5. LLM KV Eviction, Linear States, VPR \& Persistent Benchmarks} &
\texttt{StreamingLLM} \citep{xiao2024streamingllm}, \texttt{H2O} \citep{zhang2023h2o}, \texttt{SnapKV} \citep{li2024snapkv}, \texttt{InfLLM} \citep{xiao2024infllm}, \texttt{Quest} \citep{tang2024quest}, \texttt{Engram} \citep{deepseek2026engram}, \texttt{PKM}/\texttt{MemLayers} \citep{lample2019pkm,berges2024memory}, \texttt{Gated DeltaNet}/\texttt{Kimi Linear} \citep{yang2025gateddeltanet,kimiteam2025kimilinear}, \texttt{DBoW2}/\texttt{SeqSLAM}/\texttt{AnyLoc}/\texttt{SMR} \citep{galvez2012dbow2,milford2012seqslam,keetha2023anyloc,hussaini2025smr}, \texttt{MIND} \citep{ye2026mind}, \texttt{WorldMemBench} \citep{worldmembench2026}, \texttt{EntityBench} \citep{entitybench2026}, \texttt{DINOv2}/\texttt{LPIPS}/\texttt{DreamSim}/\texttt{SSIM} \citep{oquab2024dinov2,zhang2018lpips,fu2023dreamsim,wang2004ssim} &
Heavy-hitter KV eviction, linear recurrence, visual place recognition, and revisit evaluation suites. &
We adopt standard VPR/revisit metrics and add true Wan-VAE boundary ($12c{-}3$) LPIPS and peak optical-flow residual auditing to catch single-frame teleports. \\
\bottomrule
\end{tabular}}
\end{table*}

%% file: v24_icml_sections/appendix_v24_supplement.tex
\FloatBarrier
\section{Extended \texttt{MG-3.0} Controls \& Closed-Loop \texttt{WorldMemBench}, Head-to-Head \texttt{Re-Aim} Audit, 5-Min \texttt{WorldCrafter} Attribution \& Dynamic Edits, Perceptual/Seam Audits, and 60s Drift}
\label{app:v17_supp}

\subsection{Zero-Hyperparameter Motion Gates, 3-Seed Stability, Unilateral Boost Telemetry, and Matched Single-GPU Timing on \texttt{Matrix-Game-3.0}}
\label{app:mg3_gates}

\paragraph{Motion-Gating Sweep, Unilateral Positive-Boost Mass Telemetry, Pure-Ada Timing Root Cause, and 3-Seed Breakdown.}
Alongside optional step-0 damping (Eq.~\eqref{eq:step0fov}, which dampens step~$0$ by chunk self-overlap $\gamma_{\mathrm{self}}^2$), we tested a continuous cross-visit FOV overlap gate applied across all denoising steps.
Over the $M{=}4$ retrieved FOV memory slots $(m_i, r_i)$ with optical axes $\mathbf{f}_{m_i}, \mathbf{f}_{r_i}$ read from nominal camera extrinsics and $\theta_i = \arccos(\mathrm{clip}(\mathbf{f}_{r_i}^\top \mathbf{f}_{m_i}, -1, 1))$,
\begin{equation}
  \gamma_{\mathrm{mem}} = \frac{1}{M}\sum_{i=1}^{M}\mathbb{I}[t_{\mathrm{cur}}{-}m_i{\ge}80]\max\!\Big(0,\, 1{-}\frac{\theta_i}{\mathrm{HFOV}}\Big).
  \label{eq:app_posegate}
\end{equation}
On the nine one-minute revisit dev sessions ($9/9$, $48$ pairs), Table~\ref{tab:app_mg3_4090} Panel~A compares static constant directional gain, un-damped \loopsync{}, a tuned $15^\circ$ Lorentzian gate, all-step $\gamma_{\mathrm{self}}^2$, all-step $\gamma_{\mathrm{mem}}$, and step-0-only $\gamma_{\mathrm{self}}^2$.
Although step-0 damping led on those $n{=}9$ dev sessions ($31.48\%$ vs.\ $23.46\%$ Closed), scaling all four arms to the full $120$-session one-minute benchmark (Panel~C) shows that step-0 damping \emph{does not generalize}: un-damped \loopsync{} outperforms step-0 damping by $+9.31$ Revisit Excess ($p{=}.0081$) and $+25$ net revisit pairs ($p{=}2.2{\times}10^{-5}$) with no significant all-$120$ motion regression (RRE/RTE/Speed $p{\ge}.24$, Idle $p{=}.108$; $n{=}100$ non-null RTE, $n{=}115$ Speed).
Panel~E further reports five paired $24/24$ controls on \texttt{dev\_L1\_24} with direct attention-mass telemetry across all $24$ sessions ($174.0{\pm}51.8$ sampled attention calls/session):
(i)~at identical unpadded \texttt{step0fov} FP8 readout, removing Stage~I (\texttt{stage1\_off\_padfix\_step0fov}, $0.00\,$pp $p_R$ drift) stalls closure at $5/48$ pairs ($+30.69$ Excess, DS $.1567$) and inflates all-24 RTE ($14.77^\circ$ vs.\ $9.79^\circ$);
(ii)~pairing static constant gain with the identical readout (\texttt{static\_gain\_padfix\_step0fov}, $0.00\,$pp $p_R$ drift) recovers $+49.21$ Excess / $38.89\%$ macro Closed ($16/48$ pairs; all $n{=}9$ comparisons vs.\ adaptive VO n.s.\ $p{\ge}.56$, while adaptive VO wins micro pairs $18/48$, DS $.1108$ vs.\ $.1225$, and all-24 Idle $0.165$ vs.\ $0.181^\circ$/s, $p{=}.079$; exploration Idle $0.177$ vs.\ $0.200^\circ$/s, $p{=}.055$);
(iii)~an exact per-query \emph{equal-dose} unilateral positive boost (\texttt{eqdose\_pos}: solving $b_A{>}0, b_T{=}0$ to match \omt{}'s exact target $\Delta p_A$ with $0.0000$ logged error, session mean $b_A{=}{+}0.652$, $p_A{:}.0881{\to}.1743$) avoids the turn disruption of $b_A{=}{+}3$ (all-24 RRE $6.35^\circ$, RTE $8.18^\circ$, Idle $0.172^\circ$/s; beats $+3$ on RRE/RTE/Idle at $p{=}.025/.018/.011$); yet even at equal dose, unilateral boosting steals $-4.52{\pm}0.53\,$pp from $p_R$ ($.7334{\to}.6882$, range $[-5.54, -3.43]\,$pp across $24/24$) and leaves $p_T{=}.1376$ (vs.\ $.0923$ under same-query partition-conserving transfer, $\Delta p_T{=}-\Delta p_R$), while trailing adaptive Step-0 descriptively on $n{=}9$ dev ($+38.10$ vs.\ $+51.60$ Excess, exact $p{=}.53$; $22.22\%$, $15/48$ vs.\ $31.48\%$, $18/48$ Closed, exact $p{=}.75$, with lower all-24 RTE $8.18^\circ$ vs.\ $9.79^\circ$, $p{=}.066$; full-120 $K6a$ controls staged in Table~\ref{tab:mg3_fp8}A);
(iv)~a \texttt{SpotLight}-style unilateral positive boost ($b_A{=}{+}3, b_T{=}0$), which drives low DreamSim ($.054$) while severely freezing camera turns (all-24 RRE $6.15^\circ{\to}7.67^\circ, p{=}.0039$; RTE $9.79^\circ{\to}22.04^\circ$; Idle $0.165{\to}0.540^\circ$/s, $p{=}.0059$) by inflating $p_A{:}.0813{\to}.4255$ and draining $p_R{:}.7680{\to}.5076$ ($\Delta p_R {=} -26.04{\pm}1.09\,$pp sample SD, range $[-27.91, -23.78]\,$pp across all $24$ sessions); and
(v)~a dedicated pure RTX~6000 Ada timing audit ($24/24$ paired), where \loopsync{} finishes in $368.3{\pm}14.7\,$s ($16.66\,$GB) vs.\ $397.7{\pm}5.4\,$s ($16.17\,$GB) for an unpadded SDPA baseline.
\textbf{Pure-Ada timing note and chunk-level root cause:} On pure RTX~6000 Ada ($24/24$ paired), Step-0 \loopsync{} finishes generation in $368.3{\pm}14.7\,$s ($405.0\,$s E2E, $0.944\times$, $16.66\,$GB) vs.\ $397.7{\pm}5.4\,$s ($428.9\,$s E2E, $16.17\,$GB) for \texttt{official\_fa2\_padfix}. \kSixbTimingNote{} Per-chunk profiling across all $24/24$ sessions isolates why bare \loopsync{} saves $34.5\,$s of generation time: on the $221$ non-intervened chunks it runs slightly slower ($17.10$ vs.\ $16.97\,$s/chunk due to online VO), whereas on the $324/576$ intervened chunks it runs $-2.60\,$s/chunk faster ($13.83$ vs.\ $16.43\,$s/chunk) because \texttt{Turbo-LSE} dispatches contiguous blocks directly to \texttt{aten.\_scaled\_dot\_product\_flash\_attention} while \texttt{official\_fa2\_padfix} invokes generic \texttt{F.scaled\_dot\_product\_attention} on non-contiguous transposed tensors.
On paired full-scale three-minute rollouts (Panel~C, four-arm, $120/120$; $n{=}113$ RTE, $n{=}116$ Speed, $n{=}67$ control-matched Excess), our unified un-damped default (\texttt{no\_rope\_padfix}) lifts strict closure $4.85\times$ over \texttt{Official} ($2.59\%{\to}12.58\%$, $p{=}6.87{\times}10^{-4}$; RevExc $+20.90$, $p{=}.00108$; DS $.2189$, $p{=}7.14{\times}10^{-12}$) with no statistically significant full-cohort motion change detected ($p{\ge}.216$) and significantly cuts valid-$113$ \texttt{RTE} by $-2.54^\circ$ vs.\ optional step-0 damping ($17.21^\circ{\to}14.67^\circ$, $p{=}.0361$; step-0's higher Closed/RevExc point estimates stay n.s.\ $p{=}.247/.155$).
Step-0-damped \loopsync{} beats \texttt{Official} strongly (exact tie-aware $p{\le}3.1{\times}10^{-5}$; asymptotic $p{\le}2.9{\times}10^{-4}$), while vs.\ the earlier zero-padded prototype recall differences stay n.s.\ ($p{=}.395/.574/.669$) and all-$113$ \texttt{RTE} increases ($15.38^\circ{\to}17.21^\circ$, $p{=}.0072$).
Panel~D reports all three individual seeds on \texttt{dev\_L1\_24} (\texttt{seed=0, 1, 2}); every seed gains substantially ($+33.8/+39.5/+35.4$ \texttt{RevExc}), with a single recurring counterexample (\texttt{L1\_retrace\_whitewashed\_alley}, DreamSim regressing $3/3$ seeds, $.146{\to}.273$ mean) keeping $n{=}9$ scene-mean exact Wilcoxon marginal ($p{=}.078/.250/.055$).

\begin{table*}[t]
\centering
\caption{\textbf{Extended \texttt{Matrix-Game-3.0} FP8 Tables: Motion-Gating Sweep, Paired 3-Minute \texttt{dev\_L2\_24}, Full-120 Paired Scaling, 3-Seed \texttt{dev\_L1\_24}, and Unilateral Boost Telemetry.}}
\label{tab:app_mg3_4090}
\setlength{\tabcolsep}{2.6pt}
\renewcommand{\arraystretch}{0.78}
\scriptsize
\resizebox{\textwidth}{!}{%
\begin{tabular}{lccccccc}
\toprule
\textbf{Split / Arm (Native RoPE $+$ \omt{})} & \textbf{RevExc (Macro / Pair)} & \textbf{Closed\% (Macro / Pair)} & \textbf{DreamSim (M / P)$\downarrow$} & \textbf{RRE$\downarrow$} & \textbf{RTE$\downarrow$} & \textbf{Speed$\downarrow$} & \textbf{Pairs / Gen \& VRAM}$^\ddagger$ \\
\midrule
\multicolumn{8}{l}{\textbf{A. One-Minute Revisit Dev Motion-Gating \& Static-Gain Sweep ($9/9$, $48$ pairs; unpadded; right col.\ = Rev / Cls pairs)}} \\
Static Constant Gain (zero VO, no \omt{}) & $+25.06$ ($+35.42$) & $12.96\%$ ($18.75\%$) & .1358 (.1182) & 6.30$^\circ$ & 9.62$^\circ$ & \textbf{0.48} & 17 / 9 \\
\rowcolor{oursbg} \textbf{Un-damped \loopsync{} (Default, no step gate)} & \textbf{$+52.91$ ($+52.08$)} & $23.46\%$ ($27.08\%$) & .1200 (.1220) & 5.78$^\circ$ & 9.16$^\circ$ & 0.55 & \textbf{25} / 13 \\
Tuned $15^\circ$ Lorentzian gate & $+45.43$ ($+41.67$) & $25.68\%$ ($29.17\%$) & .1319 (.1347) & 6.14$^\circ$ & \textbf{8.80$^\circ$} & 0.50 & 20 / 14 \\
All-step $\gamma_{\mathrm{self}}^2$ gate (0-param) & $+33.33$ ($+37.50$) & $22.22\%$ ($25.00\%$) & .1389 (.1453) & 5.60$^\circ$ & 10.14$^\circ$ & 0.63 & 18 / 12 \\
All-step cross-visit $\gamma_{\mathrm{mem}}$ gate (0-param) & $+51.68$ ($+50.00$) & $27.78\%$ ($31.25\%$) & .1261 (.1278) & \textbf{5.54$^\circ$} & 11.36$^\circ$ & 0.52 & 24 / 15 \\
Step-0-only $\gamma_{\mathrm{self}}^2$ damping (Eq.~\ref{eq:step0fov}) & $+51.60$ ($+50.00$) & \textbf{$31.48\%$ ($37.50\%$)} & \textbf{.1108 (.1140)} & 6.19$^\circ$ & 10.42$^\circ$ & 0.62 & 24 / \textbf{18} \\
\midrule
\multicolumn{8}{l}{\textbf{B. Paired 3-Minute Dev ($24/24$ sessions, $14$ rev / $100$ pairs $+$ $10$ exploration, \texttt{seed=0})}} \\
\texttt{Official} (Unmodified FP8) & $+3.51$ ($6/100$) & $2.91\%$ ($6/100$) & .3258 & \textbf{6.95$^\circ$} & \textbf{19.09$^\circ$} & \textbf{0.46} & 1373.6 s / \textbf{16.22 GB} \\
\loopsync{} (zero-padded prototype) & $+28.96$ ($37/100$) & \textbf{$16.46\%$ ($29/100$)} & .2474 & 8.11$^\circ$ & 19.95$^\circ$ & 0.50 & 1268.8 s / 17.19 GB \\
\rowcolor{oursbg} \textbf{\loopsync{} ($+$ step-0 damping)} & \textbf{$+37.42$ ($37/100$)} & $13.83\%$ ($22/100$)$^\dagger$ & \textbf{.2097} & 8.34$^\circ$ & 21.42$^\circ$ & 0.49 & \textbf{1242.7 s} / 17.03 GB \\
\midrule
\multicolumn{8}{l}{\textbf{C. Paired Full-Scale 120-Session \texttt{WBench-Long} (1-Min and 3-Min, \texttt{seed=0})}} \\
1-Min \texttt{Official} ($120/120$, $53$ rev / $279$p) & $+19.82$ ($+23.70$) & $13.65\%$ ($16.49\%$) & .2369 & \textbf{6.47$^\circ$} & 13.56$^\circ$ & \textbf{0.45} & 444.3 s / \textbf{15.91 GB} \\
1-Min \texttt{StaticGain} $+$ un-damped \omt{} ($K6a$, $120/120$) & $+36.45$ ($+42.22$) & $21.08\%$ ($27.60\%$) & .1460 & 6.72$^\circ$ & \textbf{13.25$^\circ$} & \textbf{0.45} & \textbf{393.4 s} / 17.07 GB \\
1-Min VO $+$ Equal-Dose Unilateral ($K6a$, $120/120$) & $+40.09$ ($+41.85$) & $25.14\%$ ($29.03\%$) & .1453 & 7.13$^\circ$ & 14.56$^\circ$ & 0.47 & 396.5 s / 17.07 GB \\
1-Min zero-padded prototype ($120/120$) & $+44.17$ ($+45.19$) & $28.71\%$ ($31.90\%$) & .1382 & 6.48$^\circ$ & 13.29$^\circ$ & 0.48 & 421.1 s / 16.93 GB \\
\rowcolor{oursbg} \textbf{1-Min Un-damped \loopsync{} (Default, $120/120$)} & \textbf{$+50.85$ ($+52.22$)} & \textbf{$31.13\%$ ($34.05\%$)} & \textbf{.1346} & 6.72$^\circ$ & 14.40$^\circ$ & 0.46 & 426.3 s / 16.70 GB \\
1-Min \loopsync{} $+$ step-0 damping ($120/120$) & $+41.54$ ($+42.96$) & $28.94\%$ ($31.90\%$) & .1429 & 6.66$^\circ$ & 14.22$^\circ$ & \textbf{0.45} & 426.1 s / 16.77 GB \\
3-Min \texttt{Official} ($120/120$, $69$ rev / $568$p) & $+4.78$ ($+5.24$) & $2.59\%$ ($3.87\%$) & .3911 & \textbf{7.00$^\circ$} & 15.32$^\circ$ & \textbf{0.44} & 1469.7 s / \textbf{16.57 GB} \\
3-Min zero-padded prototype ($120/120$) & $+23.89$ (\textbf{$+29.64$}) & $13.90\%$ ($21.13\%$) & .2364 & 7.13$^\circ$ & 15.38$^\circ$ & 0.45 & 1273.2 s / 17.29 GB \\
\rowcolor{oursbg} \textbf{3-Min Un-damped \loopsync{} (Default, $120/120$)} & $+20.90$ ($+26.81$) & $12.58\%$ ($19.72\%$) & \textbf{.2189} & 7.21$^\circ$ & \textbf{14.67$^\circ$} & \textbf{0.44} & \textbf{1172.2 s} / 17.43 GB \\
3-Min \loopsync{} $+$ step-0 damping (opt., $120/120$) & \textbf{$+26.55$} ($+28.83$) & \textbf{$15.79\%$ ($21.48\%$)} & .2414 & 7.43$^\circ$ & 17.21$^\circ$ & 0.46 & 1246.6 s / 17.13 GB \\
\midrule
\multicolumn{8}{l}{\textbf{D. Three-Seed Paired Stability on 1-Min Dev (\texttt{seed=0, 1, 2}; $24/24$ sessions, $9$ rev / $48$ pairs per seed; $0\%$ Ctl FP)}} \\
\texttt{Official}: \texttt{s0} / \texttt{s1} / \texttt{s2} & $+17.8 / +22.2 / +11.1$ & $5.6 / 11.1 / 5.6\%$ & $.215 / .191 / .202$ & 6.33$^\circ$ & 11.61$^\circ$ & 0.48 & Idle $0.164^\circ$/s \\
\rowcolor{oursbg} \loopsync{} ($+$ step-0): \texttt{s0} / \texttt{s1} / \texttt{s2} & \textbf{$+51.6 / +61.7 / +46.6$} & \textbf{$31.5 / 27.8 / 18.5\%$} & \textbf{$.111 / .109 / .152$} & 6.36$^\circ$ & \textbf{10.44$^\circ$} & \textbf{0.42} & Idle $0.166^\circ$/s \\
\midrule
\multicolumn{8}{l}{\textbf{E. Paired 24-Session \texttt{dev\_L1\_24} Matched Stage-I, Equal-Dose Unilateral, and Pure-Ada Controls (\texttt{seed=0}, $n{=}19$ RTE, $n{=}23$ Speed)}} \\
\texttt{Official} FP8 (all-$24$ motion) & $+17.78$ ($9/48$) & $5.56\%$ ($3/48$) & .2151 & 6.55$^\circ$ & 11.37$^\circ$ & 0.49 & Idle $0.166^\circ$/s \\
Stage~I OFF $+$ Step-0 \omt{} ($24/24$) & $+30.69$ ($11/48$) & $20.37\%$ ($5/48$) & .1567 & 6.56$^\circ$ & 14.77$^\circ$ & 0.58 & Idle $0.172$; $\Delta p_R{=}0.00\,$pp ($p_T{:}.096$) \\
Static Gain $+$ Step-0 \omt{} ($24/24$) & $+49.21$ ($22/48$) & \textbf{$38.89\%$ ($16/48$)} & .1225 & 6.47$^\circ$ & 10.21$^\circ$ & 0.45 & Idle $0.181$; $\Delta p_R{=}0.00\,$pp ($p_T{:}.091$) \\
Equal-Dose Unilateral ($b_A{=}{+}0.652, b_T{=}0$) & $+38.10$ ($23/48$) & $22.22\%$ ($15/48$) & \textbf{.1090} & 6.35$^\circ$ & \textbf{8.18$^\circ$} & \textbf{0.43} & Idle $0.172$; $\Delta p_R{=}-4.52\,$pp ($p_T{:}.138$) \\
Unilateral Positive Boost ($b_A{=}{+}3, b_T{=}0$) & $+91.01$ ($41/48$) & $59.26\%$ ($27/48$) & .0537 & 7.67$^\circ$ & 22.04$^\circ$ & 0.48 & Idle $0.540$; $\Delta p_R{=}-26.04\,$pp ($p_T{:}.067$) \\
\rowcolor{oursbg} \textbf{Full \loopsync{} $+$ Step-0 ($24/24$, mixed GPU)} & \textbf{$+51.60$ ($24/48$)} & $31.48\%$ (\textbf{$18/48$}) & .1108 & \textbf{6.15$^\circ$} & 9.79$^\circ$ & 0.47 & Idle \textbf{$0.165$}; $\Delta p_R{=}0.00\,$pp \\
Pure-Ada Unpadded SDPA Baseline ($24/24$) & $+22.22$ ($11/48$) & $5.56\%$ ($3/48$) & .2018 & 6.51$^\circ$ & 12.51$^\circ$ & 0.53 & 397.7 s / \textbf{16.17 GB} \\
Pure-Ada \loopsync{} ($+$ step-0, $24/24$) & $+37.04$ ($19/48$) & $25.93\%$ ($18/48$) & .1135 & 6.45$^\circ$ & 9.13$^\circ$ & \textbf{0.43} & 368.3 s / 16.66 GB \\
\bottomrule
\multicolumn{8}{@{}p{0.99\textwidth}@{}}{\scriptsize $^\dagger$On \texttt{dev\_L2\_24}, all $-7$ lost \texttt{Closed} pairs vs.\ zero-padded occur in \texttt{L2\_shuttle\_rice\_terraces} ($12/19{\to}5/19$); the other $13/14$ revisit sessions tie ($17/81$). $^\ddagger$Panel~A right col.\ = (Rev / Cls / Close) out of $48$; Panels~B--C use mixed Ada/4090 cluster shards (\texttt{Gen} \& VRAM); Panel~D reports per-seed macro recall and 3-seed means. Panel~E right col.\ = all-$24$ Idle drift ($^\circ$/s) $+$ $24/24$ attention-mass telemetry (non-null denominators: $n{=}19/24$ RTE, $n{=}23/24$ Speed; $0/9$ Ctl FP for all arms): \texttt{stage1\_off} $p_A{:}.0902{\to}.1824$, $p_T{:}.1881{\to}.0959$, $p_R{:}.7217{\to}.7217$; \texttt{static\_gain+step0} $p_A{:}.0939{\to}.1856$, $p_T{:}.1829{\to}.0912$, $p_R{:}.7232{\to}.7232$; \texttt{eqdose\_pos} $p_A{:}.0881{\to}.1743$ ($0.0000$ target err), $p_T{:}.1785{\to}.1376$, $p_R{:}.7334{\to}.6882$ ($\Delta p_R {=} -4.52{\pm}0.53\,$pp, min $-5.54$, max $-3.43\,$pp); unilateral $+3$ boost $p_A{:}.0813{\to}.4255$, $p_T{:}.1507{\to}.0669$, $p_R{:}.7680{\to}.5076$ ($\Delta p_R {=} -26.04{\pm}1.09\,$pp, min $-27.91$, max $-23.78\,$pp). Pure-Ada \texttt{seed=0} matches exact Closed pair count ($18/48$) against mixed-GPU Panels~A/D/E while Ada-vs.-4090 FP8/cuBLAS nondeterminism shifts $5$ borderline DreamSim revisit pairs ($+37.04$ vs.\ $+51.60$).}
\end{tabular}}
\end{table*}

\paragraph{Closed-Loop 5B \texttt{Matrix-Game-3.0} FP8 on \texttt{WorldMemBench Static} ($51{\times}3 = 153$ Pairs).}
Table~\ref{tab:app_p1_mg3_wmb} reports our paired closed-loop FP8 evaluation of \loopsync{} (\texttt{no\_rope\_padfix\_step0fov}, using Lie-group relative rotations $R_{\mathrm{rel}} = R_t^\top R_{t+1}$ that eliminate the Euler pitch-zenith gimbal flip present in the earlier open-loop \texttt{lrud} run of Table~\ref{tab:app_mg3_suites}, with yaw VO cleanly gated off during pitch-only chunks) against matched \texttt{official\_fa2\_padfix} across $51$ scenes $\times$ $3$ conditions $= 153$ pairs ($306$ videos, $501\,$f, \texttt{seed=0}).
Both scene-clustered ($n{=}51$) and pooled ($n{=}153$) tests confirm strong revisit DINOv2 ($+.2867, 49/51, p{<}10^{-8}$), LPIPS ($-.0680, 45/51, p{=}10^{-8}$), and PSNR ($+1.03\,$dB, $39/51, p{=}4.6{\times}10^{-4}$) gains across all three trajectories, while transparently recording neutral SSIM ($p{=}.415$) and increased clip-boundary LPIPS ($+.0223$) and max boundary MAD ($+3.56$).

\begin{table*}[t]
\centering
\caption{\textbf{Closed-Loop 5B \texttt{Matrix-Game-3.0} (Native FP8, \loopsync{} $+$ Step-0 Damping) on \texttt{WorldMemBench Static} ($51$ Scenes $\times$ $3$ Conditions $= 153$ Pairs, $306$ Videos, $501\,$f, \texttt{seed=0}).}
Evaluated at exact commanded return frames with zero best-match search (\texttt{lrlr}: $[250,500]$; \texttt{lrlrlr}: $[166,333,500]$; \texttt{lrud}: $[250,500]$). \texttt{Gen} speedup matches the BF16 FA-2 vs.\ FP32 \texttt{autocast} difference documented in Appendix~\ref{app:mg3_gates}.}
\label{tab:app_p1_mg3_wmb}
\setlength{\tabcolsep}{2.4pt}
\renewcommand{\arraystretch}{0.86}
\scriptsize
\resizebox{\textwidth}{!}{%
\begin{tabular}{lcccccccc}
\toprule
\textbf{Condition / Split (Official $\to$ \loopsync{} $+$ Step-0)} & \textbf{Rev.\ DINO$\uparrow$} & \textbf{Final DINO$\uparrow$} & \textbf{Rev.\ LPIPS$\downarrow$} & \textbf{Rev.\ PSNR$\uparrow$} & \textbf{SSIM$\uparrow$} & \textbf{Bnd LPIPS$\downarrow$} & \textbf{Bnd MAD$\downarrow$} & \textbf{Gen (s)$\downarrow$} \\
\midrule
\texttt{lrlr\_sym\_0p75dpf} ($n{=}51$) & $.4502{\to}\mathbf{.7768}$ ($48/51$) & $.4043{\to}\mathbf{.7708}$ & $.6601{\to}\mathbf{.5667}$ & $11.80{\to}\mathbf{13.17}$ & $.4677{\to}.4677$ & $\mathbf{.2043}{\to}.2351$ & $\mathbf{20.49}{\to}25.29$ & $260.7{\to}\mathbf{204.9}$ \\
\texttt{lrlrlr\_sym\_1dpf} ($n{=}51$) & $.4987{\to}\mathbf{.7646}$ ($47/51$) & $.4279{\to}\mathbf{.7308}$ & $.6584{\to}\mathbf{.5929}$ & $11.90{\to}\mathbf{12.92}$ & $.4602{\to}.4650$ & $\mathbf{.2674}{\to}.2852$ & $\mathbf{24.96}{\to}28.03$ & $259.0{\to}\mathbf{205.0}$ \\
\texttt{lrud\_sym\_0p75dpf} ($n{=}51$) & $.4758{\to}\mathbf{.7434}$ ($49/51$) & $.4462{\to}\mathbf{.6973}$ & $.6754{\to}\mathbf{.6302}$ & $10.88{\to}\mathbf{11.59}$ & $.4470{\to}.4545$ & $\mathbf{.1642}{\to}.1826$ & $\mathbf{21.01}{\to}23.83$ & $243.8{\to}\mathbf{215.8}$ \\
\midrule
\rowcolor{oursbg} \textbf{Scene-Clustered ($n{=}51$)} & $.4749{\to}\mathbf{.7616}$ ($49/51$) & $.4261{\to}\mathbf{.7330}$ & $.6647{\to}\mathbf{.5966}$ & $11.53{\to}\mathbf{12.56}$ & $.4583{\to}.4624$ & $\mathbf{.2119}{\to}.2343$ & $\mathbf{22.15}{\to}25.72$ & $254.5{\to}\mathbf{208.6}$ \\
\rowcolor{oursbg} \textbf{Pooled ($n{=}153$ pairs)} & \textbf{$+.2867$ ($144/153$)} & \textbf{$+.3069$ ($142/153$)} & \textbf{$-.0680$ ($132/153$)} & \textbf{$+1.03$ ($112/153$)} & $+.0041$ (n.s.) & $+.0223$ ($24/153$) & $+3.56$ ($38/153$) & $-45.9\,$s ($143/153$) \\
\bottomrule
\end{tabular}}
\par\vspace{2pt}
\parbox{\textwidth}{\scriptsize Two-sided paired Wilcoxon on independent scene means ($n{=}51$, normal approx.): Rev.\ DINO $p{<}10^{-8}$, Final DINO $p{<}10^{-8}$, Rev.\ LPIPS $p{=}1.0{\times}10^{-8}$ ($45/51$), Rev.\ PSNR $p{=}4.6{\times}10^{-4}$ ($39/51$), SSIM $p{=}.415$ ($30/51$, n.s.), Bnd LPIPS $p{=}1.3{\times}10^{-8}$ ($5/51$), Bnd MAD $p{=}1.3{\times}10^{-7}$ ($8/51$), Gen $p{<}10^{-8}$ ($51/51$).}
\end{table*}

\subsection{Head-to-Head External-Observer Control: Stage~I Latent VO vs.\ \texttt{Re-Aim} (\texttt{DA3-Giant})}
\label{app:c2_reaim}

To compare zero-external-model Stage~I ZNCC VO directly against external-observer trajectory feedback, Table~\ref{tab:app_c2_reaim} evaluates strictly paired three-arm runs (\texttt{Native}, \texttt{Stage1\_LatentVO}, and exact \texttt{Re-Aim} \citealp{karaomer2026reaim} Algorithm~1, Eqs.~(1)--(5), Eq.~(S1), and validity check) on both 14B \texttt{LingBot-World-Fast} suites: \texttt{WorldKV} ($n{=}12$, $213\,$f, $464\text{p}$) and 3D-parallax \texttt{ORBIA} ($n{=}8$, $357\,$f).
All three arms share identical official KV retrieval with Stage~II attention steering disabled and identical outbound prefixes.
\textbf{Honest estimator and causality disclosures:} First, whereas \texttt{Re-Aim} operates strictly causally on open trajectories, 14B Stage~I VO (Eq.~\ref{eq:vo_gain_law}) uses the known remaining nominal return angle $\Delta\theta_{\mathrm{rem}}(c)$ along scripted loops (our causal \texttt{Matrix-Game-3.0} Stage~I controller in Eq.~\ref{eq:causal_vo_law} uses zero lookahead). Second, the \texttt{Re-Aim} paper uses metric-nested \texttt{DA3NESTED-GIANT-LARGE-1.1}, which is not cached in our offline environment; we execute the exact \texttt{Re-Aim} equations with cached \texttt{depth-anything/DA3-GIANT-1.1} ($1.356\,$B parameters, $2.53\,$GB BF16 weights, $+10.30\,$GB peak inference VRAM delta; because \texttt{Re-Aim} Eq.~(3) normalizes first-frame depth to unit median and rescales translations via $\sigma_t{=}\mathrm{median}(d_0/\tilde{d}_0)$, \texttt{DA3-GIANT-1.1} implements the exact equations mathematically with $0$ validity failures across all $20$ rollouts, though relative vs.\ metric depth sensitivity could contribute to translation-scale spikes under close 3D parallax on \texttt{ORBIA}).
On \texttt{WorldKV}, Stage~I VO significantly beats \texttt{Re-Aim} in closure error ($-41.8\,$px, $9/12, p{=}.0093$), peak flow residual ($-7.46, 10/12, p{=}.0024$), luminance jump ($-4.44, 11/12, p{=}.00098$), wall time ($-479.4\,$s, $12/12, p{=}.00049$), and co-resident VRAM ($-10.30\,$GB, $12/12, p{=}.00049$; $-2.13\,$GB offloaded), while \texttt{Re-Aim} achieves lower revisit LPIPS vs.\ $f_{24}$ ($.5631$ vs.\ $.6267, p{=}.0425$; DINO/PSNR/SIFT n.s.\ $p{\ge}.38$).
On \texttt{ORBIA}, \texttt{Re-Aim} suffers severe chunk-to-chunk correction spikes ($4.2\times$ higher peak flow residual, $8/8, p{=}.0078$; halved return SIFT, $7/8, p{=}.0156$) at $2.72\times$ Native wall time ($2.69\times$ VO; $+1{,}270.3\,$s DA3$+$VAE overhead: $466.3\,$s DA3 $+$ $803.8\,$s RGB VAE decode; $+1{,}296.2\,$s E2E vs.\ VO).

\begin{table*}[t]
\centering
\caption{\textbf{Head-to-Head Control C2: Zero-External-Model Stage~I Latent VO vs.\ External-\texttt{DA3-Giant} \texttt{Re-Aim} (14B \texttt{LingBot-World-Fast}, \texttt{seed=42}).}
All arms share identical official KV retrieval (Stage~II OFF) and shared outbound prefixes. \texttt{VRAM} lists observed peak with CPU offload / estimated co-resident peak (generator $+$ $10.30\,$GB \texttt{DA3-GIANT-1.1} delta).}
\label{tab:app_c2_reaim}
\setlength{\tabcolsep}{2.4pt}
\renewcommand{\arraystretch}{0.86}
\scriptsize
\resizebox{\textwidth}{!}{%
\begin{tabular}{lcccccccc}
\toprule
\multicolumn{9}{l}{\textbf{A. 14B \texttt{WorldKV} Closed-Loop ($n{=}12$, $213\,$f, $464\text{p}$)}} \\
\textbf{Arm} & \textbf{Err (px)$\downarrow$} & \textbf{DINO$\uparrow$} & \textbf{LPIPS$\downarrow$} & \textbf{PSNR$\uparrow$ / SIFT$\uparrow$} & \textbf{Peak Flow$\downarrow$} & \textbf{Entry LP$\downarrow$} & \textbf{E2E Wall (Overhead)} & \textbf{Peak VRAM (Offl./Cores.)} \\
\midrule
\texttt{Native} & 418.0 & .6289 & .6837 & 9.47 / 6.0 & 25.23 & .2638 & 486.1 s ($0.0\,$s) & \textbf{38.62 / 38.61 GB} \\
\texttt{Re-Aim} (\texttt{DA3-Giant}) & 68.7 & .7911 & \textbf{.5631} & \textbf{11.91} / 23.5 & 26.59 & .2296 & 958.9 s ($+499.2\,$s$^*$) & 40.76 / 48.91 GB \\
\rowcolor{oursbg} \textbf{\texttt{Stage1\_LatentVO} (Ours)} & \textbf{26.9} & \textbf{.8156} & .6267 & 11.16 / \textbf{30.1} & \textbf{19.13} & \textbf{.2124} & \textbf{479.5 s} ($2.66\,$s VO) & 38.63 / \textbf{38.61 GB} \\
\midrule
\multicolumn{9}{l}{\textbf{B. 14B \texttt{ORBIA} 3D-Parallax Yaw-Return ($n{=}8$, $357\,$f)$^\ddagger$}} \\
\textbf{Arm} & \textbf{\texttt{q0} DINO$\uparrow$} & \textbf{\texttt{qc} DINO$\uparrow$} & \textbf{\texttt{qc} SIFT$\uparrow$} & \textbf{Peak Flow$\downarrow$} & \textbf{Max Y-MAD$\downarrow$} & \textbf{Stop LP$\downarrow$} & \textbf{E2E Wall (Overhead)} & \textbf{Peak VRAM (Offl./Cores.)} \\
\midrule
\texttt{Native} & .5084 & .5949 & 16.55 & 9.78 & 23.92 & .1513 & \textbf{757.5 s} ($0.0\,$s) & \textbf{38.82 / 38.80 GB} \\
\texttt{Re-Aim} (\texttt{DA3-Giant}) & \textbf{.5161} & .5927 & 8.43 & 39.75 & 46.99 & .2249 & 2063.5 s ($+1270.3\,$s$^\dagger$) & 40.96 / 49.11 GB \\
\rowcolor{oursbg} \textbf{\texttt{Stage1\_LatentVO} (Ours)} & .4570 & \textbf{.6180} & \textbf{16.60} & \textbf{9.50} & \textbf{23.21} & \textbf{.1451} & 767.3 s ($3.93\,$s VO) & \textbf{38.82 / 38.80 GB} \\
\bottomrule
\end{tabular}}
\par\vspace{2pt}
\parbox{\textwidth}{\scriptsize $^*$WorldKV \texttt{Re-Aim} overhead $= 231.0\,$s DA3 $+$ $268.2\,$s VAE decode. $^\dagger$ORBIA \texttt{Re-Aim} overhead $= 466.3\,$s DA3 $+$ $803.8\,$s VAE decode ($2.72\times$ Native, $2.69\times$ VO). $^\ddagger$In this paired shared-prefix C2 harness, \texttt{Stage1\_LatentVO} re-generated $5/8$ ORBIA cases (\texttt{0005/0026/0186/0321/0439}) relative to earlier Appendix Table~\ref{tab:app_car_orbia}c (\texttt{q0 DINO} $.535{\to}.457$, \texttt{maxFlRes} $8.95{\to}9.50$), while \texttt{Native} matches on $8/8$. Paired Wilcoxon (\texttt{Stage1\_LatentVO} vs.\ \texttt{Re-Aim}): WorldKV Err $p{=}.0093$ ($9/12$), Flow $p{=}.0024$ ($10/12$), MaxY $p{=}.00098$ ($11/12$), E2E/VRAM $p{=}.00049$ ($12/12$), LPIPS $p{=}.0425$ (\texttt{Re-Aim} wins $8/12$), DINO/PSNR/SIFT/Entry LP n.s.\ ($p{\ge}.38$); ORBIA \texttt{qc\_sift} $p{=}.0156$ ($7/8$, $0$ losses), Flow/MaxY/E2E/VRAM $p{=}.0078$ ($8/8$), \texttt{q0}/\texttt{qc} DINO n.s.\ ($p{\ge}.46$).}
\end{table*}

\FloatBarrier
\subsection{Five-Minute \texttt{WorldCrafter-Fast} Attribution (\texttt{no-\omt{}}), 1-Min \texttt{Lyra-2}/\texttt{WC} Boundaries, Dynamic-Edit Safety, Perceptual/Seam Audits, and Negative Boundaries}
\label{app:wc_l3_prelim}

Table~\ref{tab:wc_l3} reports the completed $24/24$ paired five-arm evaluation on 5-minute \texttt{dev\_L3\_24} ($18$ revisit / $6$ exploration, $271$ pairs) after fixing the DiT patched grid width ($W_{\mathrm{patch}}{=}40$ with dynamic \texttt{vfov\_deg})---now explicitly including the distortion-gated \texttt{no-\omt{}} ablation (\texttt{5min\_\allowbreak dynamic\_\allowbreak safe\_\allowbreak no\_\allowbreak omt})---together with the static-world \texttt{earliest-first} reference, the completed paired two-arm \texttt{full\_L3\_120} evaluation ($120/120$, $84$ revisit / $1{,}227$ pairs: \texttt{5min\_\allowbreak hybrid\_\allowbreak raw\_\allowbreak newest} vs.\ \texttt{5min\_\allowbreak distortion\_\allowbreak gated}, code identifier \texttt{5min\_\allowbreak dynamic\_\allowbreak safe\_\allowbreak loopsync}, including the $96$-session blind \texttt{unseen\_96} subset), and the earlier $2$-session $5$-arm diagnostic slice (Table~\ref{tab:app_wc_prelim}).
Unlike $1$-minute \texttt{dev\_L1\_revisit} (summarized alongside 1-minute \texttt{Lyra-2} in Table~\ref{tab:app_1min_lyra_wc}), at $5\,$minutes strictly newest-first \texttt{5min\_loopsync} ($+$ \omt{}) improves over \texttt{5min\_official\_fp8} on every primary metric (DreamSim $p{=}.0104$; macro \texttt{RevExc}/\texttt{Closed} $+13.15$ / $+10.56\,$pp, both $p{=}.156$ n.s.), while \texttt{5min\_\allowbreak hybrid\_\allowbreak raw\_\allowbreak newest} (raw override, attn off) reaches $+61.94$ ($p{=}.0371$) / $29.85\%$ ($p{=}.164$ n.s.).
Separating distortion-gated raw routing from \omt{} via \texttt{5min\_\allowbreak dynamic\_\allowbreak safe\_\allowbreak no\_\allowbreak omt} shows both mechanisms contribute substantially (exact two-sided Wilcoxon throughout \texttt{dev\_L3\_24}): raw routing alone lifts \texttt{RevExc} to $+79.32$ ($12/0/6, p{=}4.9{\times}10^{-4}$ vs.\ \texttt{Official}), \texttt{Closed} to $46.68\%$ ($182/271$ pairs, $10/0/8, p{=}.0020$), and DreamSim to $.0813$ ($18/0, p{=}7.6{\times}10^{-6}$) at low motion error (RRE $3.79^\circ$, RTE $11.84^\circ$); adding \omt{} (\texttt{5min\_\allowbreak distortion\_\allowbreak gated}) contributes a further $+13.97$ \texttt{RevExc} ($6/1/11, p{=}.109$ n.s.\ on $n{=}18$, $+53$ revisit pairs), $+15.41\,$pp \texttt{Closed} ($62.09\%, 227/271{=}83.76\%$ pairs, $6/2/10, p{=}.195$ n.s.), and cuts DreamSim by $-.0331$ to $.0482$ ($17/18$ wins, $p{=}1.5{\times}10^{-5}$), trading $+2.63^\circ$ RTE ($11.84^\circ{\to}14.47^\circ, p{=}.023, n{=}23$; RRE/Speed/Idle n.s.\ $p{\ge}.34$).
Telemetry across all $17{,}420$ triggered slots on the $84$ \texttt{full\_L3\_120} revisit scenes confirms why multi-visit anchor selection rescues lossy 3D re-encoding without blind early-locking: $62.3\%$ ($10{,}856$) are single-visit matches; among the $6{,}564$ multi-visit slots, the zero-threshold distortion-floor test $\|z_{\mathrm{new}}{-}z_{\mathrm{old}}\|_2 \le \|z_{\mathrm{rep}}{-}z_{\mathrm{new}}\|_2$ promotes an un-degraded earlier anchor on $62.4\%$ ($4{,}098$) and retains the newest visit on $37.6\%$ ($2{,}466$). Splitting the $84$ revisit sessions confirms that gains concentrate on the $62$ multi-visit sessions with promotion (\texttt{Closed} $34.09\%{\to}65.58\%$, \texttt{RevExc} $+59.93{\to}{+}90.47$, RRE $4.94^\circ{\to}3.57^\circ$), whereas the $22$ zero-promotion sessions stay near parity (\texttt{Closed} $37.20\%{\to}35.23\%$, DS $.0714{\to}.0652$); pure \texttt{roam} ($20$ scenes) triggers on only $27/2{,}920$ chunks ($0.92\%$) with $0/81$ valid control sessions ($0$ control false positives across all $84$ revisit sessions).

\begin{table*}[t]
\centering
\caption{\textbf{One-Minute Architectural Boundary Tables Referenced by Table~\ref{tab:boundaries_all}: 14B \texttt{Lyra-2} (\texttt{dev\_L1\_24}, $24/24$) and 14B \texttt{WorldCrafter-Fast} (\texttt{dev\_L1\_revisit}, $9/9$, $48$ Pairs; Native Ada FP8, \texttt{seed=0}).}}
\label{tab:app_1min_lyra_wc}
\setlength{\tabcolsep}{2.6pt}
\renewcommand{\arraystretch}{0.88}
\scriptsize
\resizebox{\textwidth}{!}{%
\begin{tabular}{lccccccc}
\toprule
\textbf{Backbone / 1-Min Arm (FP8)} & \textbf{RevExc} & \textbf{Revisit\% (Pairs)} & \textbf{Closed\% (Pairs)} & \textbf{DreamSim$\downarrow$} & \textbf{RRE ($^\circ$)$\downarrow$} & \textbf{RTE ($^\circ$)$\downarrow$} & \textbf{Idle ($^\circ$/s)$\downarrow$} \\
\midrule
\multicolumn{8}{l}{\textbf{A. 14B \texttt{Lyra-2} Warped FramePack (\texttt{dev\_L1\_24}, $24/24$: $9$ rev / $48$p, $15$ expl; Ctl FP $8/5/8$ out of $48$)}} \\[1.5pt]
\texttt{lyra2\_fp8\_official} (FP8 $+$ Zero-OOM) & $+36.42$ & $53.70\%$ ($26/48$) & $20.37\%$ ($15/48$) & .1990 & \textbf{4.30} & \textbf{12.72} & \textbf{0.115} \\
\texttt{lyra2\_fp8\_loopsync\_v3} (HF-RoPE, ungated) & \textbf{$+47.80$} & $53.97\%$ ($27/48$) & \textbf{$22.22\%$ ($15/48$)} & \textbf{.1502} & 5.57 & 15.35 & 0.358 \\
\rowcolor{oursbg} \textbf{\texttt{lyra2\_fp8\_loopsync\_v4} (Native $+$ pose-gated)} & $+41.98$ & \textbf{$59.26\%$ ($29/48$)} & $20.37\%$ ($15/48$) & .1907 & 4.35 & 12.76 & 0.116 \\
\midrule
\multicolumn{8}{l}{\textbf{B. 14B \texttt{WorldCrafter-Fast} 1-Min Implicit 3D \texttt{RepEnc} (\texttt{dev\_L1\_revisit}, $9/9$, $48$ pairs; $0/48$ Ctl FP except \texttt{no3d} $3/48$)}} \\[1.5pt]
\texttt{1min\_official\_fp8} (3D \texttt{RepEnc}, \omt{} off) & \textbf{$+88.89$} & \textbf{$88.89\%$ ($45/48$)} & \textbf{$73.02\%$ ($37/48$)} & .0760 & 4.47 & \textbf{8.09} & \textbf{0.147} \\
\texttt{1min\_3d\_loopsync} (3D \texttt{RepEnc} $+$ \omt{}) & $+87.30$ & $87.30\%$ ($44/48$) & $66.67\%$ ($33/48$) & .0698 & \textbf{3.42} & 11.70 & 0.149 \\
\texttt{1min\_no3d\_loopsync} (\texttt{RepEnc} off, raw $+$ \omt{}) & $+83.33$ & $88.89\%$ ($43/48$) & $66.67\%$ ($37/48$) & \textbf{.0292} & 6.91 & 18.43 & 0.362 \\
\bottomrule
\end{tabular}}
\par\vspace{2pt}
\parbox{\textwidth}{\scriptsize On \texttt{Lyra-2}, \texttt{v4} removes all \texttt{v3} motion/seam regressions (Table~\ref{tab:app_iqa_seam}A) and lowers revisit DreamSim ($7/2, p{=}.0391$) while strict Closed stays flat ($20.37\%$). On 1-min \texttt{WorldCrafter-Fast}, \omt{} hurts strict Closed ($73.02{\to}66.67\%$), demarcating the 1-min \texttt{RepEnc} saturation regime before 5-min multi-visit re-encoding degradation appears.}
\end{table*}

\paragraph{Dynamic-Edit Non-Rewinding Test on \texttt{WorldMemBench Dynamic} ($60{\times}3$, $501\,$f).}
Table~\ref{tab:app_p0_wc_dyn} evaluates 14B \texttt{WorldCrafter-Fast} FP8 across all $60$ \texttt{WorldMemBench Dynamic} cases under the official \texttt{lr\_hold\_sym\_0p5dpf} trajectory ($125$-frame hold where dynamic edits occur from initial frame $f_0$ to departure $f_{124}$, followed by yaw away and return).
Whereas \texttt{blind\_earliest} retrieves $j{=}0$ and rewinds $26/60$ scenes (DINO) / $24/60$ (LPIPS) back toward pre-edit initial frames (collapsing departure-over-init LPIPS advantage to $+.0112$), \texttt{dynamic\_safe\_loopsync}'s within-visit newest-first tie-breaking selects the pre-departure edited latent ($j{=}30$), yielding $0/60$ reset-to-init on both metrics, $+7.27\,$dB PSNR vs.\ departure ($60/60$), and parity wall time ($437.7$ vs.\ $436.9\,$s, $p{=}.60$) at a minor $+.0026$ boundary LPIPS cost.
\textbf{Transparent protocol boundary and two-visit localized-edit follow-up ($K5$):} Because \texttt{lr\_hold\_sym\_0p5dpf} contains one departure visit ($1{,}020/1{,}020$ single-visit hits, $0$ multi-visit clusters), Table~\ref{tab:app_p0_wc_dyn} verifies within-visit newest-first tie-breaking via visual proxies; official Qwen3.8-27B VLM checklists remain open. To directly test cross-visit promotion under localized dynamic edits, Table~\ref{tab:app_k5_multivisit} evaluates $24$ two-visit localized-edit cases $\times 4$ matched arms $= 96$ videos ($561\,$f, $216$ eligible multi-visit slots at fixed \omt{}): whole-frame $L_2$ gating (deployed in our 5-minute \texttt{WBench-Long} study) mis-promotes $77/216$ slots ($35.6\%$, $9/24$ DINO edited-region resets), whereas a separate zero-threshold $4{\times}4$ patch-max floor cuts false promotions by $44.2\%$ ($43/216, 19.9\%$) and resets to $5/24$ (Edit Adv DINO $+.0572, p{=}.0258$ vs.\ global; $24/24, p{=}1.19{\times}10^{-7}$ vs.\ \texttt{blind\_earliest}), leaving a $5/24$ residual boundary relative to strict newest-first ($0/24, p{=}.0069$).

\begin{table*}[t]
\centering
\caption{\textbf{Dynamic-Edit Non-Rewinding Audit on 14B \texttt{WorldCrafter-Fast} FP8 (\texttt{WorldMemBench Dynamic}, $60{\times}3$, $501\,$f, \texttt{lr\_hold\_sym\_0p5dpf}, \texttt{seed=0}).}
Evaluated via paired visual-proxy metrics against pre-departure edited frames (\texttt{dep}) and pre-edit initial frames (\texttt{init}); \texttt{dep\_adv} measures how much closer the return frame is to \texttt{dep} than \texttt{init} ($\uparrow$).}
\label{tab:app_p0_wc_dyn}
\setlength{\tabcolsep}{2.4pt}
\renewcommand{\arraystretch}{0.86}
\scriptsize
\resizebox{\textwidth}{!}{%
\begin{tabular}{lcccccccc}
\toprule
\textbf{Arm ($n{=}60$ cases, $501\,$f)} & \textbf{DINO vs.\ dep$\uparrow$} & \textbf{LPIPS vs.\ dep$\downarrow$} & \textbf{PSNR vs.\ dep$\uparrow$} & \textbf{Dep.\ Adv.\ LPIPS$\uparrow$} & \textbf{Reset DINO$\downarrow$} & \textbf{Reset LPIPS$\downarrow$} & \textbf{Bnd LPIPS$\downarrow$} & \textbf{Gen (s)$\downarrow$} \\
\midrule
\texttt{official} (3D RepEnc, newest) & .9307 & .2317 & 18.77 & $+.1220$ & 5 / 60 & 0 / 60 & \textbf{.1019} & \textbf{436.9} \\
\texttt{blind\_earliest} (earliest override) & .9699 & .1643 & 21.04 & $+.0112$ & 26 / 60 & 24 / 60 & .1039 & 487.8 \\
\rowcolor{oursbg} \textbf{\texttt{dynamic\_safe\_loopsync} (Ours)} & \textbf{.9862} & \textbf{.0741} & \textbf{26.05} & \textbf{$+.1953$} & \textbf{0 / 60} & \textbf{0 / 60} & .1045 & 437.7 \\
\bottomrule
\end{tabular}}
\par\vspace{2pt}
\parbox{\textwidth}{\scriptsize Paired Wilcoxon (\texttt{dynamic\_safe\_loopsync}): vs.\ \texttt{official}, $60/60$ wins on DINO/LPIPS/PSNR vs.\ dep and Dep.\ Adv.\ LPIPS (all $p{<}10^{-8}$), Gen n.s.\ ($p{=}.60$), Bnd LPIPS $+.0026$ ($5/60, p{<}10^{-8}$); vs.\ \texttt{blind\_earliest}, $56/60$ DINO, $59/60$ LPIPS, $60/60$ Dep.\ Adv.\ LPIPS ($p{<}10^{-8}$), Bnd LPIPS n.s.\ ($p{=}.32$). Telemetry: $1{,}020/1{,}020$ single-visit hits ($5.0$ chunks, $17.0$ slots/case), $0$ cross-visit clusters.}
\end{table*}

\begin{table*}[t]
\centering
\caption{\textbf{Two-Visit Localized Dynamic Edit Benchmark ($K5$) on 14B \texttt{WorldCrafter-Fast} ($24$ Cases $\times 4$ Matched Arms $= 96$ Videos, $561\,$f, $216$ Eligible Multi-Visit Slots at Fixed \omt{}, \texttt{seed=0}).}}
\label{tab:app_k5_multivisit}
\setlength{\tabcolsep}{2.4pt}
\renewcommand{\arraystretch}{0.86}
\scriptsize
\resizebox{\textwidth}{!}{%
\begin{tabular}{lcccccc}
\toprule
\textbf{Two-Visit Localized Edit Arm ($n{=}24$, fixed \omt{})} & \textbf{Promoted / 216} & \textbf{Full Reset (D/L/P)} & \textbf{Edit Reset (D/L/P)} & \textbf{Edit Adv (D / L / PSNR)$\uparrow$} & \textbf{Bg V2 PSNR$\uparrow$} & \textbf{V3 Seam LP$\downarrow$} \\
\midrule
\texttt{raw\_newest\_omt} (newest-first ref) & $0/216$ ($0.0\%$) & $0 / 0 / 0$ & $0 / 0 / 0$ & $+.1868 / +.3145 / +9.71$ & 28.78 & \textbf{.0458} \\
\texttt{distortion\_gated\_global\_omt} (whole-frame $L_2$) & $77/216$ ($35.6\%$) & $3 / 5 / 4$ & $9 / 8 / 6$ & $+.0722 / +.1169 / +2.78$ & 25.89 & .0520 \\
\rowcolor{oursbg} \textbf{\texttt{distortion\_gated\_patch\_omt} ($4{\times}4$ patch-max)} & \textbf{$43/216$ ($19.9\%$)} & \textbf{$2 / 3 / 3$} & \textbf{$5 / 5 / 5$} & \textbf{$+.1294 / +.2090 / +6.10$} & \textbf{27.31} & .0501 \\
\texttt{blind\_earliest\_omt} (counterfactual earliest) & $216/216$ ($100\%$) & $24 / 23 / 24$ & $24 / 24 / 24$ & $-.1922 / -.3112 / -10.30$ & 21.21 & .0522 \\
\bottomrule
\end{tabular}}
\par\vspace{2pt}
\parbox{\textwidth}{\scriptsize Paired two-sided Wilcoxon ($n{=}24$): \texttt{patch} vs.\ \texttt{global} improves Edit Adv DINO ($+.0572, 11/3/10, p{=}.0258$), Edit Adv LPIPS ($+.0921, p{=}.0258$), Edit Adv PSNR ($+3.32\,$dB, $12/2/10, p{=}.0132$), and Bg V2 PSNR ($+1.42\,$dB, $p{=}.0110$; V3 Seam LP $-.0019, p{=}.0736$). \texttt{patch} beats \texttt{blind\_earliest} on $24/24$ cases ($p{=}1.19{\times}10^{-7}$). Residual boundary: \texttt{patch} trails \texttt{raw\_newest} on edited cases (Edit Adv DINO $-.0574, 1/9/14, p{=}.0069$; $5/24$ vs.\ $0/24$ resets).}
\end{table*}

\begin{figure*}[t]
  \centering
  \includegraphics[width=\textwidth]{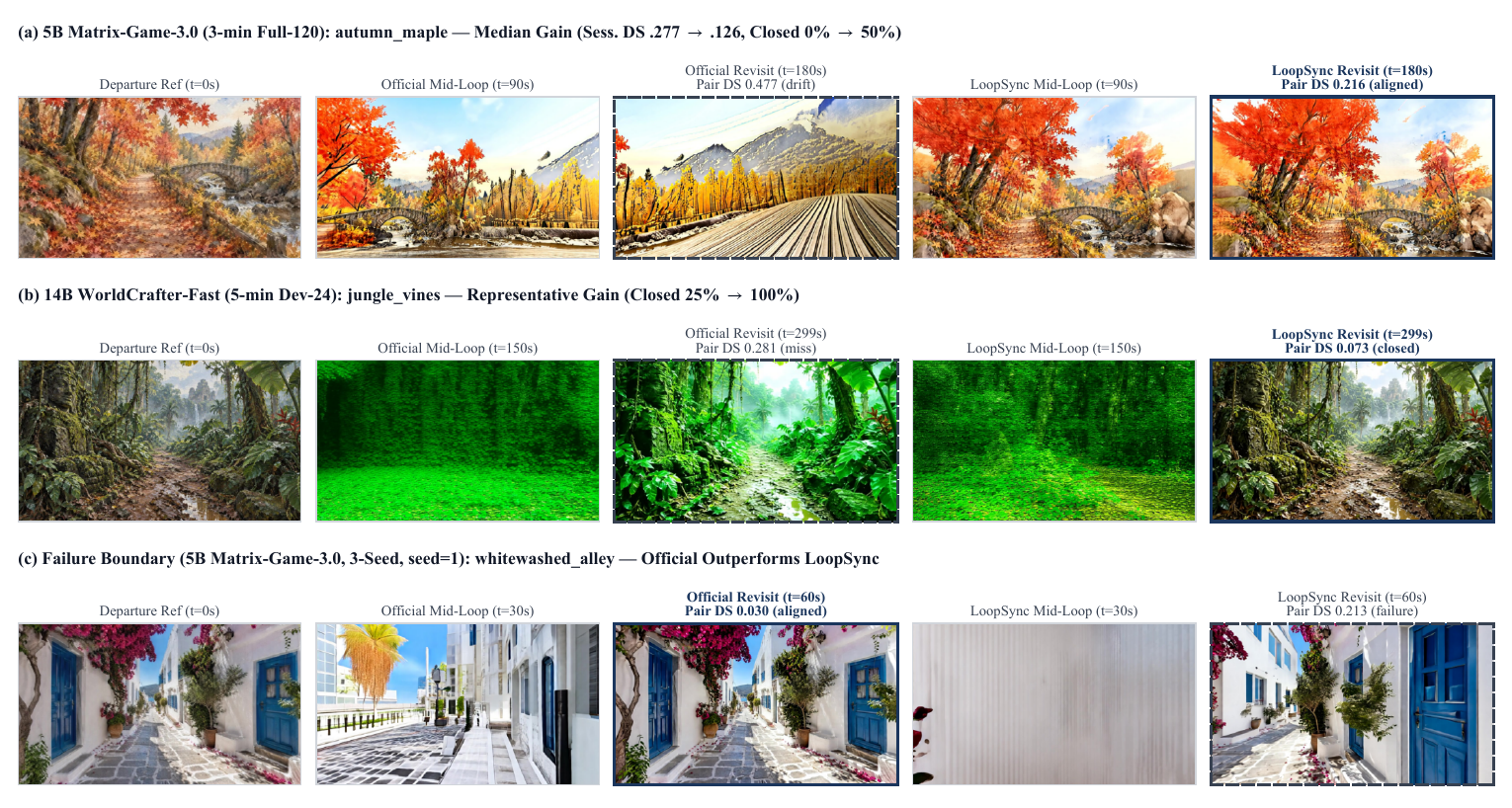}
  \caption{\textbf{Representative \texttt{WBench-Long} Native-FP8 Qualitative Filmstrips (Median Gains and Honest Failure Boundary).}
  \textbf{(a)}~5B \texttt{Matrix-Game-3.0} 3-minute full-120 (\texttt{L2\_excursion\_autumn\_maple}, matching the dataset mean $\Delta\text{DS}{=}-0.150$): \texttt{Official} drifts off the departure path by $t{=}180\,$s (pair DS $.477$, $0\%$ closed), whereas \loopsync{} ($+$ step-0 damping) recovers the maple trail (pair DS $.216$, $50\%$ session closure).
  \textbf{(b)}~14B \texttt{WorldCrafter-Fast} 5-minute \texttt{dev\_L3\_24} ($W_{\mathrm{patch}}{=}40$, \texttt{L3\_excursion\_jungle\_vines}): \texttt{Official} misses the departure canopy at $t{=}299\,$s (pair DS $.281$, $25\%$ closed), whereas \texttt{5min\_distortion\_gated} preserves the scene cleanly (pair DS $.073$, $100\%$ closed).
  \textbf{(c)}~Honest failure counterexample (\texttt{MG-3.0} 3-seed \texttt{dev\_L1\_24}, \texttt{seed=1}, \texttt{L1\_retrace\_whitewashed\_alley}): \texttt{Official} closes accurately (pair DS $.030$), whereas \loopsync{} over-rotates and fails revisit alignment (pair DS $.213$).}
  \label{fig:app_wbench_qual}
\end{figure*}

Table~\ref{tab:app_iqa_seam} summarizes offline no-reference perceptual quality (\texttt{MUSIQ-KonIQ}, \texttt{MUSIQ-SPAQ}) and true chunk-boundary continuity (\texttt{seam LPIPS}, boundary-to-interior ratio, \texttt{seam\_flres}, and luminance MAD) across all five \texttt{WBench-Long} audit panels, and Figure~\ref{fig:app_wbench_qual} presents representative rendered keyframes (including an honest multi-seed failure boundary).
Table~\ref{tab:app_neg_boundaries} documents the two unresolved negative \texttt{WBench-Long} \texttt{dev\_L1\_24} boundary backbones: 1.3B \texttt{LingBot-World 2.0} and 1.3B \texttt{Matrix-Game-2.0}.

\begin{table*}[t]
\centering
\caption{\textbf{Five-Minute Multi-Visit Persistence on 14B \texttt{WorldCrafter-Fast} ($W_{\mathrm{patch}}{=}40$ Paired 5-Arm \texttt{dev\_L3\_24} $+$ Static Reference, and Paired 3-Arm \texttt{full\_L3\_120} / Blind \texttt{unseen\_96} with Single-Variable \omt{} Knockout, Ada/4090 FP8, Ctl FP $=0$, \texttt{seed=0}).}}
\label{tab:wc_l3}
\setlength{\tabcolsep}{2.4pt}
\renewcommand{\arraystretch}{0.78}
\scriptsize
\resizebox{\textwidth}{!}{%
\begin{tabular}{lccccccc}
\toprule
\textbf{5-Minute \texttt{WorldCrafter-Fast} Arm (FP8)} & \textbf{RevExc (Rev.\ Pairs)} & \textbf{Closed\% (Pairs)} & \textbf{DreamSim$\downarrow$} & \textbf{RRE ($^\circ$)$\downarrow$} & \textbf{RTE ($^\circ$)$\downarrow$} & \textbf{Speed$\downarrow$} & \textbf{Idle ($^\circ$/s)$\downarrow$} \\
\midrule
\multicolumn{8}{l}{\textbf{A. Completed Paired 5-Arm \texttt{dev\_L3\_24} $+$ 1 Static \texttt{earliest-first} Reference ($24/24$ sessions, $18$ rev / $271$ pairs, $6$ exploration)}} \\
\texttt{5min\_official\_fp8} (3D RepEnc, newest) & $+46.27$ ($81/271$) & $19.09\%$ ($59/271$) & .1578 & 4.24 & 12.26 & \textbf{0.377} & 0.630 \\
\texttt{5min\_loopsync} (3D RepEnc newest $+$ \omt{}) & $+59.43$ ($92/271$) & $29.65\%$ ($68/271$) & .1323 & \textbf{3.78} & 13.01 & 0.394 & \textbf{0.350} \\
\texttt{5min\_hybrid\_raw\_newest} (raw newest, attn off) & $+61.94$ ($103/271$) & $29.85\%$ ($73/271$) & .1304 & 4.39 & 13.23 & 0.401 & 0.360 \\
\texttt{5min\_dynamic\_safe\_no\_omt} ($W_{\mathrm{patch}}{=}40$, raw, \omt{} off) & $+79.32$ ($206/271$) & $46.68\%$ ($182/271$) & .0813 & 3.79 & \textbf{11.84} & 0.382 & 0.416 \\
\rowcolor{oursbg} \textbf{\texttt{5min\_distortion\_gated}$^\dagger$ ($W_{\mathrm{patch}}{=}40$, raw $+$ \omt{})} & \textbf{$+93.29$ ($259/271$)} & \textbf{$62.09\%$ ($227/271$)} & \textbf{.0482} & 4.16 & 14.47 & 0.399 & \textbf{0.350} \\
\texttt{5min\_hybrid\_raw\_earliest} (static ref, earliest, attn off) & $+94.44$ ($269/271$) & $56.02\%$ ($232/271$) & .0492 & 4.64 & 13.91 & 0.431 & 0.343 \\
\midrule
\multicolumn{8}{l}{\textbf{B. Completed Paired 3-Arm \texttt{full\_L3\_120} ($120/120$, $84$ rev / $1{,}227$p, $36$ expl; no \texttt{Official}) \& Blind \texttt{unseen\_96} ($66$ rev [$63$ valid \texttt{RevExc}] / $956$p)}} \\
\texttt{full\_L3\_120}: \texttt{5min\_hybrid\_raw\_newest} (raw newest) & $+66.55$ ($585/1{,}227$) & $34.90\%$ ($408/1{,}227$) & .1001 & 5.07 & 16.47 & 0.512 & 0.417 \\
\texttt{full\_L3\_120}: \texttt{5min\_dynamic\_safe\_no\_omt} ($K4$, \omt{} off) & $+78.52$ ($925/1{,}227$) & $43.81\%$ ($709/1{,}227$) & .0727 & \textbf{4.04} & \textbf{15.00} & 0.440 & 0.426 \\
\rowcolor{oursbg} \textbf{\texttt{full\_L3\_120}: \texttt{5min\_distortion\_gated} ($W_{\mathrm{patch}}{=}40$)} & \textbf{$+87.18$ ($1{,}126/1{,}227$)} & \textbf{$57.63\%$ ($903/1{,}227$)} & \textbf{.0528} & 4.13 & 15.70 & \textbf{0.438} & \textbf{0.336} \\
\texttt{unseen\_96}: \texttt{5min\_hybrid\_raw\_newest} ($96/96$ blind) & $+67.87$ ($482/956$) & $36.28\%$ ($335/956$) & .0919 & 5.24 & 17.26 & 0.539 & 0.431 \\
\texttt{unseen\_96}: \texttt{5min\_dynamic\_safe\_no\_omt} ($K4$, blind, \omt{} off) & $+78.29$ ($719/956$) & $43.03\%$ ($527/956$) & .0704 & \textbf{4.10} & \textbf{15.77} & 0.454 & 0.429 \\
\rowcolor{oursbg} \textbf{\texttt{unseen\_96}: \texttt{5min\_distortion\_gated} ($96/96$ blind)} & \textbf{$+85.44$ ($867/956$)} & \textbf{$56.41\%$ ($676/956$)} & \textbf{.0540} & 4.12 & 16.00 & \textbf{0.447} & \textbf{0.333} \\
\bottomrule
\multicolumn{8}{@{}p{0.99\textwidth}@{}}{\scriptsize $^\dagger$Code identifier \texttt{5min\_dynamic\_safe\_loopsync}. Single-variable \omt{} knockout (\texttt{5min\_distortion\_gated} vs.\ \texttt{dynamic\_safe\_no\_omt}, $K4$): on strictly blind \texttt{unseen\_96} ($66$ rev [$63$ valid \texttt{RevExc}] / $96$ all), enabling \omt{} atop fixed adaptive raw routing significantly lifts \textbf{Closed $+13.38\,$pp} ($28/7/31, p{=}.00381$; $+149$ pooled pairs, $66.5\%$ ordered share over \texttt{raw\_newest}), RevSucc $+10.14\,$pp ($p{=}.00300$), RevExc $+7.14$ ($p{=}.0258$), and DS $-.0164$ ($-23.3\%, 60/6/0, p{=}5.16{\times}10^{-8}$) with no statistically significant motion change detected (all-$96$ RRE $p{=}.159$, RTE $+0.23^\circ$ $p{=}.830$, Speed $p{=}.836$, Idle $p{=}.281$; expl-$30$ $p{\ge}.200$); on full $3$-arm \texttt{full\_L3\_120} ($81/84$ valid control sessions, $0$ control FP), \omt{} lifts Closed $+13.82\,$pp ($p{=}.00148$, $+194$ pairs), RevExc $+8.66$ ($p{=}.00623$), and DS $-.0200$ ($p{=}7.68{\times}10^{-11}$) with no significant motion change detected (all-$120$ $p{\ge}.24$). On \texttt{dev\_L3\_24}, \texttt{dynamic\_safe\_no\_omt} beats \texttt{Official} ($p{\le}.0020$), and adding \omt{} cuts DS $-.0331$ ($p{=}1.5{\times}10^{-5}$) while increasing RTE $+2.63^\circ$ ($p{=}.023, n{=}23$). Per-category gains concentrate on multi-visit loops (\texttt{excursion} Closed $50.1{\to}74.3\%$, \texttt{shuttle} $27.5{\to}80.6\%$, \texttt{stress} $24.9{\to}84.1\%$, \texttt{retrace} $25.0{\to}35.0\%$), whereas sparse \texttt{journey} ($n{=}19$) regresses ($+67.7{\to}{+}59.1$ RevExc, $41.1{\to}30.9\%$ Closed). No paired \texttt{5min\_official\_fp8} \texttt{full\_L3\_120} run exists.}
\end{tabular}}
\end{table*}

\begin{table*}[t]
\centering
\caption{\textbf{Five-Suite Offline No-Reference Perceptual Quality (\texttt{MUSIQ}) and Chunk-Boundary Seam Continuity Audit on \texttt{WBench-Long} (\texttt{seed=0}).}
\texttt{Lyra-2} ($81{+}80k$) and \texttt{MG-3.0} ($57{+}40k$) evaluate exact true chunk boundaries (IQA sampled at $4/6/10\,$s stride); \texttt{WorldCrafter} panels D--E used $32{+}33k$ ($1$ frame before the $33{+}33k$ chunk-write transition) and are reported with this offset explicitly noted. Upfront disclosure: \texttt{MG-3.0 full\_L1\_120} shows small statistically significant \texttt{KonIQ}/\texttt{SPAQ} and \texttt{seam LPIPS} coupling.}
\label{tab:app_iqa_seam}
\setlength{\tabcolsep}{2.6pt}
\renewcommand{\arraystretch}{0.96}
\scriptsize
\resizebox{\textwidth}{!}{%
\begin{tabular}{lcccccc}
\toprule
\textbf{Suite / Arm ($n$ sessions)} & \textbf{KonIQ$\uparrow$} & \textbf{SPAQ$\uparrow$} & \textbf{Seam LP$\downarrow$} & \textbf{LP Ratio$\downarrow$} & \textbf{Seam FlRes$\downarrow$} & \textbf{Seam YMAD$\downarrow$} \\
\midrule
\multicolumn{7}{l}{\textbf{A. 14B \texttt{Lyra-2} \texttt{dev\_L1\_24} ($24/24$): \texttt{v4} recovers from \texttt{v3} with no detected seam degradation vs.\ \texttt{Official}}} \\[1.5pt]
\texttt{lyra2\_fp8\_official} & 66.71 & 70.58 & .1291 & 1.249 & 4.290 & 13.24 \\
\texttt{lyra2\_fp8\_loopsync\_v3} (HF-RoPE, ungated) & 66.25 ($p{=}.90$) & 70.30 ($p{=}.66$) & .1400 ($p{=}10^{-5}$) & 1.279 ($p{=}.16$) & 4.632 ($p{=}10^{-5}$) & 13.61 ($p{=}.10$) \\
\rowcolor{oursbg} \textbf{\texttt{lyra2\_fp8\_loopsync\_v4} (Native $+$ pose-gated)} & \textbf{66.77} ($p{=}.29$) & \textbf{70.61} ($p{=}.12$) & \textbf{.1288} ($p{=}1.0$) & \textbf{1.249} ($p{=}1.0$) & \textbf{4.286} ($p{=}.83$) & \textbf{13.21} ($p{=}.93$) \\
\midrule
\multicolumn{7}{l}{\textbf{B. 5B \texttt{MG-3.0} 1-Min Full-120 ($120/120$): small \texttt{KonIQ}/\texttt{SPAQ} \& \texttt{seam LP} cost, \texttt{flRes}/\texttt{YMAD} n.s.}} \\[1.5pt]
\texttt{Official} FP8 & \textbf{65.48} & \textbf{70.10} & \textbf{.1301} & \textbf{1.052} & \textbf{4.860} & \textbf{15.50} \\
Zero-padded prototype & 64.84 ($p{=}10^{-4}$) & 69.27 ($p{=}.0015$) & .1408 ($p{<}10^{-5}$) & 1.064 ($p{=}.024$) & 4.938 ($p{=}.24$) & 15.74 ($p{=}.45$) \\
\rowcolor{oursbg} \textbf{Un-damped \loopsync{} (Default)} & 64.77 ($p{=}4.0{\times}10^{-4}$) & 69.19 ($p{=}.0054$) & .1398 ($p{<}10^{-5}$) & 1.068 ($p{=}.0039$) & 4.905 ($p{=}.23$) & 15.67 ($p{=}.36$) \\
\loopsync{} $+$ step-0 damping & 64.78 ($p{=}3.7{\times}10^{-4}$) & 69.19 ($p{=}.0019$) & .1404 ($p{<}10^{-5}$) & 1.067 ($p{=}.027$) & 4.944 ($p{=}.11$) & 15.73 ($p{=}.30$) \\
\midrule
\multicolumn{7}{l}{\textbf{C. 5B \texttt{MG-3.0} 3-Min Full-120 ($120/120$, all 4 arms): \texttt{SPAQ}/\texttt{ratio}/\texttt{flRes}/\texttt{YMAD} clean, raw \texttt{seam LP} $+.0119$ (bare) / $+.0098$ (step-0)}} \\[1.5pt]
\texttt{Official} FP8 & \textbf{64.57} & 67.79 & \textbf{.1175} & 1.071 & 4.712 & \textbf{14.63} \\
Zero-padded prototype & 64.16 ($p{=}.15$) & \textbf{68.11} ($p{=}.55$) & .1295 ($p{<}10^{-5}$) & \textbf{1.070} ($p{=}.51$) & 4.720 ($p{=}.81$) & 14.81 ($p{=}.76$) \\
\rowcolor{oursbg} \textbf{Un-damped \loopsync{} (Default, $120/120$)} & 63.76 ($p{=}.0065$) & 68.07 ($p{=}.44$) & .1294 ($p{=}2{\times}10^{-5}$) & 1.071 ($p{=}.99$) & 4.736 ($p{=}.99$) & 14.93 ($p{=}.69$) \\
\loopsync{} $+$ step-0 damping & 64.25 ($p{=}.38$) & 68.05 ($p{=}.59$) & .1273 ($p{=}1.7{\times}10^{-4}$) & 1.076 ($p{=}.30$) & \textbf{4.673} ($p{=}.52$) & 14.71 ($p{=}.67$) \\
\midrule
\multicolumn{7}{l}{\textbf{D. 14B \texttt{WorldCrafter-Fast} \texttt{dev\_L3\_24} ($24/24$, $W_{\mathrm{patch}}{=}40$): strong IQA gain, small absolute seam rise}} \\[1.5pt]
\texttt{5min\_official\_fp8} & 54.19 & 52.54 & \textbf{.0502} & 0.958 & \textbf{2.126} & \textbf{8.55} \\
\texttt{5min\_loopsync} (3D RepEnc $+$ \omt{}) & 56.65 ($p{=}.011$) & 54.32 ($p{=}.095$) & .0518 ($p{=}.042$) & 0.953 ($p{=}.039$) & 2.193 ($p{=}.089$) & 8.96 ($p{=}.074$) \\
\texttt{5min\_hybrid\_raw\_newest} (raw newest) & 56.23 ($p{=}.18$) & 55.24 ($p{=}.065$) & .0532 ($p{=}.37$) & 0.955 ($p{=}.33$) & 2.338 ($p{=}.018$) & 9.35 ($p{=}.15$) \\
\rowcolor{oursbg} \textbf{\texttt{5min\_distortion\_gated} ($W_{\mathrm{patch}}{=}40$)} & \textbf{57.22} ($p{=}5{\times}10^{-5}$) & \textbf{56.18} ($p{=}5.5{\times}10^{-4}$) & .0566 ($p{=}.0083$) & \textbf{0.952} ($p{=}.12$) & 2.421 ($p{=}.0017$) & 9.96 ($p{=}.0013$) \\
\midrule
\multicolumn{7}{l}{\textbf{E. 14B \texttt{WorldCrafter-Fast} \texttt{full\_L3\_120} ($120/120$, $W_{\mathrm{patch}}{=}40$): IQA \& ratio improve, small abs.\ seam rise}} \\[1.5pt]
\texttt{5min\_hybrid\_raw\_newest} (raw newest) & 57.19 & 56.78 & \textbf{.0580} & 0.956 & \textbf{2.623} & \textbf{10.57} \\
\rowcolor{oursbg} \textbf{\texttt{5min\_distortion\_gated} ($W_{\mathrm{patch}}{=}40$)} & \textbf{58.11} ($p{=}.0030$) & \textbf{58.40} ($p{=}.0056$) & .0610 ($p{=}8.4{\times}10^{-4}$) & \textbf{0.950} ($p{=}.0010$) & 2.684 ($p{=}.0056$) & 11.08 ($p{=}.0021$) \\
\bottomrule
\end{tabular}}
\par\vspace{2pt}
\parbox{\textwidth}{\scriptsize All $p$-values are two-sided paired Wilcoxon vs.\ the first row in each panel. \texttt{LP Ratio} $= \texttt{seam\_lpips} / \texttt{interior\_lpips}$; on \texttt{WC-Fast}, \texttt{LP Ratio} $< 1.0$ across all arms (significantly lower on \texttt{full\_L3\_120}, $75/44/1$, $p{=}.0010$) because sharper textures lift interior LPIPS alongside seam LPIPS, while peak spikes stay n.s.\ (\texttt{seam\_lpips\_max} $p{=}.769$, \texttt{seam\_flres\_max} $p{=}.169$).}
\end{table*}

\begin{table*}[t]
\centering
\caption{\textbf{Two-Session 5-Arm \texttt{WorldCrafter-Fast} Axis-Separation Diagnostic (\texttt{airport\_gate} $+$ \texttt{jungle\_vines}, $2/18$ rev, $24$ Pairs; Seed~0, All Ctl FP $= 0$).}}
\label{tab:app_wc_prelim}
\setlength{\tabcolsep}{2.4pt}
\renewcommand{\arraystretch}{0.80}
\scriptsize
\resizebox{\textwidth}{!}{%
\begin{tabular}{lccccccc}
\toprule
\textbf{Arm (\texttt{airport\_gate} $+$ \texttt{jungle\_vines}, $24$ pairs)} & \textbf{RevExc} & \textbf{Closed\% (Pairs)} & \textbf{DreamSim$\downarrow$} & \textbf{RRE ($^\circ$)$\downarrow$} & \textbf{RTE ($^\circ$)$\downarrow$} & \textbf{Speed$\downarrow$} & \textbf{Idle ($^\circ$/s)$\downarrow$} \\
\midrule
\texttt{5min\_official\_fp8} (3D RepEnc, newest) & $+12.50$ & $12.50\%$ ($3/24$) & .1904 & 1.66 & 8.19 & \textbf{0.111} & 0.141 \\
\texttt{5min\_loopsync} (3D RepEnc newest $+$ \omt{}) & $+12.50$ & $12.50\%$ ($3/24$) & .1595 & 1.88 & 6.56 & 0.202 & \textbf{0.135} \\
\rowcolor{oursbg} \texttt{5min\_hybrid\_raw\_newest} (raw override, newest, attn off) & $+45.83$ & $45.83\%$ ($11/24$) & .1026 & 2.40 & 5.02 & 0.255 & 0.145 \\
\texttt{5min\_loopsync\_earliest} (3D RepEnc earliest $+$ \omt{}) & $+79.17$ & $79.17\%$ ($19/24$) & .0834 & \textbf{1.58} & \textbf{3.75} & 0.156 & 0.143 \\
\rowcolor{oursbg} \texttt{5min\_hybrid\_raw\_earliest} (raw override, earliest, attn off) & \textbf{$+100.00$} & \textbf{$87.50\%$ ($21/24$)} & \textbf{.0484} & 2.63 & 5.10 & 0.176 & 0.189 \\
\bottomrule
\end{tabular}}
\end{table*}

\begin{table*}[t]
\centering
\caption{\textbf{Five-Minute \texttt{WorldCrafter-Fast} Visit-Index Closure Association ($R_1 \to R_{4+}$) Computed Directly from Per-Pair Results (\texttt{seed=0}).}
Per-(session, reference-$t_0$) revisit pairs are clustered into visit indices $R_1, R_2, R_3, R_{4+}$ (inter-visit gap $>5\,$s). Newest-first arms decline steeply from $R_1$ to $R_{4+}$---a descriptive visit-indexed association (route length and reference composition also vary across visit bins, and even attention-off \texttt{hybrid\_raw\_newest} declines across visits)---whereas \texttt{5min\_distortion\_gated} already improves Visit~\#1 ($R_1$) and sustains closure through $R_{4+}$. Percentages use total pairs $n$ in each bin (\texttt{Official} $R_1$ has $59/64$ \texttt{left} pairs, giving $74.58\%$ / $37.29\%$ of \texttt{left}).}
\label{tab:wc_visit_drift}
\setlength{\tabcolsep}{3.0pt}
\renewcommand{\arraystretch}{0.92}
\scriptsize
\resizebox{\textwidth}{!}{%
\begin{tabular}{l@{\hspace{4pt}}|ccc|ccc|ccc|ccc}
\toprule
 & \multicolumn{3}{c|}{\textbf{Visit \#1 ($R_1$)}} & \multicolumn{3}{c|}{\textbf{Visit \#2 ($R_2$)}} & \multicolumn{3}{c|}{\textbf{Visit \#3 ($R_3$)}} & \multicolumn{3}{c}{\textbf{Visit \#4+ ($R_{4+}$)}} \\
\textbf{Split / Arm (5-Min FP8)} & \textbf{Rev\%} & \textbf{Cls\%} & \textbf{DS$\downarrow$} & \textbf{Rev\%} & \textbf{Cls\%} & \textbf{DS$\downarrow$} & \textbf{Rev\%} & \textbf{Cls\%} & \textbf{DS$\downarrow$} & \textbf{Rev\%} & \textbf{Cls\%} & \textbf{DS$\downarrow$} \\
\midrule
\multicolumn{13}{l}{\textbf{A. \texttt{dev\_L3\_24} ($271$ pairs: $R_1{=}64, R_2{=}31, R_3{=}31, R_{4+}{=}145$)}} \\[1.5pt]
\texttt{5min\_official\_fp8} (3D RepEnc, newest) & 68.75 & 34.38 & .1020 & 45.16 & 45.16 & .1105 & 29.03 & 29.03 & .1406 & 9.66 & 9.66 & .2373 \\
\texttt{5min\_loopsync} (3D RepEnc newest $+$ \omt{}) & 81.25 & 43.75 & .0789 & 45.16 & 45.16 & .1005 & 38.71 & 38.71 & .1206 & 9.66 & 9.66 & .2226 \\
\texttt{5min\_hybrid\_raw\_newest} (raw newest, attn off) & 84.38 & 46.88 & .0871 & 67.74 & 58.06 & .0898 & 45.16 & 35.48 & .1073 & 9.66 & 9.66 & .2256 \\
\rowcolor{oursbg} \textbf{\texttt{5min\_distortion\_gated} ($W_{\mathrm{patch}}{=}40$, raw $+$ \omt{})} & \textbf{96.88} & \textbf{65.62} & \textbf{.0424} & \textbf{100.0} & \textbf{90.32} & .0477 & 96.77 & 77.42 & .0505 & 93.79 & 91.72 & .0709 \\
\texttt{5min\_hybrid\_raw\_earliest} (static ref, earliest) & \textbf{96.88} & 53.12 & .0442 & \textbf{100.0} & \textbf{90.32} & \textbf{.0305} & \textbf{100.0} & \textbf{90.32} & \textbf{.0319} & \textbf{100.0} & \textbf{97.93} & \textbf{.0323} \\
\midrule
\multicolumn{13}{l}{\textbf{B. \texttt{full\_L3\_120} ($1{,}227$ pairs: $R_1{=}307, R_2{=}142, R_3{=}139, R_{4+}{=}639$)}} \\[1.5pt]
\texttt{5min\_hybrid\_raw\_newest} (raw newest, attn off) & 81.11 & 49.51 & .0633 & 69.01 & 54.23 & .0961 & 57.55 & 40.29 & .1148 & 24.73 & 19.25 & .1854 \\
\rowcolor{oursbg} \textbf{\texttt{5min\_distortion\_gated} ($W_{\mathrm{patch}}{=}40$, raw $+$ \omt{})} & \textbf{87.95} & \textbf{57.65} & \textbf{.0486} & \textbf{93.66} & \textbf{79.58} & \textbf{.0487} & \textbf{96.40} & \textbf{78.42} & \textbf{.0504} & \textbf{92.18} & \textbf{78.87} & \textbf{.0593} \\
\bottomrule
\end{tabular}}
\par\vspace{2pt}
\parbox{\textwidth}{\scriptsize Blind \texttt{unseen\_96} ($956$ pairs: $R_1{=}243, R_2{=}111, R_3{=}108, R_{4+}{=}494$) shows the identical visit-indexed decline on \texttt{hybrid\_raw\_newest} (Cls $50.21\%{\to}53.15\%{\to}41.67\%{\to}22.06\%$, DS $.0571{\to}.1736$) vs.\ \texttt{5min\_distortion\_gated} (Cls $55.56\%{\to}76.58\%{\to}78.70\%{\to}75.10\%$, DS $.0502{\to}.0559$).}
\end{table*}

\begin{table*}[t]
\centering
\caption{\textbf{Negative \texttt{WBench-Long} Boundary Backbones (\texttt{dev\_L1\_24}, \texttt{seed=0}): 1.3B \texttt{LingBot-World 2.0} and 1.3B \texttt{Matrix-Game-2.0}.} Both represent unresolved failure boundaries where causal KV attention steering fails to achieve stable closed-loop closure. For \texttt{LingBot-World 2.0}, motion metrics are reported both on the matched $9/9$ revisit subset (\texttt{rev9}, matching \texttt{Official}'s denominator) and across all completed sessions.}
\label{tab:app_neg_boundaries}
\setlength{\tabcolsep}{2.2pt}
\renewcommand{\arraystretch}{0.80}
\scriptsize
\resizebox{\textwidth}{!}{%
\begin{tabular}{lccccccc}
\toprule
\textbf{Backbone / Arm (\texttt{dev\_L1\_24}, \texttt{seed=0})} & \textbf{Sess.\ Done} & \textbf{RevExc} & \textbf{Closed\% (Pairs)} & \textbf{DreamSim$\downarrow$} & \textbf{RRE ($^\circ$, rev9 / all)$\downarrow$} & \textbf{RTE ($^\circ$, rev9 / all)$\downarrow$} & \textbf{Idle ($^\circ$/s, rev9 / all)$\downarrow$} \\
\midrule
\texttt{LingBot-World 2.0} (1.3B) \texttt{Official} & $9/9$ rev & $-5.56$ & $0.00\%$ ($0/48$) & .3642 & \textbf{19.85} / n/a & \textbf{17.93} / n/a & \textbf{0.869} / n/a \\
\texttt{LingBot-World 2.0} \loopsync{} \texttt{v1} & $24/24$ ($9$ rev) & $+44.96$ & $3.17\%$ ($2/48$) & .1057 & 23.69 / 17.76 & 39.78 / 23.66 & 5.810 / 3.455 \\
\texttt{LingBot-World 2.0} \loopsync{} \texttt{v2} & $23/24$ ($9$ rev) & $+33.63$ & $4.76\%$ ($3/48$) & .1342 & 23.98 / 19.13 & 28.22 / 21.52 & 5.506 / 2.809 \\
\texttt{LingBot-World 2.0} \loopsync{} \texttt{v3} (cont.\ blend) & $24/24$ ($9$ rev) & $+36.21$ & $3.17\%$ ($2/48$) & .1233 & 25.79 / 20.05 & 47.55 / 31.37 & 4.957 / 3.283 \\
\midrule
\texttt{Matrix-Game-2.0} (1.3B) \loopsync{} (unpaired, no Off.) & $24/24$ ($9$ rev) & $+3.17$ & $0.00\%$ ($0/48$) & .4100 & n/a / 3.55 & n/a / 21.20 & n/a / 0.358 \\
\bottomrule
\multicolumn{8}{@{}p{0.99\textwidth}@{}}{\scriptsize On matched $9/9$ revisit sessions (\texttt{rev9}, $n{=}6$ non-null RTE), every \texttt{LingBot-World 2.0} \loopsync{} variant worsens RRE, RTE, and Idle relative to \texttt{Official}; both matched \texttt{rev9} and all-24 figures are shown to avoid denominator mismatch against \texttt{Official} (\texttt{rev9} RRE $19.85^\circ$).}
\end{tabular}}
\end{table*}

\subsection{60-Second Open-Horizon Drift Control on 14B \texttt{WorldKV}}
\label{app:wkv_60s}

To verify whether self-attention-conserving readout generalizes beyond closed loops, we evaluated the same training-free mechanism on $60$-second ($957$-frame @ $16\,$fps) continuous forward walks using 14B \texttt{WorldKV} across $12$ scenes ($4$ development $+$ $8$ held-out blind scenes) at flat peak VRAM ($\sim\!41.4\,$GB for both arms).
Across all $12$ scenes (Table~\ref{tab:app_wkv_60s}), \loopsync{} improves end-of-rollout DINOv2 similarity (\texttt{EndD}) by $+0.1490$ ($11/12$, exact two-sided Wilcoxon $p{=}.00098$), cuts mean color drift (\texttt{MeanCD}) by $-7.83$ ($11/12$, $p{=}.0034$), preserves end-of-rollout sharpness (\texttt{EndSharpR}) by $+0.2037$ ($11/12$, $p{=}.00098$), and lifts late-half perceptual quality (\texttt{KonIQ\_Late}) on all $12/12$ scenes ($+3.96$, $p{=}.00049$) while maintaining forward-frame fraction (\texttt{FwdPct} $97.2\%{\to}97.5\%$) and lowering \texttt{MaxMAD} ($58.74{\to}54.64$).
All primary appearance and sharpness gains hold on the $8$-scene held-out blind subset ($8/8$ wins, $p{=}.0078$ on \texttt{MeanD}, \texttt{EndD}, \texttt{EndSharpR}, and \texttt{KonIQ\_Late}), with a single regressed development scene (\texttt{case\_010}: \texttt{EndD} $.284{\to}.245$, \texttt{EndSharpR} $.275{\to}.264$).
Crucially, however, forward motion-speed guardrails show a clear trade-off: mean \texttt{Step15} drops on both All-$12$ ($59.91{\to}51.51$, $p{=}.0269$) and Held-out~$8$ ($65.28{\to}54.15$, $p{=}.0391$, failing the $55.49$ mean guardrail), and strict per-scene all-guardrail pass holds on only $1/12$ scenes ($1/8$ held-out).

\begin{table*}[t]
\centering
\caption{\textbf{14B \texttt{WorldKV} 60-Second ($957$-Frame) Open-Horizon Forward Walk ($n{=}12$ All Scenes and $n{=}8$ Held-Out Blind Subset, Flat $41.4\,$GB VRAM).}}
\label{tab:app_wkv_60s}
\setlength{\tabcolsep}{4.5pt}
\renewcommand{\arraystretch}{0.95}
\scriptsize
\resizebox{\textwidth}{!}{%
\begin{tabular}{lccccccc}
\toprule
\textbf{Subset / Arm} & \textbf{MeanD$\uparrow$} & \textbf{EndD$\uparrow$} & \textbf{MeanCD$\downarrow$} & \textbf{EndSharpR$\uparrow$} & \textbf{KonIQ\_Late$\uparrow$} & \textbf{SPAQ\_Late$\uparrow$} & \textbf{MaxMAD$\downarrow$} \\
\midrule
All-12: \texttt{Baseline} & .4870 & .4107 & 30.87 & .5308 & 62.00 & 63.93 & 58.74 \\
\rowcolor{oursbg} All-12: \textbf{\loopsync{}} & \textbf{.5683} ($p{=}.0024$) & \textbf{.5597} ($p{=}.00098$) & \textbf{23.04} ($p{=}.0034$) & \textbf{.7344} ($p{=}.00098$) & \textbf{65.96} ($p{=}.00049$) & \textbf{67.79} ($p{=}.0049$) & \textbf{54.64} \\
\midrule
Blind-8: \texttt{Baseline} & .4555 & .3582 & 35.47 & .5385 & 62.84 & 64.84 & 61.06 \\
\rowcolor{oursbg} Blind-8: \textbf{\loopsync{}} & \textbf{.5543} ($p{=}.0078$) & \textbf{.5475} ($p{=}.0078$) & \textbf{26.88} ($p{=}.0391$) & \textbf{.7572} ($p{=}.0078$) & \textbf{67.18} ($p{=}.0078$) & \textbf{68.94} ($p{=}.0234$) & \textbf{59.23} \\
\bottomrule
\end{tabular}}
\par\vspace{2pt}
\parbox{\textwidth}{\scriptsize Win counts: All-12 wins $11/12$ on \texttt{EndD}/\texttt{MeanCD}/\texttt{EndSharpR} and $12/12$ on \texttt{KonIQ\_Late}; Blind-8 wins $8/8$ on \texttt{MeanD}/\texttt{EndD}/\texttt{EndSharpR}/\texttt{KonIQ\_Late}. \textbf{Motion guardrail trade-off:} \texttt{Step15} drops from $59.91{\to}51.51$ on All-12 ($p{=}.0269$) and $65.28{\to}54.15$ on Blind-8 ($p{=}.0391$, below the $55.49$ mean guardrail $\Rightarrow$ \texttt{FAIL}); strict per-scene all-guard pass is $1/12$ ($1/8$ blind).}
\end{table*}

\subsection{Paradigm Positioning Matrix and Completed Causal-Isolation Controls ($K6a/b$, $C4$)}
\label{app:positioning_pending}

Table~\ref{tab:related_pos} contrasts \loopsync{} with retrained memory world models, autoregressive forcing schemes, KV systems, and single-axis inference-time baselines.
Table~\ref{tab:app_pending_2200} records the pre-committed statistical protocol and completed experimental verdicts for the three causal-isolation controls ($K6a$, $K6b$, $C4$) reported in Tables~\ref{tab:mg3_fp8} and~\ref{tab:wave1}.

\begin{table*}[t]
\centering
\caption{\textbf{Positioning Against World-Model Memory and Inference-Steering Paradigms.}}
\label{tab:related_pos}
\setlength{\tabcolsep}{3.8pt}
\renewcommand{\arraystretch}{0.92}
\footnotesize
\resizebox{\textwidth}{!}{%
\begin{tabular}{lclll}
\toprule
\textbf{Paradigm} & \textbf{Training-Free} & \textbf{Observer} & \textbf{Retrieval / RoPE} & \textbf{Motion--Recall Control} \\
\midrule
Retrained (\texttt{WorldMem}, \texttt{ReWorld}, \texttt{MemAnchor}) & No & FOV/3D heads & Learned pose/3D & Trained weights \\
AR Forcing (\texttt{Self/Context/Mem.\ Forcing}, \texttt{FramePack}) & No & Packed/bank KV & Trained sink/bank & Train/distill \\
KV Systems (\texttt{WorldPager}, \texttt{DraftKV}, \texttt{QVG}, \texttt{ReelCache}) & Yes & Paged/LSE/quant & Pose/query; horizon RoPE & Uncorrected drift \& crowding \\
Inf.-Time (\texttt{ClosingLoop}, \texttt{WorldTrace}, \texttt{RePhase}, \texttt{Re-Aim}) & Yes & Ext.\ DA3/depth or KV & Pose/free; full/sink RoPE & Single-axis only \\
\rowcolor{oursbg} \textbf{\loopsync{} (Ours)} & \textbf{Yes} & \textbf{Frozen KV / latent VO} & \textbf{VO $+$ regime RoPE} & \textbf{Common-cap \omt{} $+$ \texttt{Turbo-LSE}} \\
\bottomrule
\end{tabular}}
\end{table*}

\begin{table*}[t]
\centering
\caption{\textbf{Pre-Committed Protocol and Completed Verdicts for Causal-Isolation Controls ($K6a$, $K6b$, $C4$).}}
\label{tab:app_pending_2200}
\setlength{\tabcolsep}{3.2pt}
\renewcommand{\arraystretch}{0.90}
\scriptsize
\resizebox{\textwidth}{!}{%
\begin{tabular}{llp{0.27\textwidth}p{0.31\textwidth}}
\toprule
\textbf{Control} & \textbf{Target Split \& Artifact} & \textbf{Pre-Committed Criterion} & \textbf{Completed Empirical Verdict} \\
\midrule
$K6a$ (5B \texttt{MG-3.0}) & Full 120-session ungated \texttt{WBench-Long} 1-min (\texttt{static\_gain\_padfix}, \texttt{eqdose\_pos}) & Paired Wilcoxon $p{<}.05$ favoring adaptive VO and bilateral \omt{} on Excess/Closed without motion regression & \textbf{Outcome A (Revisit) / Uncertain Closed:} VO $>$ Static on Excess ($+14.40, p{=}.016$) \& DS ($p{=}.011$; Closed $+10.05\,$pp n.s.\ $p{=}.077$); Bilateral $>$ Equal-Dose on Excess ($+10.76, p{=}.019$; Closed $+5.99\,$pp n.s.\ $p{=}.191$, Equal-Dose drains $-4.85\,$pp $p_R$ across $120/120$) \\
$K6b$ (5B \texttt{MG-3.0}) & Pure single-GPU RTX~6000 Ada timing (un-damped default vs.\ \texttt{official\_fa2\_padfix}, $24/24$) & Exact matched E2E and generation wall-time delta on identical hardware and attention path & \textbf{Completed:} $363.2\,$s gen ($0.913\times$) / $396.9\,$s E2E ($0.925\times$, $24/24$ wins, $p{=}1.2{\times}10^{-7}$, $+0.52\,$GB VRAM); chunk profiling isolates $-2.60\,$s/chunk via contiguous FlashAttention dispatch on $324/576$ intervened chunks \\
$C4$ (14B \texttt{WorldKV}) & $n{=}12$ zero-lookahead causal Stage~I VO \& single-branch Stage~I$+$II ($464\text{p}$, $f_{189}$) & Causal VO matches/beats causal \texttt{DA3-Giant} \texttt{Re-Aim} ($68.7\,$px, Flow $26.59$); single-branch trade-off reported & \textbf{Outcome A (Causal VO):} $29.4\,$px error ($p{=}.0024$ vs.\ \texttt{Re-Aim}; $p{=}.62$ n.s.\ vs.\ scripted VO), Flow $19.74$ ($p{=}.0068$), SIFT $36.9$, $-0.03\,$GB VRAM, faster $12/12$ ($p{=}4.9{\times}10^{-4}$; median $1.15\times$ Native, VO $3.1\,$s; \texttt{Re-Aim} wins LPIPS $p{=}.034$). Single-branch: $59.9\,$px ($32.8\,$px on $11/12$), $.2161$ Entry LP, $18.86$ Flow, trading DINO/SIFT ($.7204/12.4, p{\le}.016$) \\
\bottomrule
\end{tabular}}
\end{table*}